\documentclass[10pt]{ecpreprint}

\usepackage{amsmath,amssymb,amsfonts,amsthm}
\usepackage{mathtools}
\usepackage{bm}
\usepackage{xspace}
\usepackage{enumitem}
\usepackage{algorithm}
\usepackage{algpseudocode}
\usepackage{booktabs}
\usepackage{multirow}
\usepackage{makecell}
\usepackage{placeins}

\newtheorem{definition}{Definition}
\newtheorem{proposition}{Proposition}

\newcommand{\mosaicpfn}{\ecname{ecpurple}{MosaicPFN}}
\newcommand{\mosaicm}{\ecname{ecpurple}{MosaicPFN}-M\xspace}
\newcommand{\mosaics}{\ecname{ecpurple}{MosaicPFN}-S\xspace}
\newcommand{\mosaictf}{\ecname{ecpurple}{MosaicTF}}
\newcommand{\mosaicnri}{\ecname{ecpurple}{MosaicNRI}}
\newcommand{\mosaicgru}{\ecname{ecpurple}{MosaicGRU}}

\newcommand{\E}{\mathbb{E}}
\newcommand{\calA}{\mathcal{A}}
\newcommand{\calZ}{\mathcal{Z}}
\newcommand{\calY}{\mathcal{Y}}
\newcommand{\calL}{\mathcal{L}}
\newcommand{\calC}{\mathcal{C}}
\newcommand{\calT}{\mathcal{T}}
\newcommand{\calP}{\mathcal{P}}

\definecolor{symtab}{HTML}{6442D3}   
\definecolor{symtraj}{HTML}{0F766E}  
\definecolor{symptr}{HTML}{1D4ED8}   
\definecolor{symrec}{HTML}{B45309}   
\newcommand{\ctab}[1]{{\color{symtab}#1}}
\newcommand{\ctraj}[1]{{\color{symtraj}#1}}
\newcommand{\cptr}[1]{{\color{symptr}#1}}
\newcommand{\crec}[1]{{\color{symrec}#1}}

\definecolor{rank1bg}{HTML}{B7E4C7}
\definecolor{rank2bg}{HTML}{D8F3DC}
\definecolor{rank3bg}{HTML}{EDF9F0}
\newcommand{\best}[1]{\cellcolor{rank1bg}{\bfseries\boldmath #1}}
\renewcommand{\second}[1]{\cellcolor{rank2bg}\underline{#1}}
\newcommand{\third}[1]{\cellcolor{rank3bg}#1}

\title{MosaicPFN: Behavioral Operator Tables for Agent World Modeling}
\shorttitle{Behavioral Operator Tables for Agent World Modeling}

\author{Hongjun Xu \qquad Jiaxin Bai}
\affiliation{Department of Computer Science, Hong Kong Baptist University}
\correspondence{\{cshjxu, jbai\}@comp.hkbu.edu.hk}
\codeurl{https://github.com/HKBU-KnowComp/MosaicPFN}
\projecturl{https://hkbu-knowcomp.github.io/MosaicPFN/}
\hfurl{https://huggingface.co/HKBU-KnowComp/MosaicPFN}

\abstract{%
Interactive agents need world models that predict how actions change a partially observed environment, infer the rule governing each object, and reuse those rules in new layouts. Synthesizing a separate program for each scene couples an object's local law to its surrounding context and repeats search whenever the layout changes. When states, actions, and observations are finite, a stochastic local rule can instead be written as a fixed-size probability table indexed by hidden state and action. Casting each rule as a \emph{behavioral operator table} reduces agent world modeling to masked completion over a table library and an interaction trace; the resulting standalone tables can be executed directly by both neural models and external solvers. We introduce \mosaicpfn{} (Mechanism-Oriented System Analysis and In-Context Composition), a relational prior-data fitted network pretrained once on synthetic coupled systems and stochastic POMDPs. With frozen weights, a single forward pass combines analytical local filtering on visible rows with learned relational inference over missing rules and coupling, matching exact Bayesian filtering on Cassandra's POMDP benchmarks when true tables are supplied. Across layouts and episodes, transferring induced tables cuts fresh-layout Symbolic Alchemy negative log-likelihood from $0.696$ to $0.505$, while calibrated hybrid write-back lifts $8$-probe MiniGrid success from $55.6\%$ to $72.2\%$.}

\begin{document}
\makepreprinttitle

\section{Introduction}
\label{sec:intro}

An agent exploring an unfamiliar environment must infer how its objects respond to actions from a few partial observations. A black-box policy can choose actions, but it cannot say which object caused an observation, preserve uncertainty when distinct hidden states look alike, or revise one rule without retraining the rest. Model-based agents therefore learn explicit dynamics models~\citep{ha2018world,hafner2023dreamerv3}, and interactive discovery suites assemble worlds from recurring local rules whose arrangement changes across episodes~\citep{wang2021alchemy,morad2023popgym,nikulin2024xland,autumnbench2025}. Here we study finite-state settings where each object has bounded state, action, and observation alphabets, and an agent needs an inspectable per-object model, a calibrated belief over hidden states, and a way to recognize when a rule is new. We call this problem \emph{agent world modeling}.

One prominent route to explicit models is programmatic. Code-synthesis methods such as \textsc{WorldCoder}, MCTS-guided code world models, and \textsc{PoE-World} write readable Python transition rules that can be inspected, executed, and repaired from interaction~\citep{tang2024worldcoder,dainese2024codeworld,poeworld2025}. A rule becomes a piece of code and a world becomes a program, which is far more transparent than an opaque latent vector.

Code alone, however, may not be the most convenient unit for amortized inference and reuse. Program synthesis searches an open-ended space of scripts, so much of the search cost recurs whenever an environment changes~\citep{tang2024worldcoder}, and synthesis pipelines typically commit to one script or a small ensemble rather than maintaining a calibrated posterior over hidden states. For environments with bounded discrete local dynamics, a shared tabular schema instead lets an agent infer, filter, and reuse rules across layouts without searching over unrestricted programs. What is missing is a reusable local unit of environment behavior.

Software design offers such a unit. Game engines that follow the Entity--Component--System pattern store object behavior in data tables, so an entity is an identity, its behavior lives in table rows, and a scene is a set of table references~\citep{nystrom2014game}, echoing earlier object-centric rule abstractions~\citep{kansky2017schema,goyal2021neural}. The same organization is available for stochastic dynamics: for an object with finitely many hidden states, actions, and observations, a local discrete Markov law can be written as a fixed-size probability lookup table up to hidden-state relabeling; see \Cref{sec:tables} and \Cref{prop:equiv}. We call this unit a \emph{behavioral operator table}.

\begin{figure}[t]
  \centering
  \includegraphics[width=\textwidth]{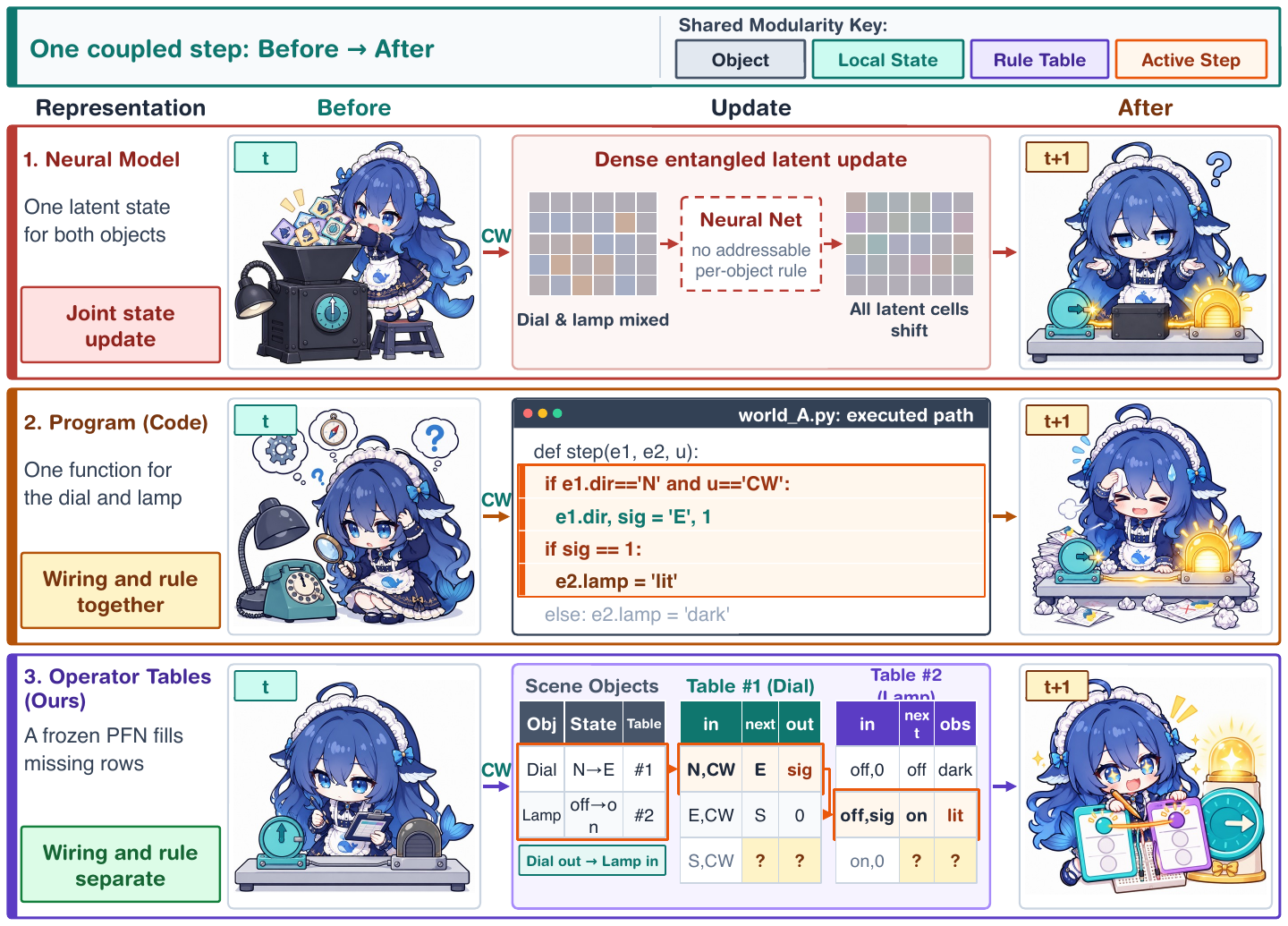}
  \caption{\textbf{One coupled step, three representations.} Rotating the dial advances its hidden state and lights the coupled lamp, recasting the transition into a reusable operator-table lookup.}
  \label{fig:agent_paradigm}
\end{figure}

\begin{figure}[t]
  \centering
  \includegraphics[width=\linewidth]{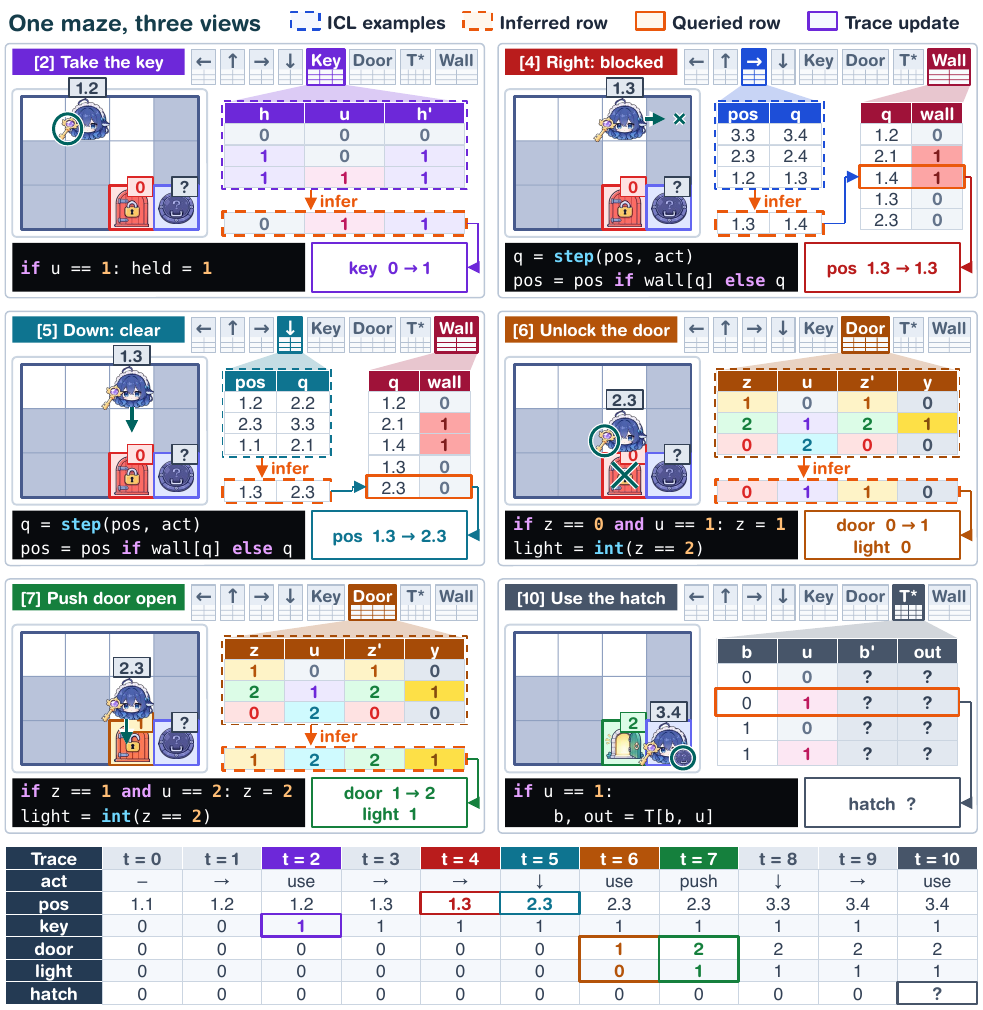}
  \caption{\textbf{One rule looked up, one inferred in a deterministic special case.} The wall map is a known table, while the hatch's blank rows are inferred from interaction; general tables (\Cref{fig:concept}) store full transition and emission distributions.}
  \label{fig:maze_walkthrough}
\end{figure}

An environment then becomes a library of such tables together with a record of which object follows which table. Reusing a rule means looking it up rather than writing new code, and an unfamiliar rule is a \emph{blank} table to fill in, as illustrated in \Cref{fig:agent_paradigm}. World modeling thus reduces to filling in missing table and trace entries from partial interaction. In the deterministic maze of \Cref{fig:maze_walkthrough}, for example, the wall map is a known table the agent looks up to see which moves are possible, whereas the hatch is a blank table whose rows must be inferred from the trace.

Once rules are tables, world modeling becomes a prediction problem on tables. Two costs of program search remain: refitting or searching anew in each environment, and committing to one guess when several hidden states look alike. Prior-data fitted networks, or PFNs, address both costs by amortizing inference. A transformer is pretrained once on synthetic tasks drawn from a prior, then returns an approximate posterior predictive for a new task in a single forward pass without per-task fitting~\citep{muller2022transformers,muller2025position}. Because behavioral operator tables are discrete and bounded in size, a rich prior over coupled deterministic and stochastic systems is cheap to sample, making pretraining feasible.

Existing PFNs, however, do not fit this setting. Tabular and relational PFNs expect a fixed schema and static rows~\citep{hollmann2025accurate,qu2026tabiclv2,ranjan2026relational,forbat2026relicl}, while time-series PFNs model single action-free series~\citep{hoo2026tabpfnts}. Here each object's rule is indexed by hidden state and action, transitions and emissions can be stochastic, object-to-table assignments are latent, and some tables are missing altogether. The setting calls for a relational PFN that reads a library of stochastic operator tables together with a partly masked trace over a latent object graph.

\begin{figure}[t]
  \centering
  \includegraphics[width=\textwidth]{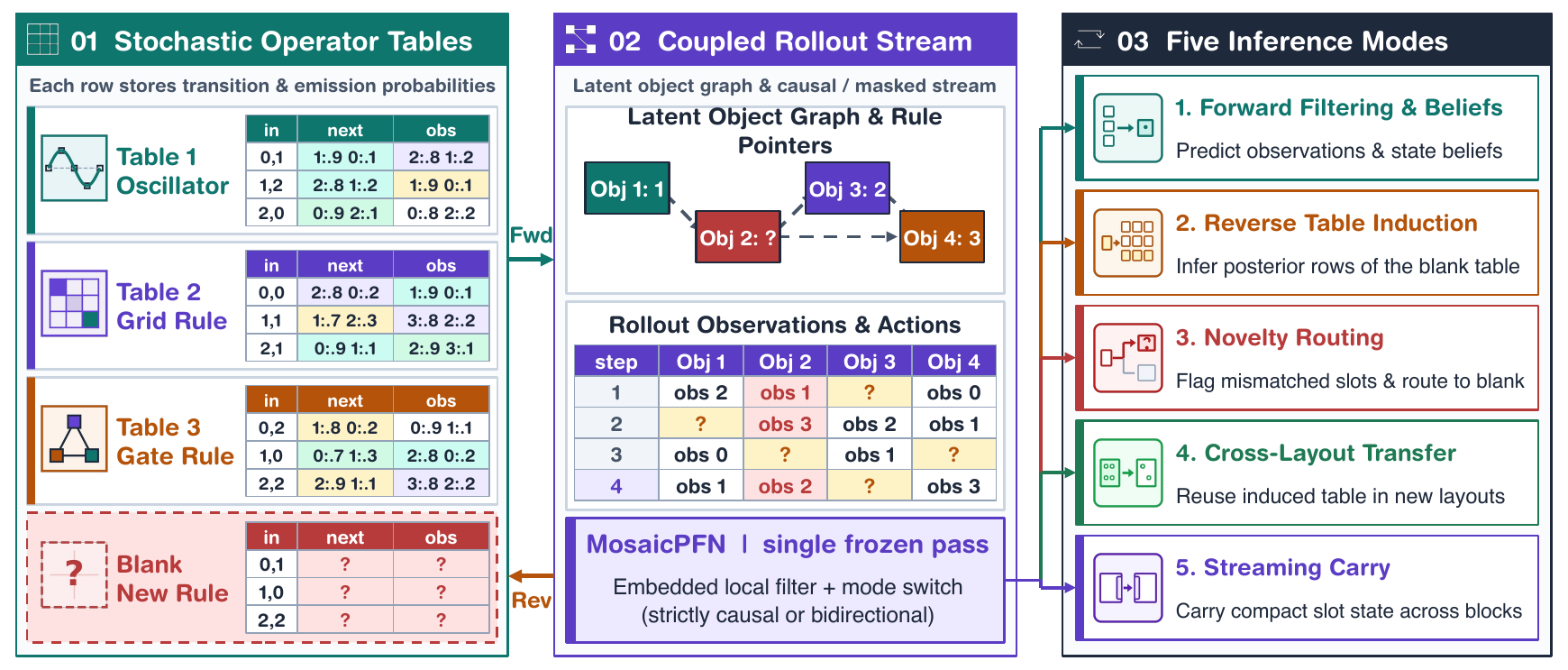}
  \caption{\textbf{One network, one masked format.} A library of stochastic operator tables (including a blank slot) and a partial trace enter one frozen network for filtering, induction, novelty routing, transfer, and streaming.}
  \label{fig:concept}
\end{figure}

We introduce \mosaicpfn{} (Mechanism-Oriented System Analysis and In-Context Composition) for this setting; see \Cref{fig:concept}. Unless noted otherwise, main results use our $113.6$M-parameter \mosaicm{} checkpoint, while matched-prior ablations use the $33.3$M-parameter \mosaics{} variant. Pretrained once on a synthetic prior over coupled modular systems and stochastic POMDPs, one frozen relational transformer reads a library of operator tables and a partial trace under a single masked prediction objective. Three direct conditionals support forward filtering of observations and state beliefs, reverse induction of missing tables, and novelty routing for unexplained objects; inserting an induced table into a fresh context enables cross-layout transfer, and passing a fixed-size per-object carry extends prediction to long horizons.

Because visible rows already define executable local Markov laws, the forward pass pairs a stop-gradient local Bayesian filter on visible rows with learned relational layers. These layers handle blank-library filtering, reverse induction, cross-layout transfer, misspecified rules, and multi-object coupling. The output of inference is the executable mechanism itself: only the table passes between layouts, and an external solver that never participated in learning can execute it directly.

We evaluate frozen checkpoints with zero test-time weight updates across four public suites: Cassandra's POMDP benchmark suite~\citep{cassandra1998pomdp}, DeepMind's Symbolic Alchemy benchmark~\citep{wang2021alchemy}, $12$ Biodivine biological Boolean networks~\citep{pastva2023biodivine}, and a MiniGrid-derived $18$-rule symbolic benchmark driven by official MiniGrid/BabyAI traces~\citep{chevalier2023minigrid}. Across these benchmarks, a single frozen network completes half-masked stochastic tables from sparse probes for immediate execution by an external exact Bayes filter, transfers induced rules into fresh layouts without passing trajectories or hidden states, tracks exact Bayesian filtering when rules are supplied, and supports empty-library lifelong reuse in closed-loop control. Matched-prior ablations and causal table swaps further clarify the roles of the principal architectural stages; full quantitative comparisons appear in \Cref{sec:results}.

Our contributions are:
\begin{itemize}[leftmargin=1.5em,itemsep=2pt,topsep=3pt]
  \item \textbf{A PFN paradigm for agent world modeling, \Cref{sec:tables} and \Cref{sec:objective}.} Representing bounded discrete local dynamics as fixed-size stochastic behavioral operator tables reduces agent world modeling to masked table completion under one pretraining objective. Its conditionals support forward filtering, reverse induction, novelty routing, cross-layout transfer, and long-horizon streaming, while producing standalone tables that external Bayesian solvers can execute directly.
  \item \textbf{\mosaicpfn{}, \Cref{sec:prior} and \Cref{sec:arch}.} One frozen relational transformer, pretrained once on synthetic coupled systems and stochastic POMDPs, combines state-indexed table prototypes, pointer-mediated attention, and stop-gradient analytical propagation on visible rows with learned relational inference for missing rules, coupling, and model mismatch.
  \item \textbf{Public-suite evaluation and mechanism attribution, \Cref{sec:experiments} and \Cref{sec:results}.} Across four public suites and matched-prior diagnostics, we establish solver-agnostic table completion, cross-layout transfer, empty-library closed-loop reuse, causal dependence on table contents, and the empirical boundaries of the tabular interface.
\end{itemize}

\section{Related Work}
\label{sec:related}

Work on this problem spans three lines: interactive world modeling, Bayesian sequential inference, and prior-data fitted networks.

\paragraph{Interactive world modeling and modular agent environments}
Model-based agents learn internal dynamics models from interaction~\citep{ha2018world,hafner2023dreamerv3}, while recent language-model world models adapt pretrained language models to predict environment transitions in text~\citep{li2025wordworld}. Evaluation suites such as \textsc{POPGym}~\citep{morad2023popgym} test partial observability and memory. \textsc{Alchemy}~\citep{wang2021alchemy}, \textsc{XLand-MiniGrid}~\citep{nikulin2024xland}, and \textsc{AutumnBench}~\citep{autumnbench2025} evaluate compositional settings where latent object rules recombine across episodes.

\textsc{C-SWM} and \textsc{SlotFormer} learn dynamics over object representations~\citep{kipf2020contrastive,wu2023slotformer}. Object-oriented MDPs~\citep{diuk2008oomdp}, Neural Relational Inference~\citep{kipf2018neural}, Schema Networks~\citep{kansky2017schema}, and Neural Production Systems~\citep{goyal2021neural} factorize dynamics across object classes, interaction edges, or shared symbolic rules. We represent each local stochastic rule as an inspectable table that a model can infer from one trajectory and read when predicting another; \Cref{app:applicability} details our applicability boundary for continuous multi-body physics and open-vocabulary grid benchmarks.

Programmatic world builders instead construct explicit executable rules at test time. \textsc{WorldCoder} synthesizes and refines Python transition programs~\citep{tang2024worldcoder}, \citet{dainese2024codeworld} guide code-world-model generation with Monte Carlo tree search, \textsc{PoE-World} fits log-linear products of programmatic experts~\citep{poeworld2025}, and \textsc{OneLife} infers probabilistic symbolic laws from single-life exploration~\citep{khan2026onelife}. In program synthesis, \textsc{DreamCoder} builds a library of reusable abstractions from solved tasks and learns to guide program search~\citep{ellis2021dreamcoder}. Our model instead takes a partially specified library as input and predicts its missing entries directly. \Cref{sec:results} compares \mosaicpfn{} with neural world models including \textsc{DreamerV3}, while \Cref{app:p2_llm} reports controlled comparisons with one-shot LLM synthesis, LLM expert-mixture, and \textsc{Word2World}-style SFT baselines inspired by \textsc{WorldCoder} and \textsc{PoE-World}.

\paragraph{Bayesian environment inference and amortized filtering}
When partial observations alias distinct internal states, classical Bayesian nonparametric models represent unknown state spaces and reusable dynamical regimes through infinite hidden Markov models, sticky hierarchical Dirichlet process hidden Markov models, and infinite partially observable Markov decision processes~\citep{beal2002infinite,teh2006hierarchical,fox2008hdp,doshivelez2009infinite,doshivelez2015bayesian}. Online Bayes-adaptive planners and variational meta-reinforcement-learning agents such as \textsc{BA-POMCP}, Factored \textsc{BA-POMDP}, and \textsc{VariBAD} maintain task beliefs during interaction~\citep{katt2017learning,katt2019factored,zintgraf2021varibad}, while sequential experimental design methods such as \textsc{DAD} and \textsc{iDAD} train dedicated policies to select informative interventions~\citep{foster2021deep,ivanova2021implicit}. Early architectures such as \textsc{QMDP-Net} embed Bayesian filtering in learned policies~\citep{karkus2017qmdpnet}; our filter instead evaluates a variable candidate library whose assignments and missing entries are inferred from interaction.

Amortized and simulation-based inference methods reduce per-task inference cost through sequential truncated proposals~\citep{deistler2022truncated}, test-time prior adaptation~\citep{yang2026priorguide}, neural clustering processes~\citep{pakman2019neural}, amortized probabilistic conditioning~\citep{chang2025amortized}, and iterative in-context optimization~\citep{mittal2025iterative}. For example, \textsc{AVICI} learns from simulated data to infer a causal graph~\citep{lorch2022amortized}. In our setting, even a fully specified interaction graph leaves two questions open: which rule governs each object, and how does that rule respond to its inputs?

\paragraph{Prior-data fitted networks and relational in-context amortization}
In machine learning, PFNs amortize Bayesian prediction into a single transformer forward pass by meta-training on synthetic tasks sampled from a structural prior~\citep{muller2022transformers,muller2025position}. Following \textsc{TabPFN}, \textsc{TabICL}, and \textsc{TabICLv2} on static tables~\citep{hollmann2023tabpfn,hollmann2025accurate,qu2025tabicl,qu2026tabiclv2}, recent variants extend synthetic-prior amortization to epistemic--aleatoric uncertainty decomposition~\citep{bergna2026decoupled}, unsupervised tabular clustering~\citep{tabclustpfn2026}, and neural PDE solving~\citep{park2026pdepfn}.

Closer to dynamical settings, \textsc{TabPFN-TS}~\citep{hoo2026tabpfnts}, \textsc{DynaPFN}~\citep{roverato2026dynapfn}, and \textsc{TempoPFN}~\citep{moroshan2026tempopfn} extend synthetic-prior amortization to zero-shot time-series and continuous dynamical forecasting via temporal features or linear RNN state tracking, covering action-free single-system trajectories. In control and estimation, \citet{du2023optimalfiltering} and \citet{akram2024implicit} show that transformers pretrained on synthetic dynamical systems learn implicit in-context state estimators that approach optimal filtering without explicit model equations; our setting instead conditions an explicit table on the discrete POMDP interface.

Algorithm Distillation and the Decision-Pretrained Transformer use interaction histories to predict actions~\citep{laskin2023distillation,lee2023dpt}. Here, actions condition predictions of observations and rules. \citet{lee2026tabfmwm} evaluate off-the-shelf \textsc{TabPFN} as a training-free next-state regressor under full observability. \textsc{ICR-RL}~\citep{schiff2026icrrl} reduces classic-control RL to gradient-free in-context regression with \textsc{TabPFN}, and \citet{zighem2026rlfm} propose synthetic-MDP pretraining over empirical state--action sufficient statistics in fully observable tabular MDPs. In parallel, Distribution Transformers amortize sequential Bayesian filtering~\citep{whittle2026distribution}, and relational foundation models such as \textsc{Relational Transformer}~\citep{ranjan2026relational}, \textsc{PluRel}~\citep{kothapalli2026plurel}, \textsc{KumoRFM-2}~\citep{hudovernik2026kumorfm2}, and training-free \textsc{RelICL}~\citep{forbat2026relicl} generalize in-context prediction to multi-table databases with pre-declared primary--foreign-key schemas.

Interactive multi-object environments introduce a complementary combination: object-to-mechanism links are latent rather than declared, internal states evolve under actions and stochastic partial observation, and missing rules must be inferred for reuse across layouts or closed-loop planning~\citep{cassandra1998pomdp,littman1995qmdp,pastva2023biodivine}. \mosaicpfn{} addresses this setting with stochastic behavioral operator tables inside one frozen relational PFN, and its calibrated posteriors feed sequential slicing and downstream planning protocols directly without retraining~\citep{deistler2022truncated,mittal2025iterative}.

\section{Methodology}
\label{sec:method}

Consider a switch that controls a gate, which in turn controls a lamp, or a discrete POMDP that transitions stochastically under actions and emits noisy observations. Given a candidate library of local rules, an agent predicts future observations and maintains calibrated state beliefs; when a rule is missing, it infers that rule from a partial trace and reuses it in a new layout. Both tasks share the same two inputs: a library of behavioral operator tables and an interaction trace. What changes is which entries are masked and queried. \Cref{sec:tables} defines stochastic operator tables, \Cref{sec:objective} presents the masked PFN objective and five modes, \Cref{sec:prior} describes the synthetic prior, \Cref{sec:arch} details the relational PFN architecture, and \Cref{sec:protocols} summarizes streaming carry and inference extensions.

\subsection{Stochastic Behavioral Operator Tables}
\label{sec:tables}

We observe $K$ objects, called \emph{slots}, over $T$ steps. Each slot has a hidden state $z \in \calZ$ with $|\calZ|=m$, receives an effective input $u \in \calA$ with $|\calA|=A$, and emits an observation $y \in \calY$ with $|\calY|=Y$. Decoupling the three alphabet sizes $(m, A, Y)$ accommodates both coupled multi-object traces where a child slot reads a parent observation with $A=Y$ and discrete POMDPs or symbolic environments where states, actions, and observations have distinct cardinalities. A latent pointer $\cptr{c}$ selects one of $L$ candidate rules in a library $\ctab{\calL}$ for each slot between resets, or across segments when a rule is shared across trials. The coupling graph can be given, partially observed, or hidden.

\begin{definition}[Stochastic behavioral operator table]
\label{def:optable}
A behavioral operator table $\ctab{\calT}$ has $mA$ rows indexed by $(z,u)$ together with an optional initial state belief $b_0 \in \Delta(\calZ)$, where $\Delta(\cdot)$ denotes the probability simplex. Each complete row stores a transition distribution $P_T(\cdot\mid z,u) \in \Delta(\calZ)$ and an emission distribution $P_O(\cdot\mid z,u) \in \Delta(\calY)$, reducing to a state-only Moore emission $\lambda(\cdot\mid z)$ or deterministic one-hot entries when the dynamics are deterministic. A row visibility weight $v_r \in [0,1]$ marks ground-truth visible rows with $v_r = 1$, masked rows with $v_r = 0$, and soft posterior write-backs with $v_r \in (0,1)$. A table with $v_r = 0$ for all rows is \emph{blank}.
\end{definition}

Building on \Cref{def:optable}, the trace $\ctraj{\calC}$ records actions, visible observations, reset indicators, and any known directed edges. A blank entry $\crec{\ell^\star}$ in $\ctab{\calL}$ reserves a slot for a rule absent from the visible library, and we write $\ctab{\calT^\star}$ for its unknown contents. Both pre-transition transducers with step law $P_T(z'\mid z,u)\,\lambda(y\mid z,u)$ and post-transition POMDPs with step law $P_T(z'\mid z,u)\,P_O(y\mid z',u)$ share the same $(z,u)$ row grid, distinguished by a single convention flag; see \Cref{app:setup}.

In the deterministic Moore special case, the output depends only on the current state~\citep{moore1956gedanken}, and the relabeling claim below recovers the classical uniqueness of minimal Moore machines~\citep{peyriere2023moore}.

\begin{proposition}[Table representation and state labels]
\label{prop:equiv}
For finite alphabets and fixed state labels, any local discrete Markov model under either pre-transition semantics $P_T(z'\mid z,u)\,\lambda(y\mid z,u)$ or post-transition POMDP semantics $P_T(z'\mid z,u)\,P_O(y\mid z',u)$ with initial belief $b_0$ defines a unique complete stochastic table indexed by $(z,u)$. Conversely, given the emission convention, looking up $P_T(\cdot\mid z_t,u_t)$ and evaluating the emission kernel at $(z_t,u_t)$ or $(z_{t+1},u_t)$ recovers the exact one-step law. When two deterministic Moore programs agree on every input sequence from reset state $0$, and all states are reachable and pairwise distinguishable, their tables agree up to a state bijection $\rho$ with $\rho(0)=0$.
\end{proposition}

\noindent\emph{Proof sketch.} Enumerating all state--input pairs directly populates the transition and emission kernels. Sampling $z_{t+1}\sim P_T(\cdot\mid z_t,u_t)$ and indexing the emission row according to the declared convention reproduces the exact one-step law. For minimal deterministic Moore machines, mapping states reached by identical input prefixes yields a bijection fixing state $0$ that preserves transitions and emissions.\hfill$\square$

We call a relabeling fixing state $0$ a \emph{gauge transformation}. Because the interaction graph supplies inputs separately, an inferred table can be lifted out of one episode and dropped into a new layout. Equally, \Cref{prop:equiv} means that any visible table is directly executable as a local probability law, allowing local belief propagation on visible rows without leaving the tabular representation. Our implementation supports up to $m\le 16$, $A\le 12$, and $Y\le 12$ per slot.

\subsection{One Masked Objective and Five Inference Modes}
\label{sec:objective}

We draw a task from a synthetic prior $\calP$ over libraries, pointers, graphs, and traces. A mask selects which entries are visible and which are predicted. For a query with target $h$, let $o$ include the visible entries, the mask, the causal or bidirectional mode flag, and the query location. For a model with parameters $\theta$, the population log loss is
\begin{equation}
  \mathcal{J}_{\mathrm{mask}}(\theta) = \E_{o,h}\big[-\log p_\theta(h\mid o)\big],
  \label{eq:objective}
\end{equation}
where the expectation covers tasks, masks, and queries. The full training objective in \Cref{eq:objective_full} combines observation and table losses with auxiliary supervision for hidden states, pointers, edges, and streaming consistency; see \Cref{app:training}.

For blank tables, latent-state permutations leave observable behavior unchanged, and stochastic models may admit additional observational equivalences beyond the minimal deterministic case of \Cref{prop:equiv}. When $m \le 6$, training marginalizes the row log-likelihood over all $(m-1)!$ rooted permutations fixing state $0$. When $m > 6$, where exact enumeration is intractable, the loss switches automatically to a differentiable behavioral-equivalence HMM forward likelihood evaluated over $n_{\mathrm{probe}}=16$ probe sequences of horizon $H=8$ drawn from the ground-truth table, scaling as $O(K_{\mathrm{mix}}\,n_{\mathrm{probe}}\,H\,m^2)$ for mixture count $K_{\mathrm{mix}}=4$, independent of $(m-1)!$.

\begin{proposition}[Optimal prediction for a masked query]
\label{prop:bayes}
For each query and mask with positive probability under the training distribution, the unrestricted minimizer of \Cref{eq:objective} is the posterior predictive $p_{\calP}(h\mid o)$ almost surely in $o$.
\end{proposition}

\noindent\emph{Proof sketch.} For fixed $o$, the expected loss equals the entropy of $p_{\calP}(\cdot\mid o)$ plus the Kullback--Leibler (KL) divergence $\mathrm{KL}(p_{\calP}(\cdot\mid o)\,\|\,p_\theta(\cdot\mid o))$, which vanishes uniquely when $p_\theta(\cdot\mid o)=p_{\calP}(\cdot\mid o)$~\citep{muller2022transformers}.\hfill$\square$

\begin{figure}[t]
  \centering
  \includegraphics[width=\textwidth]{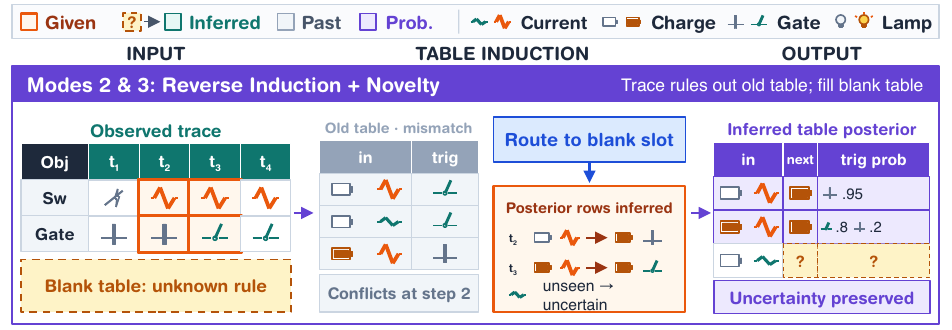}
  \vspace{4pt}
  \includegraphics[width=\textwidth]{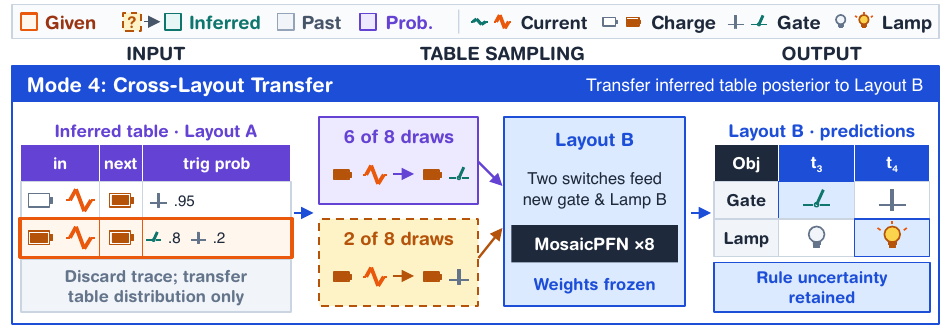}
  \caption{\textbf{Reverse induction, novelty routing, and cross-layout transfer.} Top: when observations contradict visible rules, novelty routing activates the blank slot $\crec{\ell^\star}$ and infers missing rows. Bottom: only the induced table $\ctab{\calT^\star}$ transfers to Layout~B for neural or exact-filter execution.}
  \label{fig:mode_reverse}
\end{figure}

\Cref{prop:bayes} sets the prediction target for each query. The heads approximate query-specific conditionals; we evaluate their predictive accuracy and calibration separately. \Cref{fig:mode_reverse} illustrates reverse induction with novelty routing alongside cross-layout transfer; \Cref{tab:uses} and \Cref{fig:mode_forward,fig:mode_streaming} in \Cref{app:method} organize all five workflows, separating the three direct conditional predictions of forward filtering, reverse induction, and novelty routing from the two composed procedures of cross-layout transfer and streaming carry.

\paragraph{Predicting observations, filtering beliefs, and inferring rules}
Forward filtering queries masked or future observations while exposing calibrated state beliefs $p_\theta(z_t\mid o)$ and mechanism posteriors $p_\theta(c\mid o)$. Conversely, when observed behavior conflicts with the visible library, pointer mass on $\crec{\ell^\star}$ and the trajectory--library gate score out-of-library novelty while the reverse head predicts the missing rows of $\ctab{\calT^\star}$.

\paragraph{Reusing a rule across layouts}
In cross-layout transfer, a source trace induces a distribution over missing table rows. Hard plug-in writes marginal modes into the recipient library, whereas soft plug-in passes continuous posterior rows with anchor visibility $v_r$ or averages predictions over sampled complete tables as in \Cref{eq:soft_plugin}. Neither source trajectories nor hidden states cross layouts.

\subsection{Synthetic Prior}
\label{sec:prior}

Pretraining draws solely from a synthetic prior $\calP$ with zero overlap with any external benchmark file or simulator. Two complementary task families share the same operator-table interface:
\begin{enumerate}[leftmargin=1.6em,itemsep=2pt,topsep=2pt]
  \item \textbf{Coupled modular systems.} Finite-state machines, phase oscillators, damped springs, and modular arithmetic over decoupled $(m,A,Y)$ grids scaling from $m\le 6$ up to $m\le 16$ and $A,Y\le 12$, with slot counts $K\in[2,12]$, candidate libraries up to $L=18$, random directed coupling graphs, and rule sharing drawn from uniform or Chinese restaurant process assignments. Masks hide observations, table rows, entire blank tables, and coupling edges under both bidirectional imputation and strict causal rollout.
  \item \textbf{Stochastic CRP--Dirichlet POMDPs.} Random discrete POMDPs with sparse Dirichlet transition kernels $P_T(\cdot\mid z,u)$, emission kernels $P_O(\cdot\mid z,u)$, and initial beliefs $b_0$, trained under strict causal post-transition filtering across known-model, distractor-library, and blank-library regimes.
\end{enumerate}
To align pretraining with multi-block streaming and iterative table write-back, the prior also samples multi-block episodes with cross-segment rule sharing, carry resets, and soft-anchored table rows; see \Cref{app:training}. Task descriptors expose only the active dimensions $(m,A,Y)$ and withhold noise rates and sharing hyperparameters.

\subsection{Relational PFN Architecture}
\label{sec:arch}

\mosaicpfn{} is a relational PFN pretrained on the synthetic prior above. The main \mosaicm{} checkpoint has $113.6$M parameters and \mosaics{} has $33.3$M parameters, with layer counts and widths listed in \Cref{app:subsystems}. One mode flag toggles bidirectional attention for imputation and reverse induction versus strict causal attention for online filtering without changing weights.

\paragraph{Trace branch and relational coupling}
The network first encodes the interaction trace alone using alternating spatial and temporal transformer blocks; in bidirectional mode it infers directed coupling edges from lagged cross-slot co-occurrences to bias spatial attention (\Cref{eq:edge_bias}), whereas causal mode applies known-edge biases directly. This library-free branch produces the trajectory expert prediction $p_{\mathrm{traj}}$, which carries inference when candidate tables are blank or no visible rule explains a slot.

\paragraph{State-indexed table prototypes and pointer-mediated interaction}
Each candidate table's rows are encoded by intra-table self-attention. Pooling an entire table into four flat vectors creates an information bottleneck once $m$ exceeds four to six states, because distinct states collide in the same summary. We instead pool row embeddings by source state into $m$ per-state prototypes and concatenate four global prototypes, giving at most $20$ summary vectors per table; see \Cref{app:subsystems}. Matching each slot's trace summary against candidate prototypes yields a rule posterior $p_\theta(c\mid o)$ that guides cross-attention from slots to table prototypes; in bidirectional mode, candidate summaries are refreshed across $R_{\mathrm{iter}}=2$ outer refinement rounds, whereas causal mode keeps static prototypes.

\paragraph{Local belief propagation and learned fusion}
Because visible operator tables specify executable local Markov laws by \Cref{prop:equiv}, the forward pass evaluates each candidate table with a fixed, stop-gradient analytical forward filter over its visible rows at two smoothing levels: a sharp near-exact level for accurate tables and a robust level for noisy or misspecified rules. For known parent edges with hidden parent observations, the filter reads the trajectory expert's marginal probabilities.

Learned relational layers govern how this local evidence combines with the trace across three stages. First, learned slot--prototype compatibility logits sum with the filter's log-Bayes factors to produce rule pointers $p_\theta(c\mid o)$. Second, pointer-weighted filter marginals enter the library branch via a learned residual projection and blend with the library decoder through coverage-scaled gates to emit $p_{\mathrm{lib}}$ and state beliefs $p_\theta(z\mid o)$. Third, a learned out-of-library gate $g_{\mathrm{ool}} \in [0,1]$ mixes $p_{\mathrm{lib}}$ with $p_{\mathrm{traj}}$ to emit $p_\theta(y\mid o) = (1 - g_{\mathrm{ool}})\,p_{\mathrm{lib}} + g_{\mathrm{ool}}\,p_{\mathrm{traj}}$. Analytical propagation thus executes visible rows, while learned relational layers handle blank-library filtering, reverse induction, misspecified rules, and cross-slot coupling.

\paragraph{Reverse-head table reconstruction}
To complete masked or blank tables, each candidate row $r=(z,u)$ of table $\ell$ forms a learned query from its row embedding and attends over all trace cells $(t,k)$ weighted by the segment-level rule pointer $\hat\pi_{s,k,\ell} = p_\theta(c_{s,k}=\ell\mid o)$ (via $\log\max(\hat\pi_{s,k,\ell},10^{-4})$, where $s$ indexes the segment containing step $t$) and the slot's inferred state posterior $p_\theta(z_{t,k}=z\mid o)$. The aggregated evidence vector parameterizes $K_{\mathrm{mix}}=4$ mixture components with weights $w_{\ell,j}$ over factorized row transitions and emissions,
\begin{equation}
  q_\theta(\ctab{\calT_\ell}\mid o) = \sum_{j=1}^{K_{\mathrm{mix}}} w_{\ell,j} \prod_{r=(z,u)} q_{\theta,j}\!\big(P_T(\cdot\mid z,u),\, P_O(\cdot\mid z,u)\mid o\big),
  \label{eq:row_factor}
\end{equation}
supporting marginal-mode hard plug-in, sampling $M_{\mathrm{samp}}=8$ complete tables, or continuous posterior write-back with anchor weight $v_r\in(0,1)$; see \Cref{app:method,app:reverse} for full equations.

\subsection{Streaming Carry, Calibration, and Lifelong Write-Back}
\label{sec:protocols}

\paragraph{Long-horizon streaming carry}
For long-horizon streaming (\Cref{fig:mode_streaming} in \Cref{app:method}), each slot passes a fixed-size carry between consecutive blocks consisting of its hidden state, blended belief, analytical filter carry, and pointer distribution. Carry inputs are suppressed at episode resets, with an optional short boundary overlap across blocks.

\paragraph{Frozen default vs.\ exact-likelihood calibration}
Frozen default weights serve as our canonical evaluation protocol. When exact candidate libraries are expected at inference time, an optional exact-likelihood calibration restores unit pointer temperature and selects the sharp filter scale without modifying model parameters.

\paragraph{Empty-library lifelong write-back and extensions}
In empty-library lifelong interaction, whenever novelty routing flags an unseen rule, the agent writes either pure neural table posteriors or a hybrid consolidation (combining observed transition counts on visited rows with neural completion on unvisited rows) back into the library for subsequent episodes. The same frozen checkpoint also supports overlapping sequential invocation across larger libraries and coupled graphs, and its calibrated posteriors plug directly into downstream planners and importance-weighted particle filters; \Cref{app:protocols} gives all inference configurations and algorithms.

\section{Experimental Setup}
\label{sec:experiments}

We separate external public benchmarks from controlled architectural and scaling diagnostics, grouping every comparison by the structural information supplied at inference time; the full comparator matrix appears in \Cref{tab:info_matrix} of \Cref{app:registry}.

\subsection{Public Evaluation Suites and Information Regimes}
\label{sec:ext_suites}

Four public suites provide upstream official simulators or repositories, verifiable ground-truth dynamics for exact Bayesian references, and local alphabets within our bounded operator-table interface of $m\le 16$ and $A,Y\le 12$:
\begin{enumerate}[leftmargin=1.8em,itemsep=3pt,topsep=3pt]
  \item \textbf{Cassandra POMDP benchmark suite.} We evaluate all $14$ unique compatible \texttt{.POMDP} files from Cassandra's repository~\citep{cassandra1998pomdp}, each with $32$ training and $32$ held-out causal trajectories of length $T=32$. Comparisons are stratified across four information regimes: Known with $L=1$, Real-file Lib-$4$ containing the true table alongside three real-file distractors in randomized candidate order, Blank with all rows masked on a single trajectory, and Pooled giving baselines access to $32$ training trajectories. We also test half-masked partial-table completion handed to an exact Bayes filter, $14$-way identification, novelty routing, risk-aware lower-confidence-bound QMDP (LCB-QMDP) control~\citep{littman1995qmdp}, and $T=192$ streaming.
  \item \textbf{DeepMind Symbolic Alchemy.} Over the complete $12$-table single-axis rule space across $48$ random chemistries~\citep{wang2021alchemy}, we evaluate sparse-probe closed-loop planning at budgets $p\in\{2,4,6\}$ under a shared depth-$2$ lookahead planner, coupled $8$-state prediction under rotation and bottlenecks, Trial~1 to Trial~2 reverse induction and cross-layout transfer across $72$ axis pairs, and empty-library lifelong streams across three seeds with three fresh $48$-episode streams per seed.
  \item \textbf{MiniGrid-derived $18$-rule symbolic benchmark.} Driven by official MiniGrid/BabyAI action traces~\citep{chevalier2023minigrid} over $54$ episodes across five environments and three seeds, we evaluate empty-library lifelong rule discovery by downstream goal-reachability plan success under fixed budgets $p\in\{8,24\}$ and adaptive probing, plus offline $L=18$ transfer in \Cref{app:minigrid}.
  \item \textbf{Biodivine biological Boolean models.} Twelve curated gene regulatory networks span $K=10$ to $61$ coupled genes~\citep{pastva2023biodivine}, evaluated on $16$ synchronous trajectories of length $T=32$ with knockout probability $0.35$. Genes with at most three non-self regulators, covering $86.3\%$ of all genes, are encoded exactly, whereas higher-indegree genes project onto their top three regulators and introduce realistic rule mismatch. We evaluate cold-start rollout from $t\ge 4$, dense $70\%$ imputation, and $2$-hop ego-patch memory scaling on $K=61$.
\end{enumerate}
Supplementary appendices report controlled LLM program-synthesis and LoRA-SFT baselines in \Cref{app:p2_llm}, four-axis synthetic scaling gates in \Cref{app:seq_gates}, and an applicability audit on continuous ODEs and out-of-scope suites in \Cref{app:applicability}.

\subsection{Controlled Diagnostics and Comparators}
\label{sec:ctrl_suites}

Three controlled diagnostics isolate architectural mechanisms and scaling boundaries:
\begin{enumerate}[leftmargin=1.8em,itemsep=2pt,topsep=2pt]
  \item \textbf{Matched-prior architectural attribution.} We train three $33.3$M architectures from scratch on the exact same synthetic prior for $24$k steps: flat joint-attention \textsc{MosaicTF} on one seed, filter-free \mosaics{} with state-indexed prototypes and pointer attention on one seed, and full \mosaics{} on two seeds, complemented by frozen pathway interventions on \mosaicm{} without retraining.
  \item \textbf{Causal table swaps.} On $64$ Kuramoto instances, we replace true tables with row-permuted, same-family wrong, blank, and cross-family wrong tables to verify causal table reading.
  \item \textbf{In-prior high-dimensional stress test.} On $24$ instances of $K=6, m=6$ coupled rings spanning $46{,}656$ joint states over $T=48$ steps, drawn from our modular-system prior family rather than an external suite, we compare single-pass \mosaicm{} and a defensive sequential Monte Carlo (SMC) proposal against Bootstrap Particle Filters up to $N=2{,}048$ and the closed-form locally optimal particle filter, \textsc{LocalOptPF}.
\end{enumerate}
Comparators fall into three groups matched to each regime and summarized in \Cref{tab:info_matrix}. Analytical Bayesian observers include the Exact Bayesian Filter, Lib-$4$ Bayesian Model Averaging (BMA) and Maximum A Posteriori (MAP), exact and LCB-QMDP, and BMA, maximum-likelihood estimation (MLE), and posterior sampling for reinforcement learning (PSRL) planners. Monte Carlo samplers include same-prior and CRP--Dirichlet \textsc{Particle BA-POMDP} up to $P=4{,}096$, collapsed \textsc{Gibbs MCMC}, Bootstrap Particle Filters (PF), and \textsc{LocalOptPF}. External learned models comprise \textsc{TabPFN}~\citep{hollmann2025accurate}, \textsc{TabICLv2}~\citep{qu2026tabiclv2}, strict non-oracle-link \textsc{KumoRFM-2}~\citep{hudovernik2026kumorfm2}, \textsc{LightGBM}~\citep{ke2017lightgbm}, supervised-adapter \textsc{DreamerV3} RSSM~\citep{hafner2023dreamerv3}, causal \textsc{GRU}, Baum--Welch \textsc{Slot-IO-HMM}, and controlled LLM synthesis and LoRA-SFT in \Cref{app:p2_llm}. Closed-loop comparisons fix the planner to isolate belief quality.

\subsection{Models, Seeds, and Reporting Protocol}
\label{sec:baselines}

Main results report the mean of three independently pretrained frozen \mosaicm{} checkpoints with $113.6$M parameters trained for $40$k steps solely on synthetic data with zero test-time weight updates, alongside two-seed \mosaics{} checkpoints with $33.3$M parameters trained for $24$k steps; \Cref{app:registry} lists all checkpoints. Frozen default weights are our canonical headline protocol, and wherever optional exact-likelihood calibration is applied we label it explicitly. All strictly causal online evaluations pass automated dynamic counterfactual zero-leakage checks, while environment-level $95\%$ confidence intervals and seed spreads appear in \Cref{app:hygiene,app:ci}.

\section{Results}
\label{sec:results}

Our central test is whether a behavioral operator table acts as a reusable, solver-agnostic unit of environment dynamics: only the table passes between layouts, and an external solver that never participated in learning can execute it directly. Reporting the mean across three independently pretrained frozen \mosaicm{} checkpoints, we examine table induction, cross-layout transfer, and filtering in \Cref{sec:res_reverse}, architectural attribution and causal table dependence in \Cref{sec:res_ablations}, closed-loop control and lifelong rule reuse in \Cref{sec:res_control}, and scaling boundaries in \Cref{sec:res_scaling}. A consolidated claim-to-evidence overview in \Cref{tab:results_overview}, together with environment-level $95\%$ confidence intervals and seed spreads, appears in \Cref{app:registry,app:ci}.

\subsection{Executable Tables: Induction, Cross-Layout Transfer, and Filtering}
\label{sec:res_reverse}

Because an inferred table lives in the same standardized format as a ground-truth rule, it can be executed both by an external Bayesian solver that never saw \mosaicpfn{} and by \mosaicpfn{} itself in a new scene.

\begin{table}[t]
  \centering
  \caption{\textbf{Stochastic partial-table completion and cross-layout transfer ($3$-seed \mosaicm{}).} Completed tables are executed by an exact Bayes filter on Cassandra POMDPs (Panel~A) or fresh multi-slot layouts (Panel~B). Among non-oracle comparators, \textbf{bold} (dark green), \underline{underline} (medium green), and light green mark 1st, 2nd, and 3rd (top-2 when only $3$ methods are shown; Panel~B shades by All-row NLL and marks both All / Unseen).}
  \label{tab:stochastic_transfer}
  \scriptsize
  \setlength{\tabcolsep}{2.8pt}
  \renewcommand{\arraystretch}{1.12}
  \begin{tabularx}{\textwidth}{@{}X r r r r r@{}}
    \toprule
    \multicolumn{6}{@{}l}{\textbf{Panel A: Real Cassandra POMDPs ($14$ worlds), $50\%$-Masked Completion $\to$ Exact Filter ($32$ Held-Out Traj., NLL$\downarrow$)}} \\
    \textbf{Probe Length $T_1$} & \textbf{No-Transfer ($50\%$)} & \textbf{Emp.\ Dirichlet} & \textbf{Baum--Welch EM} & \textbf{\mosaicm{}$\to$Exact} & \textbf{Oracle} \\
    \midrule
    $T_1{=}8$ (very short) & -- & $0.9493$ & \second{$0.9177$} & \best{$0.7753\pm 0.0082$} & $0.3472$ \\
    $T_1{=}16$ (short) & -- & $0.9331$ & \second{$0.8681$} & \best{$0.7759\pm 0.0091$} & $0.3472$ \\
    $T_1{=}32$ (full) & \third{$0.8276$} & $0.9219$ & \second{$0.7667$} & \best{$0.7665\pm 0.0084$} & $0.3472$ \\
    \midrule
    \multicolumn{6}{@{}l}{\textbf{Panel B: Multi-Slot Stochastic Cross-Layout Transfer ($K{=}3, L{=}4$, $48$ pairs, target slot NLL$\downarrow$: All / Unseen Rows)}} \\
    \textbf{Source Mask \& Budget} & \textbf{No-Transfer} & \textbf{Emp.\ Dirichlet} & \textbf{Baum--Welch EM} & \textbf{\mosaicm{}$\to$Exact} & \textbf{Oracle} \\
    \midrule
    Partial $50\%$, $T_1{=}12$ & $0.9541 / 1.2316$ & \third{$0.8928 / 1.2271$} & \cellcolor{rank1bg}$\mathbf{0.8478} / \underline{1.1588}$ & \cellcolor{rank2bg}$\underline{0.8768} / \mathbf{1.1066}$ & $0.6429 / 0.7443$ \\
    Partial $50\%$, $T_1{=}24$ & $1.0053 / \mathbf{1.0406}$ & \third{$0.9455 / 1.3897$} & \cellcolor{rank1bg}$\mathbf{0.8496} / 1.3133$ & \cellcolor{rank2bg}$\underline{0.9353} / \underline{1.1197}$ & $0.6735 / 0.7736$ \\
    Blank $100\%$, $T_1{=}12$ & $1.1367 / \mathbf{1.1935}$ & \cellcolor{rank2bg}$\underline{1.0575} / 1.2923$ & \third{$1.0845 / 1.2615$} & \cellcolor{rank1bg}$\mathbf{1.0547} / \underline{1.2176}$ & $0.6908 / 0.8433$ \\
    Blank $100\%$, $T_1{=}24$ & $1.0942 / \underline{1.0642}$ & \cellcolor{rank1bg}$\mathbf{0.9563} / 1.2112$ & \cellcolor{rank2bg}$\underline{0.9754} / 1.1747$ & \cellcolor{rank3bg}$0.9807 / \mathbf{1.0194}$ & $0.6297 / 0.5848$ \\
    \bottomrule
  \end{tabularx}
  \vspace{2pt}
  \parbox{\textwidth}{\scriptsize\textit{Note.} Panel~A evaluates $14$ real Cassandra POMDP worlds (No-Transfer evaluated at $T_1{=}32$); Panel~B transfers only the induced table into fresh layouts ($K{=}3, L{=}4$, $48$ pairs).}
\end{table}

\paragraph{Solver-agnostic partial-table completion and cross-layout transfer}
\Cref{tab:stochastic_transfer} tests whether single-pass reverse induction produces standalone stochastic tables usable by an exact Bayes filter. On real Cassandra POMDP worlds in Panel~A, the advantage of amortized induction is sharpest when interaction is scarce: after just eight probe steps, passing the completed table to an external exact filter cuts held-out negative log-likelihood (NLL) by $15.5\%$ relative to $8$-iteration Baum--Welch expectation--maximization (EM), and outperforms empirical Dirichlet estimation at every probe length. As the probe lengthens to $32$ steps, EM accumulates enough transition evidence to close the gap and tie \mosaicm{}$\to$Exact, confirming that the PFN prior primarily buys sample efficiency in the low-data regime.

Panel~B shows a complementary split in multi-slot cross-layout transfer, where only the induced table moves to a fresh layout without trajectories or hidden states. When half the source table is visible and probes are long, Baum--Welch EM achieves the lowest aggregate NLL across all rows; however, on unseen state--action rows that were never visited during Episode~1, \mosaicm{}$\to$Exact consistently beats both EM and empirical counting across all four settings, consistent with the learned prior extrapolating to unvisited rows rather than falling back to flat smoothing. Compared with No-Transfer on those unseen rows, transfer helps in the short partial and longer blank regimes while exhibiting mild negative transfer in the remaining two.

On Alchemy, reverse induction fills a blank single-axis table from Trial~1 with $81.1\%$ transition and $100.0\%$ emission accuracy; inserting only that table into a fresh Trial~2 layout lowers target NLL from $0.696$ with a blank table to $0.505$, whereas a wrong donor degrades NLL to $1.042$. On offline $L{=}18$ MiniGrid/BabyAI rules in \Cref{app:minigrid}, frozen \mosaicm{} reduces NLL by $2.7\text{--}5.6\times$ relative to \textsc{TabICLv2} and \textsc{LightGBM}.

\begin{table}[t]
  \centering
  \caption{\textbf{Cassandra POMDP causal filtering across four information regimes ($14$ environments).} Among non-exact comparators per regime, \textbf{bold} (dark green), \underline{underline} (medium green), and light green mark 1st, 2nd, and 3rd (top-2 when $\le 3$ comparators are shown); full sweeps, calibration, and $95\%$ CIs appear in \Cref{app:pomdp_detail,app:ci}.}
  \label{tab:pomdp_main}
  \scriptsize
  \setlength{\tabcolsep}{5pt}
  \renewcommand{\arraystretch}{1.13}
  \begin{tabularx}{\textwidth}{@{}l X r r r@{}}
    \toprule
    \textbf{Regime} & \textbf{Method} & \textbf{NLL$\downarrow$} & \textbf{ECE$\downarrow$} & \textbf{Ptr.\ Acc.$\uparrow$} \\
    \midrule
    \multirow{2}{*}{\textbf{Known}, $L{=}1$}
      & Exact Bayesian Filter & $0.3472$ & $0.0133$ & -- \\
      & \textbf{\mosaicm{}} & \best{$0.3475$} & \best{$0.0150$} & -- \\
    \midrule
    \multirow{4}{*}{\textbf{Real-file Lib-$4$}}
      & Exact Lib-$4$ BMA & $0.3870$ & -- & $96.0\%$ \\
      & \textbf{\mosaicm{} (calibrated)} & \best{$0.3895$} & -- & \best{$95.4\%$} \\
      & \mosaicm{} (default) & \second{$0.3921$} & -- & \second{$92.9\%$} \\
      & Exact Lib-$4$ MAP & $0.9341$ & -- & -- \\
    \midrule
    \multirow{5}{*}{\textbf{Blank}, $1$ traj.}
      & \textbf{\mosaicm{}} & \best{$0.9816$} & \second{$0.0798$} & -- \\
      & Same-Prior Particle ($P{=}4096$) & \second{$0.9961$} & \best{$0.0758$} & -- \\
      & Online Empirical ($\alpha_{\mathrm{emp}}{=}0.5$) & \third{$1.0080$} & $0.1908$ & -- \\
      & \textsc{TabPFN} (lag-$4$) & $1.0395$ & \third{$0.1032$} & -- \\
      & \textsc{TabICLv2} (lag-$4$) & $1.1144$ & $0.1669$ & -- \\
    \midrule
    \multirow{3}{*}{\textbf{Pooled}, $32$ trajs.}
      & \textsc{TabICLv2} (lag-$4$) & \best{$0.3949$} & \best{$0.0290$} & -- \\
      & \textsc{TabPFN} (lag-$4$) & \second{$0.4005$} & \second{$0.0292$} & -- \\
      & \textsc{Slot-IO-HMM} (EM) & $0.4734$ & $0.0374$ & -- \\
    \bottomrule
  \end{tabularx}
  \vspace{2pt}
  \parbox{\textwidth}{\scriptsize\textit{Note.} Analytical Bayesian observers are not bolded; a CRP--Dirichlet particle filter reaches $0.0674$ Blank ECE in \Cref{tab:pomdp_blank}.}
\end{table}

\begin{figure}[t]
  \centering
  \includegraphics[width=\textwidth]{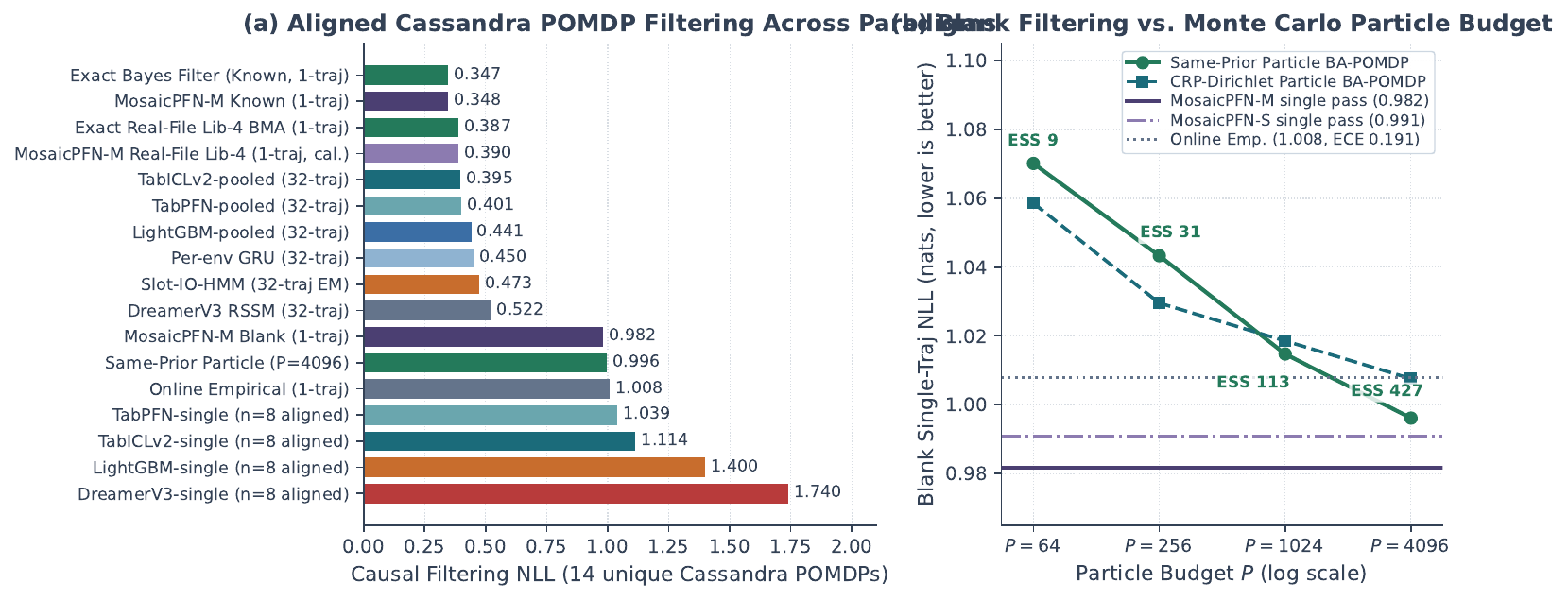}
  \caption{\textbf{Cassandra POMDP filtering and blank-table frontier.} Aligned NLL across information regimes on the left, and single-trajectory blank-library NLL versus Monte Carlo particle filters on the right.}
  \label{fig:pomdp}
\end{figure}

\paragraph{Forward filtering across information regimes}
\Cref{tab:pomdp_main} and \Cref{fig:pomdp} evaluate causal filtering across all $14$ unique compatible Cassandra POMDP environments, stratified by the structural information supplied at test time. When the true table is visible, frozen \mosaicm{} tracks the exact Bayesian filter closely in both NLL and expected calibration error (ECE), keeping calibrated predictive state KL within $0.0006$ nats in \Cref{tab:belief_ptr_cal}. Under Real-file Lib-$4$ distractors, frozen default weights stay close to Exact Lib-$4$ BMA while Exact MAP collapses from premature single-model commitment; optional exact-likelihood calibration further tightens both NLL and pointer accuracy, and $14$-way cross-file identification in \Cref{app:pomdp_detail} preserves $94.0\%$ pointer accuracy.

Masking every table row deactivates the analytical filter and shifts prediction to the learned relational encoder via $g_{\mathrm{ool}}=0.98$. In this Blank single-trajectory regime, a single forward pass matches a $4{,}096$-particle same-prior filter within cross-environment variance (\Cref{app:ci}), cuts online empirical ECE by $2.4\times$, and outperforms single-trajectory tabular PFNs, GBDTs, \textsc{DreamerV3}, and \textsc{GRU} across \Cref{tab:pomdp_main,tab:pomdp_blank}. On a six-environment Cassandra POMDP subset in \Cref{app:p2_llm}, limited-budget LLM program-synthesis baselines inspired by \textsc{WorldCoder} and \textsc{PoE-World} trail information-matched Blank \mosaicm{} ($0.9494$ NLL) and remain far behind Known \mosaicm{} ($0.3671$), while per-environment LoRA-SFT reaches $0.5795$ NLL after six epochs on $32$ training trajectories, beating Blank but still trailing Known.

\subsection{Mechanism Attribution and Causal Table Dependence}
\label{sec:res_ablations}

\begin{table}[t]
  \centering
  \caption{\textbf{Matched-prior architectural attribution ($33.3$M, $24$k steps) with \mosaicm{} reference.} Ptr.\ = pointer accuracy, Rew.\ = Alchemy two-trial reward, MB = peak working memory (megabytes), and def./cal.\ = default/calibrated weights. Bold marks the best value in each column (per probe budget for Ptr.\ $2/4/6$).}
  \label{tab:e1_same_prior}
  \scriptsize
  \setlength{\tabcolsep}{2.5pt}
  \renewcommand{\arraystretch}{1.13}
  \begin{tabularx}{\textwidth}{@{}X r r r r r r r@{}}
    \toprule
    \textbf{Model} & \textbf{Params} & \textbf{Known (KL)$\downarrow$} & \textbf{Lib-$4\downarrow$ (Ptr.$\uparrow$)} & \textbf{Blank (ECE)$\downarrow$} & \textbf{Ptr.\ $2/4/6\,\uparrow$} & \textbf{Rew.\ $2/6\,\uparrow$} & \textbf{MB$\downarrow$} \\
    \midrule
    \textsc{MosaicTF} s$0$ & $33.3$M & $.966\,(.620)$ & $.975\,(52.7\%)$ & $.994\,(.088)$ & $.10/.12/.14$ & $62.7/66.9$ & $3447$ \\
    \mosaics{} no-filter s$0$ & $33.3$M & $.837\,(.492)$ & $.889\,(71.7\%)$ & $\mathbf{.978}\,(.082)$ & $.28/.22/.08$ & $68.1/64.6$ & $\mathbf{271}$ \\
    \mosaics{} s$0$ & $33.3$M & $\mathbf{.348\,(.001)}$ & $.395\,(94.6\%)$ & $.990\,(.082)$ & $.29/\mathbf{.65}/\mathbf{1.00}$ & $70.4/72.9$ & $970$ \\
    \mosaics{} s$1$ & $33.3$M & $\mathbf{.348\,(.001)}$ & $.393\,(94.9\%)$ & $.992\,(.072)$ & $\mathbf{.33}/.62/\mathbf{1.00}$ & $70.3/73.3$ & $970$ \\
    \midrule
    \mosaicm{} ($3$-seed, def.) & $113.6$M & $\mathbf{.348\,(.001)}$ & $.392\,(92.9\%)$ & $.982\,(.080)$ & $.30/.64/\mathbf{1.00}$ & $70.0/73.2$ & $1037$ \\
    \textbf{\mosaicm{} ($3$-seed, cal.)} & $113.6$M & $\mathbf{.348\,(.001)}$ & $\mathbf{.390\,(95.4\%)}$ & $.982\,(.080)$ & $.31/.64/\mathbf{1.00}$ & $\mathbf{71.1/76.1}$ & $1037$ \\
    \bottomrule
  \end{tabularx}
\end{table}

\paragraph{Matched-prior architectural attribution}
\Cref{tab:e1_same_prior} decomposes our architecture by training three matched-$33.3$M models from scratch on the exact same synthetic prior. Flat joint attention in \textsc{MosaicTF} struggles to track hidden states or identify the true rule among distractors while incurring high $L{=}64$ memory cost. Replacing flat pooling with state-indexed prototypes and pointer-mediated attention in filter-free \mosaics{} cuts $L{=}64$ memory by $12.7\times$, substantially lifts Real-file Lib-$4$ pointer accuracy, and already matches full \mosaics{} on blank-library filtering, showing that the relational backbone carries blank-table inference on its own. Adding the stop-gradient local filter on visible rows then closes the remaining multi-step belief-tracking gap, bringing Known and Lib-$4$ filtering near exact Bayes and saturating six-probe Alchemy pointer accuracy while staying $3.55\times$ leaner in memory than \textsc{MosaicTF}. Because the flat and filter-free variants use one seed each, this comparison attributes system-level architectural stages rather than single-factor seed variance.

\paragraph{Frozen pathway interventions and causal table swaps}
\label{sec:design_ablation}
Disabling internal pathways inside frozen \mosaicm{} without retraining (\Cref{tab:design_ablation} in \Cref{app:seq_gates}) confirms the same division of labor. Removing filter log-Bayes factors and scale selection cuts Lib-$4$ pointer accuracy by more than half, and disabling all filter pathways raises Known-table NLL from $0.3475$ to $1.0569$, whereas on Blank Cassandra POMDPs disabling filter channels leaves NLL virtually unchanged (within $10^{-3}$ nats). The routing gate $g_{\mathrm{ool}}$ adjusts automatically across regimes, sitting at $0.00$ on exact libraries, $0.98$ on Blank, and $0.25$ on misspecified biological networks. Causal table swaps on $64$ Kuramoto instances further show that predictions read table contents rather than slot positions: permuting the rows of true tables leaves frozen \mosaicm{} invariant to $3\times 10^{-9}$, whereas replacing tables degrades NLL monotonically from true tables ($0.2675$) through same-family wrong, blank, and cross-family wrong swaps ($1.9534$). A zero-history probe on Cassandra POMDPs (\Cref{tab:pomdp_control}) likewise confirms near-chance pointers before observations arrive.

\subsection{Closed-Loop Control and Empty-Library Rule Reuse}
\label{sec:res_control}

Calibrated rule and state posteriors allow a downstream planner to act under uncertainty rather than commit prematurely to one hypothesis, and allow a lifelong agent to build a reusable library from scratch.

\begin{table}[t]
  \centering
  \caption{\textbf{Empty-library lifelong rule discovery ($L{=}0$ start).} Agents detect novelty, write induced tables back online, and reuse the growing library under fixed or adaptive budgets. Among non-oracle comparators per block, \textbf{bold} (dark green), \underline{underline} (medium green), and light green mark 1st, 2nd, and 3rd (top-2 when $\le 3$ comparators are shown).}
  \label{tab:lifelong_main}
  \scriptsize
  \setlength{\tabcolsep}{4.5pt}
  \renewcommand{\arraystretch}{1.13}
  \begin{tabularx}{\textwidth}{@{}l X r r r@{}}
    \toprule
    \multicolumn{5}{@{}l}{\textbf{Panel A: Symbolic Alchemy ($3$ seeds $\times$ $3$ streams, $48$ episodes; blank AUROC $= 0.958\pm 0.024$)}} \\
    \multicolumn{2}{@{}l}{\textbf{Agent / Write-Back}} & \textbf{Reward$\uparrow$} & \textbf{vs.\ No-Reuse} & \textbf{Phys.\ Steps$\downarrow$} \\
    \midrule
    \multicolumn{2}{@{}l}{True Oracle / Ideal Full-$12$} & $73.84 / 73.49$ & -- & $3.00$ \\
    \multicolumn{2}{@{}l}{\textsc{Empirical + Active Probes}} & \best{$63.07\pm 5.70$} & \best{$+26.5$} & \best{$3.81$} \\
    \multicolumn{2}{@{}l}{\textbf{\mosaicm{} (hybrid, active)}} & \second{$62.56\pm 5.55$} & \second{$+26.0$} & \third{$5.03$} \\
    \multicolumn{2}{@{}l}{\mosaicm{} (neural, active)} & \third{$60.90\pm 4.86$} & \third{$+24.3$} & $5.16$ \\
    \multicolumn{2}{@{}l}{\mosaicm{} (hybrid, random)} & $60.52$ & $+24.0$ & $5.44$ \\
    \multicolumn{2}{@{}l}{\textsc{Empirical + Random Probes}} & $58.44\pm 2.30$ & $+21.9$ & \second{$4.01$} \\
    \multicolumn{2}{@{}l}{No-Reuse (matched / $3$-step / $8$-step)} & $36.57 / 27.2 / 48.2$ & $0.0$ & $5.0 / 3.0 / 8.0$ \\
    \midrule
    \multicolumn{5}{@{}l}{\textbf{Panel B: MiniGrid-Derived $18$-Rule Symbolic Benchmark ($3$ seeds, $54$ episodes, official MiniGrid traces)}} \\
    \textbf{Budget Regime} & \textbf{Agent / Write-Back} & \textbf{Plan Succ.$\uparrow$} & \textbf{Rule Acc.$\uparrow$} & \textbf{Steps / Lib} \\
    \midrule
    \multirow{5}{*}{\textbf{Sparse} ($p{=}8$)}
      & Oracle Lib-$18$ & $94.8\%\pm 1.7\%$ & $95.7\%$ & $7.0 / 18.0$ \\
      & \textbf{\mosaicm{} (hybrid)} & \best{$72.2\%\pm 4.2\%$} & \second{$78.7\%$} & $7.0 / 14.3$ \\
      & \textsc{Empirical Table} & \second{$70.3\%\pm 1.8\%$} & \best{$85.9\%$} & $7.0 / 14.0$ \\
      & \mosaicm{} (pure neural) & $49.7\%\pm 3.3\%$ & $70.6\%$ & $7.0 / 18.7$ \\
      & No-Reuse (hybrid / emp.) & \third{$55.6\% / 59.1\%$} & \third{$74.5\% / 85.9\%$} & $7.0 / 0$ \\
    \midrule
    \multirow{5}{*}{\textbf{Dense} ($p{=}24$)}
      & Oracle Lib-$18$ & $99.2\%\pm 0.2\%$ & $98.8\%$ & $23.0 / 18.0$ \\
      & \textbf{\mosaicm{} (hybrid)} & \best{$87.9\%\pm 3.1\%$} & \second{$94.4\%$} & $23.0 / 14.0$ \\
      & \textsc{Empirical Table} & \second{$86.5\%\pm 3.0\%$} & \best{$97.1\%$} & $23.0 / 15.0$ \\
      & \mosaicm{} (pure neural) & $71.7\%\pm 2.8\%$ & $88.2\%$ & $23.0 / 32.7$ \\
      & No-Reuse (hybrid / emp.) & \third{$75.2\% / 74.1\%$} & \third{$85.0\% / 93.3\%$} & $23.0 / 0$ \\
    \midrule
    \multirow{3}{*}{\textbf{Adaptive}}
      & \textbf{\mosaicm{} (hybrid)} & \best{$88.1\%\pm 2.8\%$} & \best{$93.5\%$} & $22.7 / 14.3$ \\
      & \textsc{Empirical Table} & \second{$82.2\%\pm 2.6\%$} & \second{$93.2\%$} & $\mathbf{15.1} / 13.0$ \\
      & No-Reuse (matched) & $75.2\% / 74.1\%$ & $84.7\% / 93.1\%$ & $22.7 / 0$ \\
    \bottomrule
  \end{tabularx}
\end{table}

\paragraph{Empty-library lifelong rule discovery}
Starting from an empty library, \Cref{tab:lifelong_main} tests whether writing induced tables back between episodes improves closed-loop performance under matched physical budgets. On Alchemy in Panel~A, calibrated hybrid write-back substantially outperforms matched no-reuse, while empirical write-back paired with \mosaicm{} active probes is slightly stronger and uses fewer steps, indicating that on clean deterministic axes persistent library reuse supplies the primary gain. On the MiniGrid-derived $18$-rule benchmark in Panel~B, hybrid write-back outperforms matched no-reuse across every budget and edges empirical write-back on plan success across sparse, dense, and adaptive regimes, although adaptive empirical probing stops earlier. Pure neural write-back trails no-reuse under sparse probing, showing that anchoring visited rows with observed counts is essential to prevent error accumulation as libraries grow.

\begin{figure}[t]
  \centering
  \includegraphics[width=\textwidth]{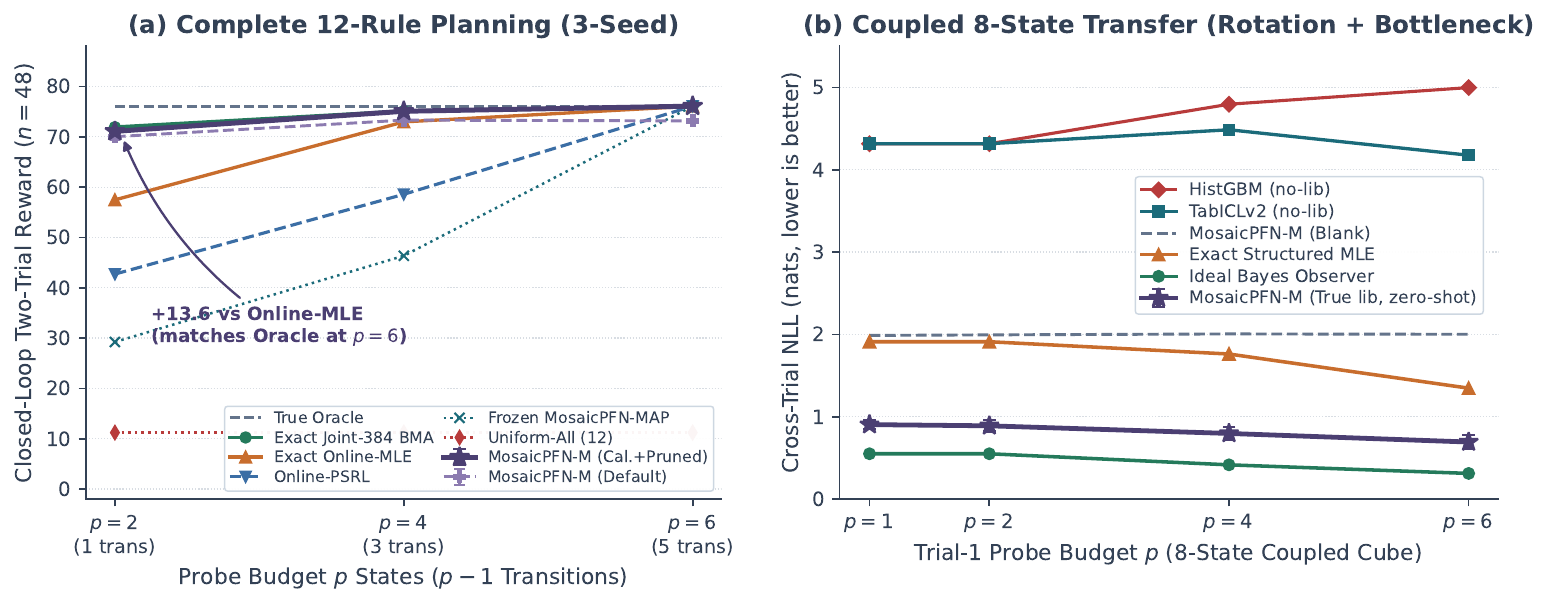}
  \caption{\textbf{Alchemy closed-loop planning and coupled $8$-state prediction.} Two-trial reward across probe budgets under the shared depth-$2$ planner on the left, and coupled $8$-state NLL under rotation and bottlenecks on the right.}
  \label{fig:alchemy}
\end{figure}

\paragraph{Sparse-probe planning and risk-aware stochastic control}
Over the complete $12$-table single-axis Alchemy rule space in \Cref{fig:alchemy} and \Cref{tab:alchemy_main}, sparse interaction separates probabilistic planners from point estimates. After just one transition at $p{=}2$, frozen default \mosaicm{} outperforms both \textsc{Exact Online-MLE} and \textsc{Online-PSRL} by preserving posterior uncertainty across compatible rules, and optional calibration with tail pruning nearly matches exact Joint-$384$ BMA. By $p{=}6$, exact and calibrated-pruned planners reach the ceiling of the fixed depth-$2$ controller, while frozen default remains below that ceiling; on coupled $8$-state chemistries under rotation and random bottlenecks (right panel of \Cref{fig:alchemy}; \Cref{tab:alchemy_regB_full}), \mosaicm{} nearly halves NLL relative to Exact MLE at $p{=}6$. On Real-file Lib-$4$ Cassandra POMDP control in \Cref{tab:pomdp_control}, standard linear-expectation QMDP suffers extreme tail sensitivity on \texttt{bridge-repair.POMDP} due to its $-10^4$ penalty. A belief--pointer swap (\Cref{tab:app_ci_pomdp}) confirms that \mosaicm{}'s state beliefs match exact-pointer control within $0.01$ reward, and switching to risk-aware LCB-QMDP (\Cref{eq:lcb_qmdp}) stabilizes control so calibrated \mosaicm{} closely tracks Exact Lib-$4$ LCB at both risk-aversion settings $\kappa\in\{0.5, 1.0\}$.

\subsection{Scaling, Stress Tests, and Empirical Boundaries}
\label{sec:res_scaling}

\begin{figure}[t]
  \centering
  \includegraphics[width=\textwidth]{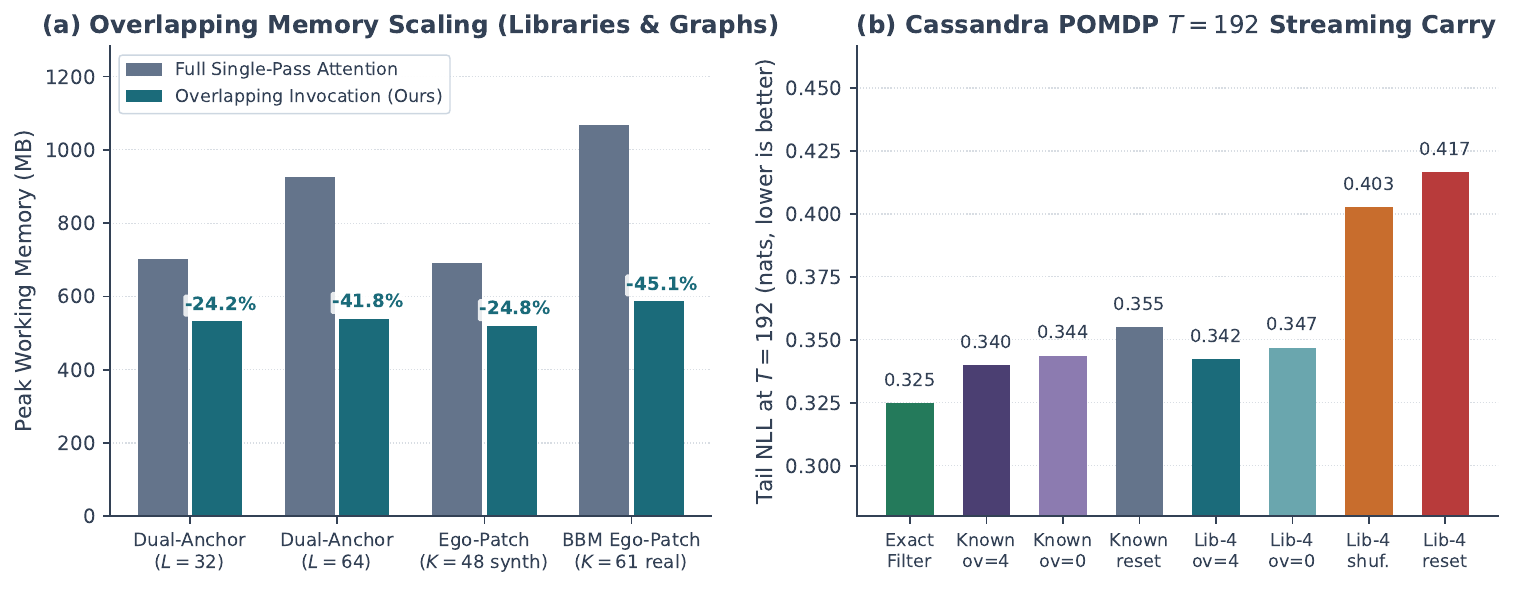}
  \caption{\textbf{Overlapping inference reduces peak memory and preserves accuracy across long horizons.} Peak working memory on Biodivine BBM and library sweeps on the left, alongside $T{=}192$ sliding-carry NLL across Cassandra POMDPs on the right.}
  \label{fig:seq_amort}
\end{figure}

\paragraph{Where the tabular interface scales}
Frozen \mosaicm{} detects unseen rules cleanly, reaching novelty gate area under the receiver operating characteristic curve (AUROC) $0.874$ on matched-$L{=}14$ Cassandra POMDPs and $1.000$ on matched-$L{=}6$ Alchemy. Across $T{=}192$ Cassandra POMDP episodes in the right panel of \Cref{fig:seq_amort}, passing a $4$-step overlapping per-slot carry consistently beats resetting carry across blocks in both Known and Lib-$4$ regimes, demonstrating that belief and rule state persist without quadratic attention cost. Across the $12$ Biodivine Boolean networks in \Cref{tab:bbm_main} (\Cref{app:bbm_detail}), overlapping $2$-hop ego-patches cut $K{=}61$ peak memory by $45.1\%$ (left panel of \Cref{fig:seq_amort}) while matching full inference within $0.001$ nats on both cold-start and dense NLL. Analytical \textsc{Consistent-Rule BMA} still leads cold-start rollout and parent-conditioned \textsc{TabICLv2} leads dense observation on seven of twelve networks, so we do not claim an overall accuracy lead on this suite. Under dense observation, however, frozen default Ego-Patch \mosaicm{} outperforms both \textsc{Consistent-Rule BMA} and sharp calibration because learned decoding absorbs the mean $13.7\%$ rule-projection mismatch.

\paragraph{High-dimensional stress test and applicability boundaries}
On an in-prior stress test of $K{=}6, m{=}6$ coupled rings spanning $46{,}656$ joint states (\Cref{fig:ctrl_ablation}; \Cref{tab:smc_coupled} in \Cref{app:seq_gates}), Bootstrap Particle Filters collapse to $1.8\%$ effective sample size (ESS) even at $N{=}2{,}048$. A single zero-particle \mosaicm{} pass beats a $128$-particle Bootstrap PF in both NLL and ECE, and using \mosaicm{} beliefs as a defensive SMC proposal lifts $N{=}128$ ESS to $10.4\%$ while approaching the closed-form \textsc{LocalOptPF} NLL ceiling ($1.0688$ vs.\ $1.0470$; ESS $10.4\%$ vs.\ $32.9\%$) that requires exact known local tables. Conversely, continuous pairwise-force physics, open-vocabulary spatial rewrites such as \textsc{XLand-MiniGrid} and \textsc{AutumnBench}, and quantized continuous ODEs lie outside or near the edge of discrete operator tables; in \Cref{app:applicability}, frozen \mosaicm{} trails a fitted binned-HMM reference on quantized ODEs by $0.09\text{--}0.15$ nats.

\section{Discussion, Limitations, and Conclusion}
\label{sec:conclusion}

A stochastic behavioral operator table separates what an object does from how it connects to other objects while preserving uncertainty over both transitions and emissions. This separation lets \mosaicpfn{} use the output of one inference problem as the input to another: it infers a missing rule from a partial trace, then executes that rule in a new layout or hands it directly to an external Bayesian solver that never participated in learning. Only the table passes between layouts.

Across four public suites, one frozen relational PFN spans known, ambiguous, and unseen rules without test-time weight updates. On Cassandra POMDPs, analytical propagation on visible rows tracks exact Bayesian filtering closely, while learned relational inference carries blank-library filtering and completes half-masked tables from sparse probes to outperform Baum--Welch EM under short interaction, with EM catching up by $32$ steps. On Alchemy, transferring only an induced table improves fresh-layout prediction, and frozen default posteriors outperform single-hypothesis MLE and PSRL planners under sparse probing. Starting from an empty library, hybrid write-back improves over matched no-reuse in both Alchemy and MiniGrid, while overlapping carries and ego-patches scale the same frozen checkpoint to $T{=}192$ streaming, $61$-gene biological networks, and an in-prior $46{,}656$-state coupled-ring stress test.

\paragraph{Limitations}
\begin{enumerate}[leftmargin=1.5em,itemsep=2pt,topsep=3pt]
  \item \textbf{Finite discrete arity and continuous physics.} Behavioral operator tables target discrete local dynamics with $m\le 16$, $A,Y\le 12$, and at most three projected regulators. Higher-indegree biological networks incur projection mismatch on a minority of genes, and continuous pairwise-force physics, open-vocabulary grid rules, or quantized continuous ODEs lie outside or near the boundary of discrete lookup tables (\Cref{app:applicability}).
  \item \textbf{Calibration trade-off.} Exact-likelihood calibration sharpens clean candidate libraries, whereas frozen default weights better absorb rule-projection mismatch on Biodivine BBM. Choosing between them currently relies on knowing whether supplied tables are exact or approximate.
  \item \textbf{Lifelong write-back and sample efficiency.} Pure neural write-back accumulates errors under long empty-library streams and requires hybrid consolidation with observed counts on visited rows; on clean deterministic Alchemy axes, empirical write-back with active probes remains slightly faster than hybrid write-back. Whether a learned library reduces the total number of actions required to solve open-ended control tasks remains an open question.
\end{enumerate}

Taken together, these results show when an explicit tabular interface pays off: whenever an environment is built from bounded discrete local dynamics that recur across layouts, a pretrained PFN can infer a standalone stochastic rule from sparse interaction and hand it off cleanly to new scenes or external solvers.

\clearpage
\bibliographystyle{plainnat}
\bibliography{references}

@inproceedings{muller2022transformers,
  title     = {Transformers Can Do {Bayesian} Inference},
  author    = {M{\"u}ller, Samuel and Hollmann, Noah and Pineda Arango, Sebastian and Grabocka, Josif and Hutter, Frank},
  booktitle = {International Conference on Learning Representations (ICLR)},
  year      = {2022}
}

@inproceedings{hollmann2023tabpfn,
  title     = {{TabPFN}: A Transformer That Solves Small Tabular Classification Problems in a Second},
  author    = {Hollmann, Noah and M{\"u}ller, Samuel and Eggensperger, Katharina and Hutter, Frank},
  booktitle = {International Conference on Learning Representations (ICLR)},
  year      = {2023}
}

@article{hollmann2025accurate,
  title     = {Accurate Predictions on Small Data with a Tabular Foundation Model},
  author    = {Hollmann, Noah and M{\"u}ller, Samuel and Purucker, Lennart and Krishnakumar, Arjun and K{\"o}rfer, Max and Hoo, Shi Bin and Schirrmeister, Robin Tibor and Hutter, Frank},
  journal   = {Nature},
  volume    = {637},
  pages     = {319--326},
  year      = {2025}
}

@inproceedings{qu2025tabicl,
  title     = {{TabICL}: A Tabular Foundation Model for In-Context Learning on Large Data},
  author    = {Qu, Jingang and Holzm{\"u}ller, David and Varoquaux, Ga{\"e}l and Le Morvan, Marine},
  booktitle = {International Conference on Machine Learning (ICML)},
  volume    = {267},
  pages     = {50817--50847},
  year      = {2025}
}

@inproceedings{qu2026tabiclv2,
  title     = {{TabICLv2}: A Better, Faster, Scalable, and Open Tabular Foundation Model},
  author    = {Qu, Jingang and Holzm{\"u}ller, David and Varoquaux, Ga{\"e}l and Le Morvan, Marine},
  booktitle = {International Conference on Machine Learning (ICML)},
  volume    = {306},
  pages     = {102477--102555},
  year      = {2026}
}

@inproceedings{muller2025position,
  title     = {Position: The Future of {Bayesian} Prediction Is Prior-Fitted},
  author    = {M{\"u}ller, Samuel and Reuter, Arik and Hollmann, Noah and R{\"u}gamer, David and Hutter, Frank},
  booktitle = {International Conference on Machine Learning (ICML)},
  volume    = {267},
  pages     = {81861--81875},
  year      = {2025}
}

@article{hoo2026tabpfnts,
  title   = {From Tables to Time: Extending {TabPFN-v2} to Time Series Forecasting},
  author  = {Hoo, Shi Bin and M{\"u}ller, Samuel and Salinas, David and Hutter, Frank},
  journal = {Transactions on Machine Learning Research (TMLR)},
  eprint  = {2501.02945},
  year    = {2026}
}

@inproceedings{roverato2026dynapfn,
  title     = {{DynaPFN}: Zero-Shot Dynamical System Forecasting with Tabular Prior-Fitted Networks},
  author    = {Roverato, Chiara and Cotnareanu, Joseph and Piantanida, Pablo and Oreshkin, Boris and Coates, Mark},
  booktitle = {Advances in Neural Information Processing Systems (NeurIPS)},
  year      = {2026}
}

@inproceedings{moroshan2026tempopfn,
  title     = {{TempoPFN}: Synthetic Pre-training of Linear {RNNs} for Zero-shot Time Series Forecasting},
  author    = {Moroshan, Vladyslav and Siems, Julien and Zela, Arber and Carstensen, Timur and Hutter, Frank},
  booktitle = {Advances in Neural Information Processing Systems (NeurIPS)},
  year      = {2026},
  note      = {arXiv:2510.25502}
}

@inproceedings{schiff2026icrrl,
  title     = {{ICR-RL}: Deep Reinforcement Learning via In-Context-Regression},
  author    = {Schiff, David and Lindenbaum, Ofir and Efroni, Yonathan},
  booktitle = {International Conference on Machine Learning (ICML)},
  year      = {2026},
  note      = {arXiv:2509.11259}
}

@article{zighem2026rlfm,
  title   = {Reinforcement Learning Foundation Models Should Already Be A Thing},
  author  = {Zighem, Abdelrahman and Vie, Jill-J{\^e}nn},
  journal = {arXiv preprint arXiv:2606.18812},
  year    = {2026}
}

@article{lee2026tabfmwm,
  title   = {An Evaluation of Tabular Foundation Models as Training-Free World Models},
  author  = {Lee, Xian Yeow and Takase, Ryoichi and Farahat, Ahmed},
  journal = {arXiv preprint arXiv:2611.11921},
  year    = {2026}
}

@article{bergna2026decoupled,
  title   = {Decoupled {PFNs}: Identifiable Epistemic-Aleatoric Decomposition via Structured Synthetic Priors},
  author  = {Bergna, Richard and Depeweg, Stefan and Hern{\'a}ndez-Lobato, Jos{\'e} Miguel},
  journal = {arXiv preprint arXiv:2605.06413},
  year    = {2026}
}

@inproceedings{tabclustpfn2026,
  title     = {{TabClustPFN}: A Prior-data Fitted Network for Tabular Data Clustering},
  author    = {Zhao, Tianqi and Wang, Guanyang and Tan, Yan Shuo and Zhang, Qiong},
  booktitle = {Advances in Neural Information Processing Systems (NeurIPS)},
  eprint    = {2601.21656},
  year      = {2026}
}

@inproceedings{pakman2019neural,
  title     = {Neural Clustering Processes},
  author    = {Pakman, Ari and Wang, Yueqi and Mitelut, Catalin and Lee, JinHyung and Paninski, Liam},
  booktitle = {International Conference on Machine Learning (ICML)},
  volume    = {119},
  pages     = {7455--7465},
  year      = {2020}
}

@inproceedings{beal2002infinite,
  title     = {The Infinite Hidden {Markov} Model},
  author    = {Beal, Matthew J. and Ghahramani, Zoubin and Rasmussen, Carl E.},
  booktitle = {Advances in Neural Information Processing Systems (NeurIPS)},
  volume    = {14},
  pages     = {577--584},
  year      = {2002}
}

@article{teh2006hierarchical,
  title   = {Hierarchical {Dirichlet} Processes},
  author  = {Teh, Yee Whye and Jordan, Michael I. and Beal, Matthew J. and Blei, David M.},
  journal = {Journal of the American Statistical Association},
  volume  = {101},
  number  = {476},
  pages   = {1566--1581},
  year    = {2006}
}

@inproceedings{fox2008hdp,
  title     = {An {HDP-HMM} for Systems with State Persistence},
  author    = {Fox, Emily B. and Sudderth, Erik B. and Jordan, Michael I. and Willsky, Alan S.},
  booktitle = {International Conference on Machine Learning (ICML)},
  pages     = {312--319},
  year      = {2008}
}

@inproceedings{doshivelez2009infinite,
  title     = {The Infinite Partially Observable {Markov} Decision Process},
  author    = {Doshi-Velez, Finale},
  booktitle = {Advances in Neural Information Processing Systems (NeurIPS)},
  volume    = {22},
  pages     = {477--485},
  year      = {2009}
}

@article{doshivelez2015bayesian,
  title   = {{Bayesian} Nonparametric Methods for Partially-Observable Reinforcement Learning},
  author  = {Doshi-Velez, Finale and Pfau, David and Wood, Frank and Roy, Nicholas},
  journal = {IEEE Transactions on Pattern Analysis and Machine Intelligence},
  volume  = {37},
  number  = {2},
  pages   = {394--407},
  year    = {2015},
  doi     = {10.1109/TPAMI.2013.191}
}

@inproceedings{katt2017learning,
  title     = {Learning in {POMDPs} with {Monte Carlo} Tree Search},
  author    = {Katt, Sammie and Oliehoek, Frans A. and Amato, Christopher},
  booktitle = {International Conference on Machine Learning (ICML)},
  pages     = {1819--1827},
  year      = {2017}
}

@article{zintgraf2021varibad,
  title   = {{VariBAD}: Variational {Bayes}-Adaptive Deep {RL} via Meta-Learning},
  author  = {Zintgraf, Luisa and Schulze, Sebastian and Lu, Cong and Feng, Leo and Igl, Maximilian and Shiarlis, Kyriacos and Gal, Yarin and Hofmann, Katja and Whiteson, Shimon},
  journal = {Journal of Machine Learning Research},
  volume  = {22},
  number  = {289},
  pages   = {1--39},
  year    = {2021}
}

@inproceedings{kipf2018neural,
  title     = {Neural Relational Inference for Interacting Systems},
  author    = {Kipf, Thomas and Fetaya, Ethan and Wang, Kuan-Chieh and Welling, Max and Zemel, Richard},
  booktitle = {International Conference on Machine Learning (ICML)},
  volume    = {80},
  pages     = {2688--2697},
  year      = {2018}
}

@inproceedings{foster2021deep,
  title     = {Deep Adaptive Design: Amortizing Sequential {Bayesian} Experimental Design},
  author    = {Foster, Adam and Ivanova, Desi R. and Malik, Ilyas and Rainforth, Tom},
  booktitle = {International Conference on Machine Learning (ICML)},
  volume    = {139},
  pages     = {3384--3395},
  year      = {2021}
}

@inproceedings{ivanova2021implicit,
  title     = {Implicit Deep Adaptive Design: Policy-Based Experimental Design without Likelihoods},
  author    = {Ivanova, Desi R. and Foster, Adam and Kleinegesse, Steven and Gutmann, Michael U. and Rainforth, Tom},
  booktitle = {Advances in Neural Information Processing Systems (NeurIPS)},
  volume    = {34},
  pages     = {25785--25798},
  year      = {2021}
}

@inproceedings{deistler2022truncated,
  title     = {Truncated Proposals for Scalable and Hassle-Free Simulation-Based Inference},
  author    = {Deistler, Michael and Gon{\c{c}}alves, Pedro J. and Macke, Jakob H.},
  booktitle = {Advances in Neural Information Processing Systems (NeurIPS)},
  volume    = {35},
  pages     = {23135--23149},
  year      = {2022}
}

@inproceedings{chang2025amortized,
  title     = {Amortized Probabilistic Conditioning for Optimization, Simulation and Inference},
  author    = {Chang, Paul Edmund and Loka, Nasrulloh Ratu Bagus Satrio and Huang, Daolang and Remes, Ulpu and Kaski, Samuel and Acerbi, Luigi},
  booktitle = {International Conference on Artificial Intelligence and Statistics (AISTATS)},
  volume    = {258},
  pages     = {703--711},
  year      = {2025}
}

@inproceedings{whittle2026distribution,
  title     = {Distribution Transformers: Fast Approximate {Bayesian} Inference With On-The-Fly Prior Adaptation},
  author    = {Whittle, George and Ziomek, Juliusz and Rawling, Jacob Henry and Osborne, Michael A.},
  booktitle = {International Conference on Machine Learning (ICML)},
  volume    = {306},
  pages     = {134877--134896},
  year      = {2026}
}

@inproceedings{yang2026priorguide,
  title     = {{PriorGuide}: Test-Time Prior Adaptation for Simulation-Based Inference},
  author    = {Yang, Yang and Rissanen, Severi and Chang, Paul E. and Loka, Nasrulloh and Huang, Daolang and Solin, Arno and Heinonen, Markus and Acerbi, Luigi},
  booktitle = {International Conference on Learning Representations (ICLR)},
  year      = {2026}
}

@article{mittal2025iterative,
  title   = {Iterative Amortized Inference: Unifying In-Context Learning and Learned Optimizers},
  author  = {Mittal, Sarthak and Mahajan, Divyat and Lajoie, Guillaume and Pezeshki, Mohammad},
  journal = {arXiv preprint arXiv:2510.11471},
  year    = {2025}
}

@inproceedings{wang2021alchemy,
  title     = {{Alchemy}: A Benchmark and Analysis Toolkit for Meta-Reinforcement Learning Agents},
  author    = {Wang, Jane X. and King, Michael and Porcel, Nicolas and Kurth-Nelson, Zeb and Zhu, Tina and Deck, Charlie and Choy, Peter and Cassin, Mary and Reynolds, Malcolm and Song, Francis and Buttimore, Gavin and Reichert, David P. and Rabinowitz, Neil and Matthey, Loic and Hassabis, Demis and Lerchner, Alexander and Botvinick, Matthew},
  booktitle = {Proceedings of the Neural Information Processing Systems Track on Datasets and Benchmarks},
  year      = {2021}
}

@inproceedings{morad2023popgym,
  title     = {{POPGym}: Benchmarking Partially Observable Reinforcement Learning},
  author    = {Morad, Steven and Kortvelesy, Ryan and Bettini, Matteo and Liwicki, Stephan and Prorok, Amanda},
  booktitle = {International Conference on Learning Representations (ICLR)},
  year      = {2023}
}

@inproceedings{nikulin2024xland,
  title     = {{XLand-MiniGrid}: Scalable Meta-Reinforcement Learning Environments in {JAX}},
  author    = {Nikulin, Alexander and Kurenkov, Vladislav and Zisman, Ilya and Agarkov, Artem and Sinii, Viacheslav and Kolesnikov, Sergey},
  booktitle = {Advances in Neural Information Processing Systems (NeurIPS)},
  volume    = {37},
  pages     = {43809--43835},
  year      = {2024}
}

@inproceedings{tang2024worldcoder,
  title     = {{WorldCoder}, a Model-Based {LLM} Agent: Building World Models by Writing Code and Interacting with the Environment},
  author    = {Tang, Hao and Key, Darren and Ellis, Kevin},
  booktitle = {Advances in Neural Information Processing Systems (NeurIPS)},
  volume    = {37},
  year      = {2024}
}

@inproceedings{dainese2024codeworld,
  title     = {Generating Code World Models with Large Language Models Guided by {Monte Carlo} Tree Search},
  author    = {Dainese, Nicola and Merler, Matteo and Alakuijala, Minttu and Marttinen, Pekka},
  booktitle = {Advances in Neural Information Processing Systems (NeurIPS)},
  volume    = {37},
  year      = {2024}
}

@inproceedings{poeworld2025,
  title     = {{PoE-World}: Compositional World Modeling with Products of Programmatic Experts},
  author    = {Piriyakulkij, Wasu Top and Liang, Yichao and Tang, Hao and Weller, Adrian and Kryven, Marta and Ellis, Kevin},
  booktitle = {Advances in Neural Information Processing Systems (NeurIPS)},
  volume    = {38},
  year      = {2025}
}

@inproceedings{khan2026onelife,
  title     = {One Life to Learn: Inferring Symbolic World Models for Stochastic Environments from Unguided Exploration},
  author    = {Khan, Zaid and Prasad, Archiki and Stengel-Eskin, Elias and Cho, Jaemin and Bansal, Mohit},
  booktitle = {International Conference on Learning Representations (ICLR)},
  year      = {2026}
}

@inproceedings{autumnbench2025,
  title     = {Benchmarking World-Model Learning with Environment-Level Queries},
  author    = {Warrier, Archana and Nguyen, Dat and Naim, Michelangelo and Jain, Moksh and Liang, Yichao and Schroeder, Karen and Yang, Cambridge and Tenenbaum, Joshua B. and Vollmer, Sebastian Josef and Ellis, Kevin and Tavares, Zenna},
  booktitle = {International Conference on Machine Learning (ICML)},
  volume    = {306},
  pages     = {133215--133246},
  year      = {2026}
}

@inproceedings{ke2017lightgbm,
  title     = {{LightGBM}: A Highly Efficient Gradient Boosting Decision Tree},
  author    = {Ke, Guolin and Meng, Qi and Finley, Thomas and Wang, Taifeng and Chen, Wei and Ma, Weidong and Ye, Qiwei and Liu, Tie-Yan},
  booktitle = {Advances in Neural Information Processing Systems (NeurIPS)},
  volume    = {30},
  pages     = {3146--3154},
  year      = {2017}
}

@article{hudovernik2026kumorfm2,
  title   = {{KumoRFM-2}: Scaling Foundation Models for Relational Learning},
  author  = {Hudovernik, Valter and L{\'o}pez, Federico and Kocijan, Vid and Nitta, Akihiro and Lenssen, Jan Eric and Leskovec, Jure and Fey, Matthias},
  journal = {arXiv preprint arXiv:2604.12596},
  year    = {2026}
}

@inproceedings{ranjan2026relational,
  title     = {Relational Transformer: Toward Zero-Shot Foundation Models for Relational Data},
  author    = {Ranjan, Rishabh and Hudovernik, Valter and Znidar, Mark and Kanatsoulis, Charilaos and Upendra, Roshan and Mohammadi, Mahmoud and Meyer, Joe and Palczewski, Tom and Guestrin, Carlos and Leskovec, Jure},
  booktitle = {International Conference on Learning Representations (ICLR)},
  year      = {2026}
}

@inproceedings{kothapalli2026plurel,
  title     = {{PluRel}: Synthetic Data unlocks Scaling Laws for Relational Foundation Models},
  author    = {Kothapalli, Vignesh and Ranjan, Rishabh and Hudovernik, Valter and Dwivedi, Vijay Prakash and Hoffart, Johannes and Guestrin, Carlos and Leskovec, Jure},
  booktitle = {International Conference on Machine Learning (ICML)},
  volume    = {306},
  pages     = {60430--60446},
  year      = {2026}
}

@article{forbat2026relicl,
  title   = {{RelICL}: Training-free Relational Learning with Tabular Foundation Models},
  author  = {Forbat, Simon and Gemulla, Rainer},
  journal = {arXiv preprint arXiv:2610.01725},
  year    = {2026}
}

@inproceedings{park2026pdepfn,
  title     = {{PDE-PFN}: Prior-Data Fitted Neural {PDE} Solver},
  author    = {Park, Jaehyeon and Kang, Mingu and Lee, Dongseok and Cho, Woojin and Lee, Kookjin and Gruber, Anthony and Hong, Youngjoon and Park, Noseong},
  booktitle = {Advances in Neural Information Processing Systems (NeurIPS)},
  year      = {2026}
}

@inproceedings{ha2018world,
  title     = {Recurrent World Models Facilitate Policy Evolution},
  author    = {Ha, David and Schmidhuber, J{\"u}rgen},
  booktitle = {Advances in Neural Information Processing Systems (NeurIPS)},
  volume    = {31},
  pages     = {2450--2462},
  year      = {2018}
}

@article{hafner2023dreamerv3,
  title   = {Mastering Diverse Control Tasks through World Models},
  author  = {Hafner, Danijar and Pasukonis, Jurgis and Ba, Jimmy and Lillicrap, Timothy},
  journal = {Nature},
  volume  = {640},
  pages   = {647--653},
  year    = {2025},
  doi     = {10.1038/s41586-025-08744-2}
}

@misc{li2025wordworld,
  title         = {From Word to World: Can Large Language Models be Implicit Text-based World Models?},
  author        = {Li, Yixia and Wang, Hongru and Qiu, Jiahao and Yin, Zhenfei and Zhang, Dongdong and Qian, Cheng and Li, Zeping and Ma, Pony and Chen, Guanhua and Ji, Heng},
  year          = {2025},
  eprint        = {2512.18832},
  archivePrefix = {arXiv},
  primaryClass  = {cs.CL},
  url           = {https://arxiv.org/abs/2512.18832}
}

@book{nystrom2014game,
  title     = {Game Programming Patterns},
  author    = {Nystrom, Robert},
  publisher = {Genever Benning},
  year      = {2014}
}

@inproceedings{kansky2017schema,
  title     = {Schema Networks: Zero-shot Transfer with a Generative Causal Model of Intuitive Physics},
  author    = {Kansky, Ken and Silver, Tom and M{\'e}ly, David A. and Eldawy, Mohamed and L{\'a}zaro-Gredilla, Miguel and Lou, Xinghua and Dorfman, Nimrod and Sidor, Szymon and Phoenix, Scott and George, Dileep},
  booktitle = {Proceedings of the 34th International Conference on Machine Learning (ICML)},
  pages     = {1809--1818},
  year      = {2017}
}

@inproceedings{goyal2021neural,
  title     = {Neural Production Systems},
  author    = {Goyal, Anirudh and Didolkar, Aniket and Ke, Nan Rosemary and Blundell, Charles and Beaudoin, Philippe and Heess, Nicolas and Mozer, Michael C. and Bengio, Yoshua},
  booktitle = {Advances in Neural Information Processing Systems (NeurIPS)},
  volume    = {34},
  pages     = {25673--25687},
  year      = {2021}
}

@incollection{moore1956gedanken,
  title     = {Gedanken-Experiments on Sequential Machines},
  author    = {Moore, Edward F.},
  editor    = {Shannon, Claude E. and McCarthy, John},
  booktitle = {Automata Studies},
  publisher = {Princeton University Press},
  pages     = {129--153},
  year      = {1956},
  url       = {https://www.cs.cmu.edu/~cdm/resources/Moore1956-gedanken-experiments.pdf}
}

@article{peyriere2023moore,
  title     = {{Moore} Machines Duality},
  author    = {Peyri{\`e}re, Jacques},
  journal   = {Theoretical Computer Science},
  volume    = {951},
  pages     = {113774},
  year      = {2023},
  doi       = {10.1016/j.tcs.2023.113774}
}

@inproceedings{kipf2020contrastive,
  title     = {Contrastive Learning of Structured World Models},
  author    = {Kipf, Thomas and van der Pol, Elise and Welling, Max},
  booktitle = {International Conference on Learning Representations (ICLR)},
  year      = {2020},
  url       = {https://arxiv.org/abs/1911.12247}
}

@inproceedings{wu2023slotformer,
  title     = {{SlotFormer}: Unsupervised Visual Dynamics Simulation with Object-Centric Models},
  author    = {Wu, Ziyi and Dvornik, Nikita and Greff, Klaus and Kipf, Thomas and Garg, Animesh},
  booktitle = {International Conference on Learning Representations (ICLR)},
  year      = {2023},
  url       = {https://arxiv.org/abs/2210.05861}
}

@inproceedings{ellis2021dreamcoder,
  title     = {{DreamCoder}: Bootstrapping Inductive Program Synthesis with Wake-Sleep Library Learning},
  author    = {Ellis, Kevin and Wong, Catherine and Nye, Maxwell and Sabl{\'e}-Meyer, Mathias and Morales, Lucas and Hewitt, Luke and Cary, Luc and Solar-Lezama, Armando and Tenenbaum, Joshua B.},
  booktitle = {Proceedings of the 42nd ACM SIGPLAN International Conference on Programming Language Design and Implementation (PLDI)},
  pages     = {835--850},
  year      = {2021},
  doi       = {10.1145/3453483.3454080}
}

@inproceedings{lorch2022amortized,
  title     = {Amortized Inference for Causal Structure Learning},
  author    = {Lorch, Lars and Sussex, Scott and Rothfuss, Jonas and Krause, Andreas and Sch{\"o}lkopf, Bernhard},
  booktitle = {Advances in Neural Information Processing Systems (NeurIPS)},
  volume    = {35},
  year      = {2022},
  url       = {https://arxiv.org/abs/2205.12934}
}

@inproceedings{laskin2023distillation,
  title     = {In-Context Reinforcement Learning with Algorithm Distillation},
  author    = {Laskin, Michael and Wang, Luyu and Oh, Junhyuk and Parisotto, Emilio and Spencer, Stephen and Steigerwald, Richie and Strouse, DJ and Hansen, Steven and Filos, Angelos and Brooks, Ethan and Gazeau, Maxime and Sahni, Himanshu and Singh, Satinder and Mnih, Volodymyr},
  booktitle = {International Conference on Learning Representations (ICLR)},
  year      = {2023},
  url       = {https://iclr.cc/virtual/2023/oral/12612}
}

@inproceedings{lee2023dpt,
  title     = {Supervised Pretraining Can Learn In-Context Reinforcement Learning},
  author    = {Lee, Jonathan and Xie, Annie and Pacchiano, Aldo and Chandak, Yash and Finn, Chelsea and Nachum, Ofir and Brunskill, Emma},
  booktitle = {Advances in Neural Information Processing Systems (NeurIPS)},
  volume    = {36},
  year      = {2023},
  url       = {https://arxiv.org/abs/2306.14892}
}

@phdthesis{cassandra1998pomdp,
  title  = {Exact and Approximate Algorithms for Partially Observable {Markov} Decision Processes},
  author = {Cassandra, Anthony R.},
  school = {Brown University},
  year   = {1998},
  note   = {\url{https://www.pomdp.org/examples/}}
}

@inproceedings{littman1995qmdp,
  title     = {Learning Policies for Partially Observable Environments: Scaling Up},
  author    = {Littman, Michael L. and Cassandra, Anthony R. and Kaelbling, Leslie Pack},
  booktitle = {International Conference on Machine Learning (ICML)},
  pages     = {362--370},
  year      = {1995}
}

@inproceedings{pastva2023biodivine,
  title     = {Biodivine {Boolean} Models: A Benchmark Suite of Real-World Biological Regulatory Networks},
  author    = {Pastva, Samuel and {\v{S}}afr{\'a}nek, David and Bene{\v{s}}, Nikola and Brim, Lubo{\v{s}}},
  booktitle = {Computational Methods in Systems Biology (CMSB)},
  year      = {2023},
  note      = {\url{https://github.com/sybila/biodivine-boolean-models}}
}

@inproceedings{chevalier2023minigrid,
  title     = {Minigrid \& {Miniworld}: Modular \& Customizable Reinforcement Learning Environments for Goal-Oriented Tasks},
  author    = {Chevalier-Boisvert, Maxime and Dai, Bolun and Towers, Mark and Perez-Vicente, Rodrigo and Willems, Lucas and Lahlou, Salem and Pal, Suman and Castro, Pablo Samuel and Terry, Jordan},
  booktitle = {Advances in Neural Information Processing Systems (NeurIPS) Datasets and Benchmarks},
  year      = {2023}
}

@inproceedings{diuk2008oomdp,
  title     = {An Object-Oriented Representation for Efficient Reinforcement Learning},
  author    = {Diuk, Carlos and Cohen, Andre and Littman, Michael L.},
  booktitle = {Proceedings of the 25th International Conference on Machine Learning (ICML)},
  pages     = {240--247},
  year      = {2008}
}

@inproceedings{katt2019factored,
  title     = {Bayesian Reinforcement Learning in Factored {POMDPs}},
  author    = {Katt, Sammie and Oliehoek, Frans A. and Amato, Christopher},
  booktitle = {Proceedings of the 18th International Conference on Autonomous Agents and MultiAgent Systems (AAMAS)},
  pages     = {7--15},
  year      = {2019}
}

@article{du2023optimalfiltering,
  title   = {Can Transformers Learn Optimal Filtering for Unknown Systems?},
  author  = {Du, Zhe and Balim, Haldun and Oymak, Samet and Ozay, Necmiye},
  journal = {IEEE Control Systems Letters},
  volume  = {7},
  pages   = {3525--3530},
  year    = {2023}
}

@article{akram2024implicit,
  title   = {Transformers as Implicit State Estimators: In-Context Learning in Dynamical Systems},
  author  = {Akram, Usman and Vikalo, Haris},
  journal = {arXiv preprint arXiv:2410.16546},
  year    = {2024}
}

@inproceedings{karkus2017qmdpnet,
  title     = {{QMDP-Net}: Deep Learning for Planning under Partial Observability},
  author    = {Karkus, Peter and Hsu, David and Lee, Wee Sun},
  booktitle = {Advances in Neural Information Processing Systems (NeurIPS)},
  year      = {2017}
}

\clearpage
\appendix
\section{Method Details}
\label{app:method}

Two indices play different roles throughout inference. A slot $k$ identifies an object in the trace, whereas a table $\ell$ specifies a rule that several objects can share. The pointer links them. \Cref{tab:notation} lists the quantities used across sections; \Cref{app:algorithms} gives the order of computation.

\begin{table}[!ht]
  \centering
  \caption{\textbf{Reading the notation.} A reset segment belongs to the environment. A block is a window chosen by the model for processing the trace.}
  \label{tab:notation}
  \small
  \renewcommand{\arraystretch}{1.13}
  \begin{tabularx}{\textwidth}{@{}l l >{\raggedright\arraybackslash}X@{}}
    \toprule
    \textbf{Quantity} & \textbf{Notation} & \textbf{Meaning} \\
    \midrule
    Trace & $\ctraj{\calC},\ t,k$ & Step $t$ of $T$ and slot $k$ of $K$. \\
    Local variables & $\ctraj{z_{t,k},u_{t,k},y_{t,k}}$ & Hidden state, effective input, and emitted observation. \\
    Library & $\ctab{\calL},\ \ctab{\calT_\ell}$ & Table $\ell$ of $L$, with $R=mA$ rows keyed by $(z,u)$ and initial belief $b_0$. \\
    Rule & $\ctab{\mathbf p_z},\ \ctab{\mathbf p_y}$ & Continuous next-state kernel $\mathbf p_z(\cdot\mid z,u)$ and emission kernel $\mathbf p_y(\cdot\mid z,u)$. \\
    Anchor & $v_r \in [0,1]$ & Row visibility/soft-anchor confidence ($1$ ground truth, $0$ masked, $(0,1)$ soft anchor). \\
    Coupling & $\cptr{E_{j,k}}$ & Directed edge from slot $j$ to slot $k$. \\
    Assignment & $\cptr{c_{s,k}},\ \cptr{\hat\pi_{s,k,\ell}}$ & Table used by slot $k$ in segment $s$ and its predicted probability for candidate $\ell$. \\
    Missing rule & $\crec{\ell^\star},\ \ctab{\calT^\star}$ & Index of a blank entry and the unknown table it represents. \\
    Streaming & $\ctraj{\calC_b},\ \crec{\mathbf S^{(b)}}$ & Block $b$ of length $T_b$ and its outgoing per-slot summary. \\
    \bottomrule
  \end{tabularx}
\end{table}

\begin{table}[t]
  \centering
  \caption{\textbf{Five modes of one frozen network.} The top three are direct predictions from one forward call; transfer composes reverse induction with forward prediction, and streaming conditions on a per-slot carry.}
  \label{tab:uses}
  \footnotesize
  \renewcommand{\arraystretch}{1.15}
  \begin{tabularx}{\textwidth}{@{}l >{\raggedright\arraybackslash}X >{\raggedright\arraybackslash}X >{\raggedright\arraybackslash}X@{}}
    \toprule
    \textbf{Mode} & \textbf{Visible Input} & \textbf{Queried Target} & \textbf{Quantity} \\
    \midrule
    Forward filtering & Library and causal or partial trace & Masked or next obs.\ \& belief & $p_\theta(\ctraj y\mid o)$, $p_\theta(\ctraj z\mid o)$ \\
    Reverse induction & Trace and a blank entry & Missing rule rows & $q_\theta(\ctab{\calT^\star}\mid o)$ \\
    Novelty routing & Candidate library and a blank & Blank pointer \& gate mass & $p_\theta(\cptr c=\crec{\ell^\star}\mid o),\ g_{\mathrm{ool}}$ \\
    Cross-layout transfer & Source and target traces & Target obs.\ via induced table & $p_\theta(\ctraj y_2\mid o_2,\ \hat{\calT}^\star)$ \\
    Streaming & Current block and slot carry & Block observations \& beliefs & $p_\theta(\ctraj{y_j}\mid o_j,\ \text{carry}_{j-1})$ \\
    \bottomrule
  \end{tabularx}
\end{table}

\begin{figure}[t]
  \centering
  \includegraphics[width=\textwidth]{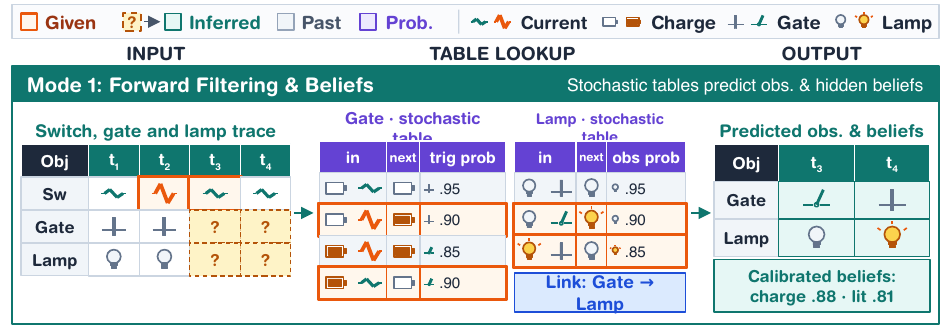}
  \caption{\textbf{Forward filtering and beliefs in a switch--gate--lamp circuit.} High current at $t_2$ propagates through stochastic gate and lamp tables to predict observations and calibrated hidden-state beliefs at $t_3$ and $t_4$.}
  \label{fig:mode_forward}
\end{figure}

\begin{figure}[t]
  \centering
  \includegraphics[width=\textwidth]{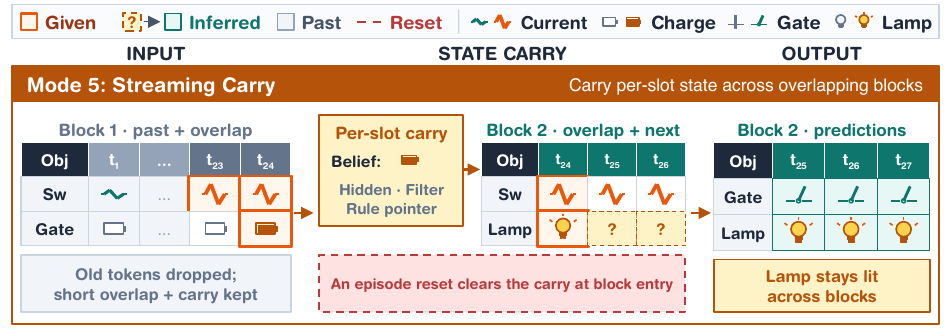}
  \caption{\textbf{Streaming across blocks.} Each slot carries a fixed-size hidden vector, state beliefs, and pointer distribution across block boundaries.}
  \label{fig:mode_streaming}
\end{figure}

\subsection{From Local Rules to an Observed Trace}
\label{app:setup}

\paragraph{Simulating one step (pre-transition and post-transition conventions)}
In the coupled multi-object synthetic prior (\texttt{act\_first=False}, pre-transition semantics), all slots return to state $0$ at the start of each reset segment $s$ and may switch rules. Fix a slot $k$ and let $\ell=\cptr{c_{s,k}}$. All slots first emit from their current states; a root receives its external action $a_{t,k}$ and a child receives its parent's emission at the same step. Unless the next step is a reset, the simulator then updates the state:
\begin{align*}
  \ctraj{y_{t,k}} &\sim \ctab{\lambda_\ell}(\cdot\mid z_{t,k}), &
  \ctraj{u_{t,k}} &= \begin{cases}a_{t,k} & \text{if $k$ is a root},\\ y_{t,j} & \text{if $j$ is its parent},\end{cases} \\
  \ctraj{z_{t+1,k}} &\sim (1-\epsilon)\,\ctab{P_{T,\ell}}(\cdot\mid z_{t,k},u_{t,k})+\epsilon\,\mathrm{Unif}(\calZ). &&
\end{align*}
In stochastic discrete POMDP tasks (\texttt{act\_first=True}, post-transition semantics matching Cassandra's \texttt{.POMDP} files), the initial state is drawn from $z_0\sim b_0$, and at each step $t$ the action $a_t$ first advances the state $z_{t+1}\sim P_{T,\ell}(\cdot\mid z_t, a_t)$ before emitting $y_t\sim P_{O,\ell}(\cdot\mid z_{t+1}, a_t)$ (both kernels stored on the same $(z,u)$ row grid). The slip probability $\epsilon$ affects coupled synthetic rollouts only.

\paragraph{What the model sees}
We mask the simulated data after the rollout. A hidden parent observation still drives the child, even though the model cannot read it. The trace supplies actions, resets, visible observations and known edges. Separate masks mark visible observations, edges and table rows. Masked rows retain their keys; a blank retains all $mA$ keys (or $mY$ when $A=Y$) but no outputs. The network must infer the assignments and hidden states.

The active alphabets have $m$ states, $A$ inputs/actions, and $Y$ observations. We pad to $m_{\mathrm{cap}}=16$, $A_{\mathrm{cap}}=12$, $Y_{\mathrm{cap}}=12$ and mask inactive categories. The eight-entry task descriptor encodes normalized $(m/m_{\mathrm{cap}}, A/A_{\mathrm{cap}}, Y/Y_{\mathrm{cap}})$, causal flag, post-transition flag, observation-key flag, stochastic flag, and a constant bias, withholding slip rate and sharing hyperparameters.

\paragraph{Encoding the two inputs (state-indexed prototypes)}
Four self-attention layers contextualize rows within each table. Instead of pooling an entire table into four flat vectors, we group row embeddings by their source state index $z\in\{0,\dots,m-1\}$ via masked query-attention pooling into $m$ active per-state prototypes, concatenated with $4$ global learned-query prototypes for $m+4$ active vectors inside $P_{\mathrm{eff}}=20$ allocated slots per table. Trace cells attend over the valid prototypes rather than $LR$ raw rows, eliminating large-table state collision while keeping reverse-head access to all $R$ rows. Each trace cell combines an observation or mask embedding with the action, reset flag, sinusoidal time encoding, causal/bidirectional mode flag, and projected task descriptor. Temporal attention never crosses a reset; in causal mode, observations are shifted by one step and temporal self-attention uses a lower-triangular mask including the diagonal.

\paragraph{Predicting from the trace}
The trace branch predicts $p_{\mathrm{traj}}$ by alternating spatial and temporal attention. In bidirectional mode it estimates edges from lagged cross-covariances before spatial attention and refreshes them midway (\Cref{eq:edge_bias}); causal mode uses known-edge biases directly and sets learned edge logits to zero.

\paragraph{Matching slots to rules and embedded analytical belief propagation}
The second branch starts from the trace-branch features. In parallel, a fixed, stop-gradient analytical forward filter runs over every candidate table $\ell$ across two fixed smoothing scales $\sigma\in\{0,1\}$ (a sharp scale $\epsilon_{\mathrm{tr}}=10^{-5},\,\epsilon_{\mathrm{ob}}=10^{-4}$ for accurate tables and a robust scale $\epsilon_{\mathrm{tr}}=0.02,\,\epsilon_{\mathrm{ob}}=0.12$ for noisy or misspecified rules) using the table's visible transition kernel $P_{T,\ell}$, visible emission kernel $P_{O,\ell}$ or $\lambda_\ell$, and initial belief $b_{0,\ell}$ (defaulting to uniform on masked rows; soft-anchor rows scale by $0.8\,v_r$). For known parent edges with masked parent observations, the filter uses the detached emission probabilities of the trajectory expert $p_{\mathrm{traj}}$. At each step $t$ and slot $k$, the filter propagates state beliefs $b_{\mathrm{filt}}^{(\sigma,\ell)}$, predicts next-observation marginals $q_{\mathrm{filt}}^{(\sigma,\ell)}$ strictly before observing $y_{t,k}$, and accumulates causal log-likelihood excess over uniform on visible history $y_{<t,k}$ (in bidirectional mode, a matching backward recursion produces leave-one-out marginals; post-observation pointers append a masked query step at $t{+}1$). A learned linear scale prior conditioned on eight table-coverage and task-metadata scalars (mean table coverage, blank fraction, emission convention, causal flag, normalized $m,A,Y$, and fraction of slots with any unknown incoming edge or incomplete known-parent input) combines with candidate likelihood excess to form scale posteriors and scale-marginalized log-likelihoods $\mathrm{ll}_{t,k,\ell}$, together with scale-weighted filtered beliefs and marginals $(b_{\mathrm{filt}}^{(\ell)}, q_{\mathrm{filt}}^{(\ell)})$. Anchoring relative to the best non-blank candidate clipped below at zero preserves negative out-of-library evidence:
\begin{equation}
  \beta_{t,k,\ell} = \mathrm{clip}\!\left(\tau_{\mathrm{ptr}}\,\big(\mathrm{ll}_{t,k,\ell} - \max(0, \max_{\ell'\notin\mathrm{blank}} \mathrm{ll}_{t,k,\ell'})\big),\,-15,\,15\right),
  \label{eq:bayes_factor}
\end{equation}
where $\tau_{\mathrm{ptr}}\in[0.05,1.5]$ is a learned temperature. In segment mode, $\beta_{s,k,\ell}$ gathers $\beta_{t,k,\ell}$ at each segment's final step.

After cross-slot attention, we average each slot's features over segment $s$ (or causal prefix in causal mode) and average each table's valid prototypes over its $m+4$ active vectors. Linear projections and layer normalization give a slot query $\mathbf q_{s,k}$ and table key $\mathbf k_\ell$. For hidden width $d$, the pointer probabilities combine neural compatibility, analytical log-Bayes factors (\Cref{eq:bayes_factor}), and streaming continuation bias:
\begin{equation}
  \cptr{\hat\pi_{s,k,\ell}} = \mathrm{softmax}_{\ell}\!\left(
     \frac{\mathbf q_{s,k}^{\mathsf T} \mathbf k_\ell}{\sqrt d} + \beta_{s,k,\ell} + \crec{b_{s,k,\ell}}\right).
  \label{eq:ptr}
\end{equation}
In bidirectional mode the streaming bias $\crec{b_{s,k,\ell}}$ applies only to segment $0$ continuing from the previous block (\Cref{app:streaming}), whereas causal mode adds it across steps in the block. Cross-attention adds $\log\max(\hat\pi_{s,k,\ell},10^{-4})$ to attention logits, iterated over $R_{\mathrm{iter}}=2$ outer rounds, each containing $4$ cross-library coupling blocks in \mosaicm{} and $3$ in \mosaics{} ($8$ and $6$ blocks in total); table-to-trace prototype updates run in bidirectional mode while causal mode keeps static prototypes.

\paragraph{Filter feature injection, analytical blends, out-of-library gate, and reverse head}
Given the pointer-weighted filtered state belief $b_{\mathrm{filt}} = \sum_\ell \hat\pi_\ell\, b_{\mathrm{filt}}^{(\ell)}$, filtered observation marginal $q_{\mathrm{filt}} = \sum_\ell \hat\pi_\ell\, q_{\mathrm{filt}}^{(\ell)}$, effective non-blank row coverage $c_{\mathrm{vis}}\in[0,1]$, and blank-pointer mass $p_{\mathrm{blank}}$, the network projects $[b_{\mathrm{filt}}, q_{\mathrm{filt}}, c_{\mathrm{vis}}, 1-p_{\mathrm{blank}}]$ into the library hidden state via a residual LayerNorm--Linear--GELU--Linear MLP $\mathrm{filt\_h\_proj}$ before predicting normalized neural library probabilities $(p_{\mathrm{lib}}^{\mathrm{neural}}, z^{\mathrm{neural}})$ via softmax. Learned gates $\alpha_{\mathrm{fy}},\alpha_{\mathrm{fz}}\in[0,1]$, scaled by $c_{\mathrm{vis}}(1-p_{\mathrm{blank}})$ so blank libraries force $\alpha_{\mathrm{fy}}=\alpha_{\mathrm{fz}}=0$, blend analytical and neural predictions:
\begin{equation}
  p_{\mathrm{lib}} = (1 - \alpha_{\mathrm{fy}})\,p_{\mathrm{lib}}^{\mathrm{neural}} + \alpha_{\mathrm{fy}}\,q_{\mathrm{filt}},
  \qquad
  p_\theta(z\mid o) = (1 - \alpha_{\mathrm{fz}})\,z^{\mathrm{neural}} + \alpha_{\mathrm{fz}}\,b_{\mathrm{filt}}.
  \label{eq:filt_blend}
\end{equation}
For each cell, a probability-space out-of-library gate $g_{\mathrm{ool}}\in[0,1]$, conditioned on both branch features, their entropies normalized by $\log Y$, and blank-pointer probability, mixes $p_{\mathrm{lib}}$ (\Cref{eq:filt_blend}) with the library-free trace branch: $p_{\mathrm{mix}}=(1-g_{\mathrm{ool}})p_{\mathrm{lib}}+g_{\mathrm{ool}} p_{\mathrm{traj}}$. In bidirectional mode the final edge head uses observed symbols where available and $p_{\mathrm{mix}}$ elsewhere. The reverse head then gathers evidence for each candidate rule from the steps likely to follow it (\Cref{app:reverse}).

\subsection{Training Targets and State Labels}
\label{app:training}

The population objective in \Cref{eq:objective} describes one query. We train all heads together with the following weighted loss:
\begin{equation}
  \mathcal J = \underbrace{J_{\mathrm{mix}}+0.35J_{\mathrm{traj}}+0.25J_{\mathrm{lib}}}_{\text{observations}}
    + \underbrace{J_{\mathrm{table}}+J_{\mathrm{ptr}}}_{\text{rules and assignments}}
    + \underbrace{0.5J_z+0.5J_{\mathrm{edge}}}_{\text{states and graph}}
    + \underbrace{0.15J_{\mathrm{anchor}} + 0.05J_{\mathrm{ov}}}_{\text{sequential amortization}}.
  \label{eq:objective_full}
\end{equation}
\begin{itemize}[leftmargin=1.5em,itemsep=2pt,topsep=2pt]
  \item \textbf{Observations.} The mixed and trace branches use mean cross-entropy on masked cells. The trace loss adds $0.4$ times the mean on masked cells assigned to blank tables. The library branch scores masked cells assigned to nonblank tables only.
  \item \textbf{Rules and assignments.} We average the per-table losses below over partially visible tables and matched blanks. The pointer loss is cross-entropy on the matched assignments for each segment and slot.
  \item \textbf{States and graph.} The state loss covers all cells assigned to nonblank tables, including visible cells. The edge loss is binary cross-entropy on hidden off-diagonal edges, with weight $1$ for the final head and $0.3$ each for the initial and midpoint heads.
\end{itemize}

\paragraph{Partially visible tables}
We keep the supplied state labels. For each mixture component, we sum the log probabilities of the next state and emission over hidden rows. We combine the component scores by log-sum-exp with the log mixture weights, negate the result and divide by the number of hidden rows.

\paragraph{Blank tables and behavioral-equivalence scaling ($m > 6$)}
The table and its associated trajectory must use the same state labels. For $m \le 6$, we enumerate all $(m-1)!$ rooted permutations fixing state $0$: for each permutation $\rho$ and component $j$, let $A_{j,\rho}$ be the summed log score over all $R$ rows and $Z_\rho$ be the mean log probability of the relabeled states at cells using that rule. With mixture weights $w_j$, the loss per row is
\[
  J_{\mathrm{blank}}=-\frac{1}{R}\log\!\left[
     \frac{1}{(m-1)!}\sum_{\rho:\,\rho(0)=0}\sum_j w_j
       \exp\!\left(A_{j,\rho}+0.5R Z_\rho\right)\right].
\]
For larger tables ($m > 6$), where $(m-1)!$ enumeration is intractable, we switch automatically to a differentiable behavioral-equivalence HMM forward likelihood over $n_{\mathrm{probe}}=16$ probe sequences of horizon $H=8$ generated from the ground-truth table, scaling as $O(K_{\mathrm{mix}}\,n_{\mathrm{probe}}\,H\,m^2)$ independent of $(m-1)!$. In addition, $J_{\mathrm{anchor}}$ calibrates row outputs on soft-anchored rows ($v_r\in(0,1)$), and $J_{\mathrm{ov}}$ penalizes KL divergence between overlapping streaming blocks.

\paragraph{Dynamic counterfactual zero-leakage audit}
Every strictly causal online evaluation harness passes four automated checks prior to reporting: (i)~\emph{future-observation perturbation} (randomly mutating all $y_{\tau}$ for $\tau > t$ yields max $|\Delta p_t| = 0.00\times 10^0$); (ii)~\emph{future-action perturbation} (mutating $a_{\tau}$ for $\tau > t$ yields $0.00\times 10^0$); (iii)~\emph{exact row-permutation invariance} ($\le 10^{-8}$ floating-point precision); and (iv)~\emph{zero test-time parameter updates}. Bidirectional imputation (Biodivine BBM dense $70\%$ visible) intentionally conditions on visible future observations, and cross-trial Alchemy evaluation intentionally conditions on scheduled target actions, as noted in \Cref{app:hygiene}.

\paragraph{Matching multiple blanks}
Each missing rule used by the trace must map to a distinct blank entry. The cost of a pair is the mean pointer NLL for that rule plus half its blank-table loss. For one rule we take the cheapest entry. For up to four rules and six entries we enumerate assignments and minimize total cost; larger cases use greedy matching. Unmatched blanks contribute no table loss.

\subsection{What Passes Between Contexts}
\label{app:streaming}

\begin{samepage}
\paragraph{Across layouts: a table}
Hard plug-in takes the marginal mode for each transition and each state's emission. These modes need not form the most probable complete table. Soft plug-in draws $M_{\mathrm{samp}}=8$ tables from the source distribution in \Cref{eq:row_factor}. Let $o_2[\calT]$ denote the recipient context with its blank replaced by $\calT$. We average probabilities before computing NLL:
\begin{equation}
  \widetilde{\calT}_i\sim q_\theta(\cdot\mid o_1),\qquad
  \bar p_{\mathrm{soft}}(y)=\frac{1}{M_{\mathrm{samp}}}\sum_{i=1}^{M_{\mathrm{samp}}}
    p_\theta(y\mid o_2[\widetilde{\calT}_i]).
  \label{eq:soft_plugin}
\end{equation}
Each recipient run starts with empty carry. Neither the source trace nor its hidden vectors enter the recipient.\par
\end{samepage}

\paragraph{Within an episode: a per-slot summary}
The streaming tests use blocks of at most $24$ steps. Each slot passes four quantities to the next block: a GRU-updated hidden vector $\mathbf h^{(b)}$, the blended state belief $\hat b^{(b)}$, the analytical filter state carry $\hat b_{\mathrm{filt}}^{(b)}$ (used to warm-start the next block's local forward filter), and the last segment's pointer distribution $\hat\pi^{(b)}$; under block overlap, these quantities are extracted at the overlap anchor step rather than the final step. Only the hidden vector carries gradients across blocks during unrolled training.

If the first step continues the previous segment, the block encoder adds a projection of the hidden vector at every step and a projection of the blended state belief at the first step. A learned multiple of the previous log pointer probabilities, floored at $10^{-4}$ before taking logs, enters segment $0$ in bidirectional mode and all block steps in causal mode. A reset at block entry suppresses these continuation inputs while leaving the previous hidden vector in the GRU update. Carry storage is $O(K(d+2m_{\mathrm{cap}}+L))$ regardless of trace length. Evaluation also retains block outputs for episode scoring.

\subsection{Optional Inference, Scaling, and Downstream Protocols}
\label{app:protocols}

All protocols below run on the same frozen \mosaicpfn{} weights without retraining and consume only the network's standard tabular inputs and posterior outputs.

\paragraph{Overlapping sequential application across $R$, $L$, $K$, and $T$}
When a query exceeds a single fixed forward window, four overlapping protocols invoke the same frozen checkpoint repeatedly:
\begin{enumerate}[leftmargin=1.6em,itemsep=2pt,topsep=2pt]
  \item \textbf{Soft-anchored row refinement (scaling $R$).} Over passes $s\in\{1,\dots,S\}$, predicted posteriors $(\hat{\mathbf p}_{z,r},\hat{\mathbf p}_{y,r})$ are written back into the continuous table row channels with channel-specific clipped normalized-entropy confidences $c_{z,r}=\mathrm{clip}(1 - H(\hat{\mathbf p}_{z,r})/\log m, 0, 1)$ and $c_{y,r}=\mathrm{clip}(1 - H(\hat{\mathbf p}_{y,r})/\log Y, 0, 1)$ (for nondegenerate alphabets $m,Y>1$). For each selected masked row, the soft anchor weight is $v_r^{(s)} = 0.70\,c_{z,r}$ if transition-qualified, $v_r^{(s)} = 0.35\,c_{y,r}$ if emission-only qualified, and $0$ otherwise; each pass unlocks an overlap fraction of previously anchored rows so early misassignments can be revised.
  \item \textbf{Dual-anchor working sets (scaling $L$).} Large candidate libraries up to $L=64$ are scanned in chunks of budget $L_{\mathrm{work}}$ where every chunk shares two anchors: the blank entry $\crec{\ell^\star}$ and the running top-$k_{\mathrm{carry}}$ incumbents from prior chunks, keeping peak memory $O(L_{\mathrm{work}})$ while calibrating cross-chunk log-odds.
  \item \textbf{Overlapping ego-patch message passing (scaling $K$).} Large coupled graphs up to $K=61$ are covered by overlapping $h$-hop ego-patches of bounded size $K_{\mathrm{patch}}$. Shared boundary slots exchange predicted observation distributions and state-belief priors across rounds.
  \item \textbf{Overlapping sliding carries (scaling $T$).} Consecutive streaming blocks share an overlap window of $O_{\mathrm{ov}}=4$ steps at the boundary alongside the fixed-size carry $\crec{\mathbf S^{(b)}}$, re-anchoring hidden-state phase and pointer alignment with $O(K)$ carry storage.
\end{enumerate}

\paragraph{Exact-likelihood inference configuration}
During mixed synthetic pretraining over exact and noisy environments, the learned pointer temperature $\tau_{\mathrm{ptr}}$ and robust-scale prior weight settle to conservative values ($\tau_{\mathrm{ptr}}\approx 0.42$, robust-scale weight $\approx 0.27$) that hedge against table misspecification. When a candidate library is known to contain exact rules, setting $\tau_{\mathrm{ptr}}{=}1.0$ with the sharp smoothing scale restores canonical Bayes-factor weighting on the frozen weights; optional support pruning below $10^{-3}$ removes residual numerical tail mass before deterministic tie-breaking in lookahead planners.

\paragraph{Risk-aware LCB-QMDP control}
In model-uncertain POMDP control with asymmetric extreme-cost actions, linear expected QMDP can suffer large penalties from small early-step pointer errors. Replacing linear expectation with a lower-confidence-bound objective over candidate rules,
\begin{equation}
  Q_{\mathrm{LCB}}(a) = \E_{w}[Q_\ell(a)] - \kappa\,\mathrm{Std}_{w}(Q_\ell(a)),
  \qquad Q_\ell(a) = \sum_{s} b_\ell(s)\,Q_\ell^*(s,a),
  \label{eq:lcb_qmdp}
\end{equation}
where $w_\ell = p(\ell\mid h_{\le t})$ is the rule posterior given interaction history $h_{\le t}=(a_{<t}, y_{\le t})$, $b_\ell(s)$ is the filtered state belief under rule $\ell$, $Q_\ell^*(s,a)$ is the optimal fully observed action-value function of rule $\ell$, and $\kappa>0$, penalizes actions whose value has high variance across candidate rules without modifying the underlying belief filter.

\paragraph{Defensive amortized SMC proposals}
On high-dimensional coupled systems where exact joint filtering over $m^K$ states is intractable, per-slot filtered beliefs $q_\theta(z_{t,k}\mid y_{\le t}, a_{<t})$ from a single frozen forward pass serve as a factorized proposal inside a standard sequential Monte Carlo particle filter via the defensive mixture $q_{\mathrm{prop}} = (1{-}\eta)\,q_\theta + \eta\,p_{\mathrm{tr}}$ ($\eta=0.15$), where $p_{\mathrm{tr}}$ is the model's exact local transition prior, with exact importance weights, giving an unbiased marginal-likelihood estimator and reduced particle degeneracy.

\section{Inference Algorithm and Implementation Details}
\label{app:algorithms}

\Cref{alg:mosaicpfn} processes one episode. Full-context prediction uses a single block. For transfer, run the algorithm on the source, fill the recipient's blank using \Cref{app:streaming}, and run it again on the recipient with empty carry. Only soft plug-in requires multiple recipient runs.

\begin{algorithm}[!ht]
\caption{One episode of \mosaicpfn{} inference}
\label{alg:mosaicpfn}
\begin{algorithmic}[1]
\Require Masked library $\ctab{\calL}$, trace $\ctraj{\calC}$, mode flag (\texttt{causal} or \texttt{bidirectional}), public dimensions, and block length $T_{\mathrm{blk}}$
\State Initialize per-slot carry $\crec{\mathbf S^{(0)}}\gets\varnothing$ (hidden state, blended belief, analytical filter carry, pointer)
\For{each consecutive block $\ctraj{\calC_b}$ of at most $T_{\mathrm{blk}}$ steps}
  \State Encode $\ctab{\calL}$ into row features and $P_{\mathrm{eff}}=20$ state-indexed plus global prototypes per table
  \State Encode $\ctraj{\calC_b}$ with the incoming carry, suppressing carry across episode resets (\Cref{app:streaming})
  \State Run the trace branch (strictly causal temporal attention in \texttt{causal} mode; bidirectional with inferred edge biases from \Cref{eq:edge_bias} in \texttt{bidirectional} mode) to obtain $p_{\mathrm{traj}}$ and initialize library-branch features
  \State Run the stop-gradient analytical local forward filter on visible table rows at sharp and robust smoothing scales, combining candidate log-likelihoods with the learned scale prior to produce per-candidate filtered beliefs, predictive marginals, and relative log-Bayes factors (\Cref{app:method})
  \For{$R_{\mathrm{iter}}=2$ outer rounds, each applying $4$ (\mosaicm{}) or $3$ (\mosaics{}) cross-library coupling blocks}
    \State Update slots by spatial attention and pool each slot within each reset segment
    \State Match slot summaries to prototypes and add filter log-Bayes factors (at unit temperature under optional exact-likelihood calibration) to obtain rule posteriors $p_\theta(c\mid o)$ (\Cref{eq:ptr})
    \State In \texttt{bidirectional} mode, refresh table prototypes from slot summaries; read pointer-weighted prototypes into trace cells and apply segment temporal attention
  \EndFor
  \State Inject pointer-weighted filter marginals via the residual MLP and coverage-scaled filter-blend gates to emit state beliefs $p_\theta(z\mid o)$ and library predictions $p_{\mathrm{lib}}$
  \State Compute learned out-of-library routing gate $g_{\mathrm{ool}}\in[0,1]$ and fuse $p_\theta(y\mid o)=(1-g_{\mathrm{ool}})\,p_{\mathrm{lib}} + g_{\mathrm{ool}}\,p_{\mathrm{traj}}$
  \State Update edge estimates and infer missing table rows using final pointers (\Cref{app:reverse})
  \State Save block outputs and update per-slot carry $\crec{\mathbf S^{(b)}}$
\EndFor
\State \Return Episode predictions aggregated as in \Cref{app:aggregate}
\end{algorithmic}
\end{algorithm}

\subsection{Tensor Shapes and Model Sizes}
\label{app:subsystems}

\Cref{tab:arch_ops} omits the batch dimension. Both sizes use $8$ attention heads and pre-normalized residual blocks. For \mosaicm ($113.6$M) and \mosaics ($33.3$M) respectively, the hidden widths are $d=512$ and $320$, with $4$ row-encoder layers, $8$ and $6$ spatial--temporal trace blocks, and $R_{\mathrm{iter}}=2$ library interaction rounds containing $4$ and $3$ cross-library coupling blocks, each reading $P_{\mathrm{eff}} = m_{\mathrm{cap}} + 4 = 20$ state-indexed plus global prototypes per table.

\begin{table}[!ht]
  \centering
  \caption{\textbf{Intermediate arrays for one block.} Here $S_b$ counts the reset segments intersecting block $b$, and $d$ is the hidden width.}
  \label{tab:arch_ops}
  \small
  \renewcommand{\arraystretch}{1.13}
  \begin{tabularx}{\textwidth}{@{}l l >{\raggedright\arraybackslash}X@{}}
    \toprule
    \textbf{Array} & \textbf{Shape} & \textbf{Use} \\
    \midrule
    Table rows & $L\times R\times d$ & Keep individual keys for reverse prediction. \\
    Prototypes & $L\times P_{\mathrm{eff}}\times d$ & Read the library via $m_{\mathrm{cap}}=16$ state-indexed + $4$ global prototypes ($P_{\mathrm{eff}}=20$). \\
    Trace features & $T_b\times K\times d$ & Represent one time step of one slot. \\
    Edge logits & $K\times K$ & Score directed pairs of slots. \\
    Pointer logits & $S_b\times K\times L$ & Score all candidate tables for each segment and slot. \\
    Transition logits & $L\times K_{\mathrm{mix}}\times R\times m_{\mathrm{cap}}$ & Predict the next state for each row and component. \\
    Emission logits & $L\times K_{\mathrm{mix}}\times m_{\mathrm{cap}}\times Y_{\mathrm{cap}}$ & Predict one symbol per state and component. \\
    \bottomrule
  \end{tabularx}
\end{table}

Table rows and prototype queries include a visibility embedding. Blank entries also receive a rank embedding so the model can distinguish two tables with identical masked contents. The soft counts, mixture outputs and GRU updates use \texttt{float32} arithmetic.

\FloatBarrier
\subsection{Directed Attention Between Slots}

Consider one attention head, with slot $j$ attending to slot $k$. For $j\ne k$, we score the incoming edge $k\to j$ and outgoing edge $j\to k$ separately. Let $f_{\mathrm{in}}$ and $f_{\mathrm{out}}$ apply the following rule to an ordered edge $e$, with separate learned coefficients for each direction $r$ and head:
\begin{equation}
  f_r(e)=\begin{cases}
    b_{r,1} & \text{known present},\\
    b_{r,0} & \text{known absent},\\
    b_{r,\mathrm{soft}}(p_e-0.25) & \text{hidden},
  \end{cases}
  \qquad
  B_{j,k}=\begin{cases}
    b_{\mathrm{self}} & j=k,\\
    f_{\mathrm{in}}(k\to j)+f_{\mathrm{out}}(j\to k) & j\ne k.
  \end{cases}
  \label{eq:edge_bias}
\end{equation}
Here $p_e$ is the sigmoid of the current edge logit, detached from the gradient. We add $B_{j,k}$ to the attention score before softmax. The edge bias is recomputed at the midpoint of the $R_{\mathrm{iter}}=2$ outer rounds and then held fixed. The final edge estimates inform the reverse head.

\subsection{From Trace Evidence to a Distribution over Tables}
\label{app:reverse}

\paragraph{Input to a slot}
Use the observed symbol as a one-hot vector when visible and the detached prediction $p_{\mathrm{mix}}$ otherwise. Weight each possible parent's vector by its known edge indicator or detached edge probability. If incoming weights sum to at least one, normalize them to sum to one. Otherwise, give the remaining weight to the external action. This gives a distribution over local inputs even when the parent is unknown.

\paragraph{Selecting steps for a row}
A transition query reads pairs of consecutive steps. Each pair encodes both trace features, the input distribution, detached state beliefs, visibility flags and whether a reset intervenes. Let $s(t)$ denote the segment containing $t$. For candidate $\ell$, the attention bias is
\begin{equation}
  \cptr{b^{\mathrm{rev}}_{t,k,\ell}}=\begin{cases}
    -10^4 & \text{if step $t+1$ starts a new segment},\\
    \log\max(\cptr{\hat\pi_{s(t),k,\ell}},10^{-4}) & \text{otherwise}.
  \end{cases}
  \label{eq:rev_bias}
\end{equation}
The reset flag is shared across slots. An emission query instead pools rows by state and reads individual steps, including reset steps, using the non-reset log-pointer branch of \Cref{eq:rev_bias}. Each attention path has its own learned null key and bias. Gradients flow through the pointers in both paths.

\paragraph{Counting evidence}
For a transition, multiply the current state, input and next-state probabilities. For an emission, multiply the current state and symbol probabilities. Weight both products by the slot's pointer probability and sum over steps and slots, skipping transitions across resets. These counts retain gradients through state probabilities but detach pointers. The emission head also receives counts restricted to visible symbols.

\begin{samepage}
For either count vector, add $0.25$ to each active category and normalize. Project these frequencies and log-count features into the row or state representation. For raw total $n$, add the log frequencies to the component logits with weight $n/(n+1)$ times a learned gain. We floor frequencies at $10^{-6}$ before taking logs. An unvisited row receives no log-frequency correction.\par
\end{samepage}

\begin{samepage}
\paragraph{Sampling a complete rule}
Given source context $o_1$, draw one component $j$ with probability $w_j$. Within that component, draw one emission $y_z$ per state and one next state $z'_{z,u}$ per row. Suppressing $o_1$ on the right, the distribution is
\begin{equation}
  q_\theta(\ctab{\calT^\star}\mid o_1)=
  \sum_{j=1}^{K_{\mathrm{mix}}} w_j
  \underbrace{\prod_z q^y_j(y_z\mid z)}_{\text{one emission per state}}\;\cdot\;
  \underbrace{\prod_{z,u} q^{z'}_j(z'_{z,u}\mid z,u)}_{\text{one transition per row}}.
  \label{eq:row_factor_app}
\end{equation}
All rows of state $z$ use the same $y_z$ in this state-only Moore sampling parameterisation. Each mixture component also adds a row-specific log residual to the emission logits, so the per-row predictive marginals $q^y_j(y\mid z,u)$ can depend on the action; table completion and transfer in \Cref{sec:res_reverse} evaluate these row-indexed marginals, and \Cref{eq:row_factor_app} is the state-only special case. We sample at unit temperature. For models without a mixture head, a single component uses the predicted marginals.\par
\end{samepage}

\subsection{Combining Block Outputs}
\label{app:aggregate}

Concatenate observation and state predictions in time order, average edge logits across blocks and retain the final block's reverse predictions. A reset segment $s$ can span several blocks. Let $\mathcal B_s$ contain those blocks and let $a^{(b)}_{s,k}$ be the pointer logit vector for the part of segment $s$ in block $b$. Its episode-level pointer distribution is
\begin{equation}
  \cptr{\hat\pi^{\mathrm{episode}}_{s,k}}=\mathrm{softmax}\!\left(
     \frac{1}{|\mathcal B_s|}\sum_{b\in\mathcal B_s} a^{(b)}_{s,k}\right).
  \label{eq:blk_agg}
\end{equation}
Each intersecting block in \Cref{eq:blk_agg} has equal weight, even if it contains only one step of the segment.

\FloatBarrier
\section{Experimental Details and Extended Results}
\label{app:details}

This appendix provides the model registry, per-environment breakdowns across our four public external benchmarks (Cassandra POMDPs, Symbolic Alchemy, Biodivine BBM, and MiniGrid/BabyAI), controlled scaling and attribution tables, our applicability audit for continuous N-body physics, and historical adapter-level baselines from our earlier $m\le 6$ prototype.

\subsection{Model Registry and Verification Checks}
\label{app:registry}
\label{app:hygiene}

\Cref{tab:registry} summarizes all models evaluated across the paper, and \Cref{tab:results_overview} consolidates the headline claims and metrics referenced in the main text. All strictly causal online evaluation scripts pass automated dynamic counterfactual zero-leakage checks (future-observation perturbation $= 0.00\times 10^0$, future-action perturbation $= 0.00\times 10^0$, and candidate row-permutation invariance $\le 10^{-8}$) on frozen weights with zero test-time gradient updates; bidirectional imputation (BBM dense $70\%$ visible) intentionally conditions on visible future observations, and cross-trial Alchemy intentionally conditions on scheduled target action sequences.

\begin{table}[t]
  \centering
  \caption{\textbf{Claims and headline evidence.} Main rows report the $3$-seed mean of independently pretrained frozen \mosaicm{} checkpoints with zero test-time weight updates; the $33.3$M flat and filter-free comparators in row~3 use one seed each ($2$ seeds for full \mosaics{}).}
  \label{tab:results_overview}
  \scriptsize
  \setlength{\tabcolsep}{4pt}
  \renewcommand{\arraystretch}{1.14}
  \begin{tabularx}{\textwidth}{@{}l >{\raggedright\arraybackslash}X >{\raggedright\arraybackslash}X l@{}}
    \toprule
    \textbf{Claim} & \textbf{Benchmark} & \textbf{Headline evidence} & \textbf{Sec.} \\
    \midrule
    Sparse induction and transfer & Cassandra POMDPs, Alchemy & $8$-probe completion $\mathbf{0.7753}$ vs.\ $0.9177$ EM ($-15.5\%$); fresh-layout NLL $\mathbf{0.505}$ vs.\ $0.696$ blank / $1.042$ wrong & \Cref{sec:res_reverse} \\
    Near-exact inference with supplied tables & Cassandra POMDPs, $14$ environments & Known NLL $\mathbf{0.3475}$ vs.\ $0.3472$ exact Bayes ($0.0006$ predictive state KL); Lib-$4$ $\mathbf{0.3895}$ cal.\ ($0.3921$ default) vs.\ $0.3870$ exact BMA ($0.0039$ predictive KL) & \Cref{sec:res_reverse} \\
    Matched-prior attribution & Cassandra POMDPs, Alchemy, BBM ($33.3$M) & Known NLL $0.966 \to 0.837 \to \mathbf{0.348}$; Lib-$4$ $0.975 \to \mathbf{0.394}$ (2-seed mean); $L{=}64$ memory $3447 \to \mathbf{970}$ MB & \Cref{sec:res_ablations} \\
    Closed-loop control and lifelong reuse & Alchemy, MiniGrid, Cassandra POMDPs & $2$-probe reward $\mathbf{71.08}$ (cal.+pruned) vs.\ $71.90$ exact BMA / $57.46$ MLE; lifelong hybrid reward $\mathbf{62.56}$ vs.\ $36.57$ no-reuse; MiniGrid $8$-probe hybrid $72.2\%$ vs.\ $55.6\%$ no-reuse; LCB-QMDP $\mathbf{-692.0}$ vs.\ $-693.5$ exact & \Cref{sec:res_control} \\
    Scaling and stress tests & BBM, Cassandra POMDPs, coupled rings & $K{=}61$ memory $\mathbf{586.9}$ vs.\ $1069.1$ MB (NLL $0.1131$ vs.\ $0.1133$); $T{=}192$ streaming $\mathbf{0.3423}$ vs.\ $0.4166$; $N{=}128$ SMC NLL $\mathbf{1.0688}$ ($10.4\%$ ESS) & \Cref{sec:res_scaling} \\
    \bottomrule
  \end{tabularx}
\end{table}

\begin{table}[!htbp]
  \centering
  \caption{\textbf{Model registry.} Main models use decoupled $(m\le 16, A\le 12, Y\le 12)$ stochastic operator tables and state-indexed prototypes (up to $20$ vectors per table). Earlier prototype checkpoints ($m\le 6, Y\le 6$, $4$ flat prototypes) appear in cross-generation comparisons and \Cref{app:v4_historical}.}
  \label{tab:registry}
  \footnotesize
  \renewcommand{\arraystretch}{1.14}
  \setlength{\tabcolsep}{4pt}
  \begin{tabularx}{\textwidth}{@{}>{\raggedright\arraybackslash}p{0.25\textwidth} r >{\raggedright\arraybackslash}p{0.20\textwidth} >{\raggedright\arraybackslash}X@{}}
    \toprule
    \textbf{Model / Group} & \textbf{Params} & \textbf{Budget / Mode} & \textbf{Evaluations} \\
    \midrule
    \mosaicm{} ($3$ seeds \texttt{s0/s1/s2}) & $113.6$M & $40$k steps (frozen) & All external suites (Cassandra POMDPs, Alchemy, BBM, MiniGrid), scaling gates, SMC, and interventions. \\
    \mosaics{} ($2$ seeds \texttt{s0/s1}) & $33.31$M & $24$k steps (frozen) & Same-prior architectural comparison (\Cref{tab:e1_same_prior}) and Blank latency frontier. \\
    \mosaics{} no-filter (\texttt{s0}) & $33.31$M & $24$k steps (frozen) & Filter-free retrained prototype PFN isolating neural prototypes vs.\ embedded local filter. \\
    \textsc{MosaicTF} (\texttt{s0}) & $33.26$M & $24$k steps (frozen) & Same-prior matched-parameter flat-attention comparator. \\
    Earlier \mosaicpfn{} & $52.6$M & $250$k ($m\le 6$) & Cross-generation comparison \& archived $m\le 6$ synthetic suite. \\
    Archived $m\le 6$ backbones: \mosaictf{}, \mosaicnri{}, \mosaicgru{} & $20.5$M, $20.4$M, $19.1$M & $200$k ($m\le 6$) & Same-interface backbone ablations on the archived $16$-cell synthetic grid (\Cref{app:v4_historical}). \\
    \textsc{TabPFN}, \textsc{TabICLv2} & Frozen TFMs & Matched splits/masks & All $3$ external suites (Cassandra POMDPs aligned $n{=}8$ \& pooled, Alchemy Full-$12$, BBM). \\
    \textsc{KumoRFM-2} (\texttt{nvidia/Kumo-Relational}) & Frozen RFM & Strict non-oracle-link & Biodivine BBM ($12$ nets, $4$ trajs/net, clean No-Top without \texttt{in\_degree}; reverse N/A). \\
    \textsc{LightGBM} / \textsc{HistGBM} & GBDT & Fit per env / episode & All $3$ external suites + MiniGrid. \\
    \textsc{DreamerV3} RSSM & \texttt{dreamerv3-torch} & Supervised adapter & Cassandra POMDPs (aligned $n{=}8$ \& pooled), Alchemy Full-$12$, Biodivine BBM ($12$ nets). \\
    Per-env \textsc{GRU}, \textsc{Slot-IO-HMM} & Recurrent / EM & Fit per env / traj & Cassandra POMDPs ($14$ unique, aligned $n{=}8$ \& pooled). \\
    LLM / SFT World Models & DeepSeek-V4-Flash / Qwen2.5 & Controlled subsets & Appendix (\Cref{app:p2_llm}): $6$-env Cassandra POMDPs \& $12$-chem Alchemy. \\
    Analytical \& MC References & Exact / CUDA MC & Zero-training & Exact Bayes, Real-File Lib-$4$, CUDA Particle BA-POMDP (same-prior \& CRP), Gibbs, Joint-$384$, Cons.-Rule BMA. \\
    \bottomrule
  \end{tabularx}
\end{table}

\begin{table}[t]
  \centering
  \caption{\textbf{Information and interface matrix.} Each row lists the public benchmark, evaluation regime, supplied structural input, and information-matched comparators.}
  \label{tab:info_matrix}
  \scriptsize
  \setlength{\tabcolsep}{3.5pt}
  \renewcommand{\arraystretch}{1.13}
  \begin{tabularx}{\textwidth}{@{}l l l >{\raggedright\arraybackslash}X@{}}
    \toprule
    \textbf{Suite} & \textbf{Regime} & \textbf{Information Provided} & \textbf{Primary Comparators} \\
    \midrule
    \multirow{4}{*}{Cassandra POMDPs}
      & Known, $L{=}1$ & Exact $(P_T,P_O,b_0)$ table + causal trace & Exact Bayesian Filter \\
      & Library-$4$ & True + cross-file or perturbed distractors & Exact Lib-Bayes, Exact Lib-MAP, Uniform-Lib \\
      & Blank, single trajectory & Dimensions only + causal trace & Same-prior / CRP Particle BA-POMDP, Gibbs, Empirical, TabPFN, TabICLv2, LightGBM, DreamerV3, GRU \\
      & Pooled, $32$ trajectories & $32$ train $\to 32$ held-out trajs, no lib & Pooled TabICLv2, TabPFN, LightGBM, GRU, IO-HMM, DreamerV3 \\
    \midrule
    \multirow{3}{*}{Symbolic Alchemy}
      & Complete $12$-rule planning & Full $12$-table axis space + probe & Joint-$384$ \& Factorized-$12$ BMA, Online/Frozen MAP, MLE, PSRL, Uniform-All \\
      & Forward NLL & Identical probe and scored traces & Joint-$384$ / Factorized-$12$, Blank, TabPFN, TabICLv2, LightGBM, DreamerV3 \\
      & Transfer / Lifelong & Blank $\to$ fresh layout; empty-library stream & Oracle, Blank, Wrong-donor, Empirical, No-Reuse \\
    \midrule
    \multirow{2}{*}{Biodivine BBM}
      & Cold rollout ($t{\ge}4$) & Top-$3$ projected rules + $t{<}4$ prefix & Consistent-Rule BMA, TabICLv2, TabPFN, LightGBM, KumoRFM-2, DreamerV3 \\
      & Dense ($70\%$ visible) & Top-$3$ projected rules + $70\%$ visible & Consistent-Rule BMA, TabICLv2, TabPFN, LightGBM, KumoRFM-2, DreamerV3 \\
    \midrule
    MiniGrid/BabyAI & Empty-library lifelong & $L{=}0$ start, $18$-rule space, $54$ episodes & Oracle Lib-$18$, Empirical table, Neural write-back, No-Reuse \\
    \bottomrule
  \end{tabularx}
\end{table}

\paragraph{Inference latency accounting.}
We time single-trajectory ($b{=}1$) and batched ($b{=}32$) per-trajectory latency on the same GPU for the Blank library-free regime. \mosaicm{} takes $13.02$ ms/traj at $b{=}1$ and $1.06$ ms/traj at $b{=}32$, and \mosaics{} takes $11.97$ ms and $0.594$ ms. The same-prior $4{,}096$-particle filter takes $2.26$ ms and $0.586$ ms, plus a one-off $1037.6$ ms per-environment setup; online empirical counting takes $0.046$ ms/traj on CPU. At batch size $1$ the particle filter is faster than the neural models, so we make no latency-advantage claim, and the particle setup cost is paid once per environment.

\subsection{Per-Environment Cassandra POMDP Breakdown, Blank Sweeps, and Control}
\label{app:pomdp_detail}

\Cref{tab:pomdp_per_file} reports individual results across all $14$ unique compatible Cassandra POMDP files on the strictly matched $32$ held-out trajectories ($32\text{--}63$, $T=32$), including direct predictive $\mathrm{KL}(p_{\mathrm{exact}}\|p_\theta)$, synthetic-prior Lib-$4$ diagnostics, and Blank filtering. In $14$-way cross-file identification over all $14$ unique files simultaneously ($3$-seed mean), frozen \mosaicm{} achieves $0.4339$ NLL and $94.0\%$ pointer accuracy against $0.4235$ NLL ($92.9\%$ pointer accuracy) for Exact Lib-$14$ BMA. \Cref{tab:pomdp_blank} reports the complete single-trajectory particle-count and collapsed Gibbs MCMC sweeps in the Blank regime, and \Cref{tab:pomdp_control} reports the distractor sweep alongside linear BMA and risk-aware LCB-QMDP closed-loop control across all $14$ environments.

\begin{table}[!htbp]
  \centering
  \caption{\textbf{Per-environment Cassandra POMDP results ($32$ held-out trajs, $3$-seed mean for \mosaicm{}).} \texttt{tiger.aaai.POMDP} has identical $(P_T,P_O,b_0)$ to \texttt{tiger.95.POMDP} and is merged. Lib-$4$ columns here show the synthetic-distractor diagnostic; main-text real-file Lib-$4$ results ($0.3895$ calibrated vs.\ $0.3870$) are in \Cref{tab:pomdp_main,tab:pomdp_control}; default weights give $0.3921$.}
  \label{tab:pomdp_per_file}
  \scriptsize
  \setlength{\tabcolsep}{3pt}
  \renewcommand{\arraystretch}{1.10}
  \begin{tabularx}{\textwidth}{@{}X r r r r r r r r r@{}}
    \toprule
    \textbf{Environment} & $(m,A,Y)$ & \textbf{Exact} & \textbf{Known} & \textbf{KL} & \textbf{ExLib4} & \textbf{M-Lib4} & \textbf{Ptr} & \textbf{Blank} & \textbf{Emp1} \\
    \midrule
    \texttt{1d.POMDP} & $(4,2,2)$ & $0.206$ & $0.207$ & $0.0002$ & $0.250$ & $0.258$ & $100\%$ & $0.586$ & $0.585$ \\
    \texttt{1d.noisy.POMDP} & $(4,2,2)$ & $0.341$ & $0.342$ & $0.0002$ & $0.384$ & $0.400$ & $100\%$ & $0.585$ & $0.585$ \\
    \texttt{4x3.95.POMDP} & $(11,4,6)$ & $0.606$ & $0.607$ & $0.0002$ & $0.650$ & $0.663$ & $100\%$ & $1.265$ & $1.500$ \\
    \texttt{4x4.95.POMDP} & $(16,4,2)$ & $0.018$ & $0.018$ & $0.0002$ & $0.062$ & $0.074$ & $100\%$ & $0.162$ & $0.272$ \\
    \texttt{bridge-repair.POMDP} & $(5,12,5)$ & $0.606$ & $0.606$ & $0.0002$ & $0.649$ & $0.665$ & $100\%$ & $1.093$ & $1.448$ \\
    \texttt{cheese.95.POMDP} & $(11,4,7)$ & $0.109$ & $0.109$ & $0.0005$ & $0.152$ & $0.167$ & $100\%$ & $1.467$ & $1.440$ \\
    \texttt{concert.POMDP} & $(2,3,2)$ & $0.627$ & $0.627$ & $0.0001$ & $0.664$ & $0.654$ & $93\%$ & $0.723$ & $0.736$ \\
    \texttt{mini-hall2.POMDP} & $(13,3,9)$ & $0.103$ & $0.104$ & $0.0005$ & $0.146$ & $0.166$ & $100\%$ & $1.962$ & $1.693$ \\
    \texttt{network.POMDP} & $(7,4,2)$ & $0.138$ & $0.138$ & $0.0001$ & $0.181$ & $0.206$ & $97\%$ & $0.247$ & $0.337$ \\
    \texttt{paint.95.POMDP} & $(4,4,2)$ & $0.166$ & $0.166$ & $0.0043$ & $0.201$ & $0.206$ & $91\%$ & $0.376$ & $0.390$ \\
    \texttt{parr95.95.POMDP} & $(7,3,10)$ & $0.239$ & $0.240$ & $0.0006$ & $0.282$ & $0.296$ & $100\%$ & $1.747$ & $1.786$ \\
    \texttt{shuttle.95.POMDP} & $(8,3,5)$ & $0.329$ & $0.330$ & $0.0003$ & $0.373$ & $0.399$ & $100\%$ & $1.398$ & $1.298$ \\
    \texttt{stand-tiger.95.POMDP} & $(4,4,4)$ & $0.695$ & $0.695$ & $0.0002$ & $0.738$ & $0.767$ & $100\%$ & $1.398$ & $1.254$ \\
    \texttt{tiger.95.POMDP} & $(2,3,2)$ & $0.677$ & $0.677$ & $0.0000$ & $0.720$ & $0.723$ & $100\%$ & $0.736$ & $0.788$ \\
    \midrule
    \textbf{Macro mean ($14$ envs)} & -- & $0.347$ & $0.348$ & $0.0006$ & $0.389$ & $0.403$ & $98.6\%$ & $0.982$ & $1.008$ \\
    \bottomrule
  \end{tabularx}
\end{table}

\begin{table}[t]
  \centering
  \caption{\textbf{Explicit latent-state belief and rule-pointer posterior calibration on Cassandra POMDPs ($14$ environments, $32$ held-out trajectories, $3$-seed \mosaicm{}).} Divergences are measured directly against exact Bayesian posteriors $b^*_t(s\mid h)$ and $w^*_T(\ell\mid h)$ across Known and Real-file/perturbed Lib-$4$ regimes.}
  \label{tab:belief_ptr_cal}
  \scriptsize
  \setlength{\tabcolsep}{2.4pt}
  \renewcommand{\arraystretch}{1.12}
  \begin{tabularx}{\textwidth}{@{}X r r r r r r@{}}
    \toprule
    \multicolumn{7}{@{}l}{\textbf{Panel A: Latent State Belief Fidelity $b_t(s\mid h)$ (Known and Lib-$4$ Real-File)}} \\
    \textbf{Regime \& Method} & \textbf{Pred.\ KL$\downarrow$} & \textbf{Pred.\ TV$\downarrow$} & \textbf{State NLL$\downarrow$} & \textbf{State ECE$\downarrow$} & \textbf{Post.\ KL$\downarrow$} & \textbf{Post.\ ECE$\downarrow$} \\
    \midrule
    Known -- Exact Bayes Filter & $0.0000$ & $0.0000$ & $0.6155$ & $0.0295$ & $0.0000$ & $0.0241$ \\
    Known -- Uniform Belief & $1.1451$ & $0.5730$ & $1.7604$ & -- & -- & -- \\
    \textbf{Known -- \mosaicm{} (cal.)} & $\mathbf{0.0006}$ & $\mathbf{0.0008}$ & $\mathbf{0.6161}$ & $\mathbf{0.0300}$ & $\mathbf{0.0001}$ & $\mathbf{0.0241}$ \\
    Lib-$4$ Real-File -- Exact BMA & $0.0000$ & $0.0000$ & $0.7100$ & $0.0502$ & -- & -- \\
    \textbf{Lib-$4$ Real-File -- \mosaicm{} (cal.)} & $\mathbf{0.0039}$ & $\mathbf{0.0133}$ & $\mathbf{0.7111}$ & $\mathbf{0.0498}$ & -- & -- \\
    \midrule
    \multicolumn{7}{@{}l}{\textbf{Panel B: Model-Identification Pointer Posterior $p(\ell\mid h)$ (Exact Bayes vs.\ Calibrated and Raw \mosaicm{})}} \\
    \textbf{Lib-$4$ Distractor Regime} & \textbf{Exact Acc / ECE} & \textbf{Cal.\ Acc$\uparrow$} & \textbf{Cal.\ KL$\downarrow$} & \textbf{Cal.\ TV$\downarrow$} & \textbf{Cal.\ ECE / Brier$\downarrow$} & \textbf{Raw KL / ECE} \\
    \midrule
    Real-file distractors & $96.0\% / 0.0568$ & $95.4\%$ & $\mathbf{0.0064}$ & $\mathbf{0.0135}$ & $\mathbf{0.0636} / 0.0785$ & $0.0520 / 0.0918$ \\
    Perturbed $\varepsilon{=}0.05$ & $85.9\% / 0.3172$ & $86.3\%$ & $\mathbf{0.0003}$ & $\mathbf{0.0093}$ & $\mathbf{0.3102} / 0.3237$ & $0.0915 / 0.4917$ \\
    Perturbed $\varepsilon{=}0.10$ & $87.7\% / 0.1628$ & $88.2\%$ & $\mathbf{0.0006}$ & $\mathbf{0.0099}$ & $\mathbf{0.1617} / 0.1935$ & $0.1373 / 0.3553$ \\
    Perturbed $\varepsilon{=}0.20$ & $89.3\% / 0.0732$ & $90.2\%$ & $\mathbf{0.0009}$ & $\mathbf{0.0091}$ & $\mathbf{0.0678} / 0.1255$ & $0.1064 / 0.1869$ \\
    Perturbed $\varepsilon{=}0.40$ & $91.7\% / 0.0357$ & $92.3\%$ & $\mathbf{0.0014}$ & $\mathbf{0.0082}$ & $\mathbf{0.0318} / 0.0907$ & $0.0517 / 0.0774$ \\
    \bottomrule
  \end{tabularx}
\end{table}

\begin{table}[!htbp]
  \centering
  \caption{\textbf{Blank-regime filtering on Cassandra POMDPs (particle-count and Gibbs sweeps).} \mosaicm{} and \mosaics{} run in one forward pass with all table rows masked; particle filters use exact likelihood reweighting under matched or Dirichlet priors. Per column, \textbf{bold} (dark green), \underline{underline} (medium green), and light green mark 1st, 2nd, and 3rd.}
  \label{tab:pomdp_blank}
  \scriptsize
  \setlength{\tabcolsep}{4pt}
  \renewcommand{\arraystretch}{1.12}
  \begin{tabularx}{\textwidth}{@{}X l r r r@{}}
    \toprule
    \textbf{Method} & \textbf{Prior / Inference} & \textbf{NLL$\downarrow$} & \textbf{ECE$\downarrow$} & \textbf{Mean ESS} \\
    \midrule
    \textbf{\mosaicm{}} & Pretrained, single pass & \best{$0.9816$} & $0.0798$ & -- \\
    \mosaics{} & Pretrained, single pass & \second{$0.9909$} & $0.0770$ & -- \\
    \midrule
    Particle BA-POMDP, $P{=}64$ & Same \mosaicpfn{} prior & $1.0702$ & $0.0799$ & $9.2$ \\
    Particle BA-POMDP, $P{=}256$ & Same \mosaicpfn{} prior & $1.0433$ & $0.0830$ & $31.0$ \\
    Particle BA-POMDP, $P{=}1024$ & Same \mosaicpfn{} prior & $1.0148$ & $0.0794$ & $113.3$ \\
    Particle BA-POMDP, $P{=}4096$ & Same \mosaicpfn{} prior & \third{$0.9961$} & \third{$0.0758$} & $427.4$ \\
    \midrule
    Particle BA-POMDP, $P{=}256$ & CRP--Dirichlet & $1.0296$ & \second{$0.0712$} & $36.1$ \\
    Particle BA-POMDP, $P{=}4096$ & CRP--Dirichlet & $1.0076$ & \best{$0.0674$} & $523.6$ \\
    Particle BA-POMDP, $P{=}1024$ & Flat Dirichlet & $1.1615$ & $0.1506$ & $211.7$ \\
    \midrule
    Collapsed Gibbs MCMC ($15 / 45$ sweeps) & CRP--Dirichlet, $4$-traj.\ subset & $1.024 / 1.012$ & $0.101 / 0.091$ & -- \\
    Online Empirical ($\alpha_{\mathrm{emp}}{=}0.5$) & Dirichlet-smoothed counts & $1.0080$ & $0.1908$ & -- \\
    \bottomrule
  \end{tabularx}
\end{table}

\begin{table}[!htbp]
  \centering
  \caption{\textbf{Distractor sweep and Real-file Lib-$4$ closed-loop QMDP control on Cassandra POMDPs.} Abbreviations: Ex.\ = Exact analytical observer; M = calibrated \mosaicm{}; Kn.\ = Known ($L{=}1$); Ptr.\ = pointer accuracy; Prior = zero-history prior-only pointer accuracy; Unif./Rand.\ = Uniform/Random policy. Exact and \mosaicm{} posteriors are compared under linear BMA and risk-aware LCB-QMDP from \Cref{eq:lcb_qmdp}; normalized scores average over the $13$ non-degenerate worlds. Bold highlights the primary real cross-file benchmark row in Panel~A.}
  \label{tab:pomdp_control}
  \scriptsize
  \setlength{\tabcolsep}{2.2pt}
  \renewcommand{\arraystretch}{1.12}
  \begin{tabularx}{\textwidth}{@{}X r r r r r r r@{}}
    \toprule
    \multicolumn{8}{@{}l}{\textbf{Panel A: Distractor Sweep across $14$ Unique POMDPs (Exact-Likelihood Calibration)}} \\
    \textbf{Distractor Family} & \textbf{Ex.\ NLL} & \textbf{Ex.\ Ptr.} & \textbf{Ex.\ MAP} & \textbf{M NLL} & \textbf{M Ptr.} & \textbf{KL} & \textbf{Prior} \\
    \midrule
    $\epsilon{=}0.05$ near-miss & $0.3692$ & $0.859$ & $0.3506$ & $0.3691$ & $0.863$ & $0.0003$ & $0.429$ \\
    $\epsilon{=}0.10$ near-miss & $0.3773$ & $0.877$ & $0.3528$ & $0.3767$ & $0.882$ & $0.0003$ & $0.452$ \\
    $\epsilon{=}0.20$ near-miss & $0.3824$ & $0.893$ & $0.3572$ & $0.3810$ & $0.902$ & $0.0004$ & $0.429$ \\
    $\epsilon{=}0.40$ near-miss & $0.3853$ & $0.917$ & $0.3643$ & $0.3820$ & $0.923$ & $0.0008$ & $0.595$ \\
    \textbf{Real cross-file} & $\mathbf{0.3870}$ & $\mathbf{0.960}$ & $0.9341$ & $\mathbf{0.3895}$ & $\mathbf{0.954}$ & $\mathbf{0.0014}$ & $\mathbf{0.357}$ \\
    \midrule
    \multicolumn{8}{@{}l}{\textbf{Panel B: Real-File Lib-$4$ Closed-Loop Control, Linear BMA vs.\ LCB-QMDP ($\kappa{=}0.5 / 1.0$)}} \\
    \textbf{Summary View} & \textbf{Ex.\ Kn.} & \textbf{Ex.\ BMA} & \textbf{Ex.\ LCB} & \textbf{M BMA} & \textbf{M LCB} & \textbf{Unif.} & \textbf{Rand.} \\
    \midrule
    Excl.\ \texttt{bridge} ($13$) & $20.97$ & $16.16$ & $18.48/18.57$ & $16.08$ & $18.81/18.89$ & $4.60$ & $-68.01$ \\
    Norm.\ med./mean ($\kappa{=}.5$) & $1.00/1.00$ & $.95/1.00$ & $.95/.99$ & $.95/1.00$ & $.97/1.02$ & $.21/.04$ & $.00/.00$ \\
    Norm.\ med./mean ($\kappa{=}1$) & $1.00/1.00$ & $.95/1.00$ & $.97/.91$ & $.95/1.00$ & $.97/.92$ & $.21/.04$ & $.00/.00$ \\
    \texttt{bridge-repair} & $-9964.8$ & $-11078.8$ & $-9920/-9950$ & $-18532.8$ & $-10002/-9933$ & $-9964.8$ & $-21983.3$ \\
    All-$14$ raw mean & $-692.3$ & $-776.3$ & $-691.4/-693.5$ & $-1308.8$ & $-697.0/-692.0$ & $-707.5$ & $-1633.4$ \\
    \bottomrule
  \end{tabularx}
\end{table}

\subsection{Extended Symbolic Alchemy: Regime~B, \texorpdfstring{$L{=}6$}{L=6} Shortlist Controls, and Lifelong Details}
\label{app:alchemy_detail}

\Cref{tab:alchemy_regB_full} reports all three coupled $8$-state Regime~B conditions (\texttt{rotation\_only}, \texttt{bottleneck1}, and \texttt{rotation+random\_bottleneck}) on DeepMind's Symbolic Alchemy, confirming that \mosaicm{} consistently outperforms \textsc{Exact Structured MLE} at sparse probe budgets ($p\in\{1,2\}$) and across all probe budgets on \texttt{rotation+random\_bottleneck}, while outperforming \textsc{TabICLv2} and \textsc{HistGBM} by $3\text{--}7\times$ NLL everywhere.

\paragraph{$L{=}6$ shortlist controls (shuffled weights and temperature sensitivity).}
For continuity with our earlier $L{=}6$ shortlist protocol ($n{=}48$ chemistries, $3$-seed), at $p{=}2$ \mosaicm{} posterior planning achieves $76.40\pm 0.15$ two-trial reward (matching \textsc{Ideal Bayes} $76.06$ and near \textsc{True Oracle} $79.35$), while randomly permuting the exact same weight vector drops reward to $45.09$ ($\Delta{=}+31.31$), \textsc{Uniform-All} scores $48.71$, and frozen MAP / \textsc{Exact MLE} score $36.06 / 37.38$. Temperature scaling over $\tau\in\{0.25, 2.0\}$ yields $76.68 / 76.67$, confirming insensitivity to softmax temperature.

\paragraph{Empty-library lifelong closed-loop discovery ($L{=}0$ start, physical step accounting).}
Starting from an empty library ($L{=}0$), \Cref{tab:lifelong_main} (\Cref{sec:res_control}) evaluates $3$ pretraining seeds $\times$ $3$ fresh Alchemy test streams ($48$ episodes each) and $3$ seeds on the MiniGrid-derived $18$-rule symbolic benchmark driven by official MiniGrid/BabyAI action traces ($54$ episodes across $5$ environments), using the canonical Bayes-odds novelty threshold $P(\text{blank}\mid h){>}0.50$ (verified on a disjoint dev stream across $\tau\in[0.30, 0.70]$) and exact-likelihood calibration ($\tau_{\mathrm{ptr}}{=}1.0$). On Alchemy, blank-slot novelty AUROC reaches $0.958\pm 0.024$, and calibrated hybrid write-back reaches $62.56\pm 5.55$ two-trial reward in $5.03\pm 0.83$ physical steps (cutting probing cost from $7.88$ steps in the uncalibrated pilot to $5.03$ while lifting reward by $+4.49$ points), beating matched-budget no-reuse ($36.57\pm 8.46$) by $+25.98$ points, pure neural induction ($60.90\pm 4.86$), and random-probe empirical induction ($58.44\pm 2.30$). Empirical write-back paired with \mosaicm{} active probes reaches $63.07\pm 5.70$ in $3.81$ steps, slightly edging hybrid write-back in both reward (paired difference $-0.51\pm 8.26$ across the $9$ runs) and step count. On the MiniGrid-derived $18$-rule benchmark with observed-row consolidation (keeping library size at $14.0\text{--}14.3$ vs.\ $18$ true rules), calibrated hybrid write-back reaches $72.2\%\pm 4.2\%$ at fixed $p{=}8$ ($+16.7$ pp vs.\ matched No-Reuse, $95\%$ CI $[+12.7,+20.7]$), $87.9\%\pm 3.1\%$ at fixed $p{=}24$ ($+12.8$ pp, CI $[+9.0,+16.7]$), and $88.1\%\pm 2.8\%$ under adaptive probing ($+13.0$ pp vs.\ identical-trace matched No-Reuse, CI $[+9.2,+17.0]$, and $+5.9$ pp vs.\ empirical at $82.2\%\pm 2.6\%$, which uses $15.1$ vs.\ $22.7$ steps).

\begin{table}[t]
  \centering
  \caption{\textbf{Symbolic Alchemy closed-loop planning and forward prediction ($12$-table axis space).} All non-random planners share one depth-$2$ lookahead controller. Among non-oracle learned or online comparators per column (analytical exact-BMA observers excluded), \textbf{bold} (dark green), \underline{underline} (medium green), and light green mark 1st, 2nd, and 3rd ($^*$single-transition ties at $p{=}2$).}
  \label{tab:alchemy_main}
  \scriptsize
  \setlength{\tabcolsep}{4.5pt}
  \renewcommand{\arraystretch}{1.13}
  \begin{tabularx}{\textwidth}{@{}X l r r r@{}}
    \toprule
    \multicolumn{5}{@{}l}{\textbf{Panel A: Closed-Loop Planning, Two-Trial Reward $\uparrow$}} \\
    \textbf{Method} & \textbf{Belief / Action} & \textbf{$2$ probes} & \textbf{$4$ probes} & \textbf{$6$ probes} \\
    \midrule
    True Oracle & Ground truth & $76.08$ & $76.08$ & $76.08$ \\
    Joint-$384$ Exact BMA & Disjoint Bayes & $71.90$ & $75.08$ & $76.08$ \\
    Factorized-$12$ BMA & Per-axis Bayes & $71.29$ & $75.38$ & $76.08$ \\
    \midrule
    \textbf{\mosaicm{} (cal., pruned)} & \textbf{Posterior plan} & \best{$71.08$} & \best{$75.07$} & \best{$76.08$} \\
    \mosaicm{} (cal., unpruned) & Exact-lik., raw & \second{$70.76$} & \second{$74.44$} & $74.32$ \\
    \mosaicm{} (default) & Frozen default & \third{$70.01$} & \third{$73.31$} & $73.15$ \\
    \mosaicm{} (online MAP) & Single-rule MAP & $61.18$ & $69.75$ & \best{$76.08$} \\
    Exact Online-MLE & Consistent tie & $57.46$ & $72.96$ & \best{$76.08$} \\
    Online-PSRL & Thompson samp. & $42.71$ & $58.56$ & \best{$76.08$} \\
    Uniform-All / Random & Flat / random & $11.21 / 4.98$ & $11.21 / 4.98$ & $11.21 / 4.98$ \\
    \midrule
    \multicolumn{5}{@{}l}{\textbf{Panel B: Same-Data Forward Prediction, Held-Out NLL $\downarrow$ (Accuracy $\uparrow$)}} \\
    \textbf{Method} & \textbf{Regime} & \textbf{$2$ probes} & \textbf{$4$ probes} & \textbf{$6$ probes} \\
    \midrule
    Joint-$384$ / Fact.-$12$ BMA & Full $12$-rule lib. & $.517/.528\,(71\%)$ & $.286/.301\,(85\%)$ & $.0001\,(100\%)$ \\
    \midrule
    \textbf{\mosaicm{} (calibrated)} & \textbf{Full $12$-rule lib.} & \best{$.561\,(67.8\%)$} & \best{$.376\,(81.7\%)$} & \best{$.117\,(100\%)$} \\
    \mosaicm{} (default) & Full $12$-rule lib. & \second{$.603\,(67.1\%)$} & \second{$.473\,(81.4\%)$} & \second{$.284\,(99.9\%)$} \\
    \mosaicm{} (blank) & No library & \third{$.687\,(58\%)$} & \third{$.684$} & \third{$.690$} \\
    \textsc{TabPFN} / \textsc{TabICLv2} & No lib., in-ctx & $.866^*\,(47\%)$ & $1.007 / 1.206$ & $.966 / 1.289$ \\
    \textsc{LightGBM} / \textsc{DreamerV3} & No lib., fit & $.866^* / 5.604$ & $1.603 / 3.204$ & $1.938 / 2.399$ \\
    \bottomrule
  \end{tabularx}
\end{table}

\begin{table}[!htbp]
  \centering
  \caption{\textbf{Symbolic Alchemy Regime~B (coupled $8$-state cube, \texttt{scored\_t1\_11} NLL $\downarrow$).} Mean over $32$ random chemistries per condition; \mosaicm{} reports $3$-seed mean $\pm$ std. Among non-oracle comparators per column (excluding \textsc{Ideal Bayes}; ranking the better value in paired cells), \textbf{bold} (dark green), \underline{underline} (medium green), and light green mark 1st, 2nd, and 3rd.}
  \label{tab:alchemy_regB_full}
  \footnotesize
  \setlength{\tabcolsep}{3.5pt}
  \renewcommand{\arraystretch}{1.12}
  \begin{tabularx}{\textwidth}{@{}l X r r r r@{}}
    \toprule
    \textbf{Condition} & \textbf{Method} & $p=1$ & $p=2$ & $p=4$ & $p=6$ \\
    \midrule
    \multirow{4}{*}{\texttt{rotation\_only}}
      & \mosaicm{} True (3 seeds) & \best{$1.224\pm 0.054$} & \best{$1.086\pm 0.074$} & \second{$0.723\pm 0.108$} & \second{$0.595\pm 0.105$} \\
      & Blank / Wrong (\texttt{s0}) & \cellcolor{rank2bg}$2.061 / \underline{1.561}$ & \cellcolor{rank2bg}$2.064 / \underline{1.438}$ & \third{$2.075 / 1.057$} & \third{$2.064 / 0.885$} \\
      & \textsc{Ideal Bayes} / \textsc{Exact MLE} & \third{$0.846 / 3.022$} & \third{$0.518 / 1.828$} & \cellcolor{rank1bg}$0.020 / \mathbf{0.020}$ & \cellcolor{rank1bg}$0.020 / \mathbf{0.020}$ \\
      & \textsc{TabICLv2} / \textsc{HistGBM} & $4.747 / 4.747$ & $4.747 / 4.747$ & $5.113 / 5.456$ & $4.694 / 5.644$ \\
    \midrule
    \multirow{4}{*}{\texttt{bottleneck1}}
      & \mosaicm{} True (3 seeds) & \best{$1.143\pm 0.046$} & \best{$1.089\pm 0.055$} & \second{$0.730\pm 0.062$} & \second{$0.546\pm 0.080$} \\
      & Blank / Wrong (\texttt{s0}) & \cellcolor{rank2bg}$1.899 / \underline{1.481}$ & \cellcolor{rank2bg}$1.900 / \underline{1.440}$ & \third{$1.886 / 1.071$} & \third{$1.889 / 0.852$} \\
      & \textsc{Ideal Bayes} / \textsc{Exact MLE} & \third{$0.840 / 2.989$} & \third{$0.686 / 2.276$} & \cellcolor{rank1bg}$0.020 / \mathbf{0.020}$ & \cellcolor{rank1bg}$0.020 / \mathbf{0.020}$ \\
      & \textsc{TabICLv2} / \textsc{HistGBM} & $3.934 / 3.934$ & $3.934 / 3.934$ & $3.926 / 4.444$ & $3.543 / 5.032$ \\
    \midrule
    \multirow{4}{*}{\texttt{rot+rand\_bn}}
      & \mosaicm{} True (3 seeds) & \best{$0.904\pm 0.058$} & \best{$0.890\pm 0.069$} & \best{$0.797\pm 0.077$} & \best{$0.693\pm 0.087$} \\
      & Blank / Wrong (\texttt{s0}) & \cellcolor{rank2bg}$1.987 / \underline{1.160}$ & \cellcolor{rank2bg}$1.994 / \underline{1.157}$ & \cellcolor{rank2bg}$2.006 / \underline{1.096}$ & \cellcolor{rank2bg}$2.001 / \underline{1.036}$ \\
      & \textsc{Ideal Bayes} / \textsc{Exact MLE} & \third{$0.550 / 1.911$} & \third{$0.550 / 1.911$} & \third{$0.416 / 1.762$} & \third{$0.311 / 1.347$} \\
      & \textsc{TabICLv2} / \textsc{HistGBM} & $4.316 / 4.316$ & $4.316 / 4.316$ & $4.485 / 4.795$ & $4.176 / 4.997$ \\
    \bottomrule
  \end{tabularx}
\end{table}

\paragraph{Long-probe and synthetic stochastic completion.}
On $50\%$-masked real Cassandra POMDP tables (\Cref{tab:stochastic_transfer} in \Cref{sec:res_reverse}), $8$-iteration Baum--Welch EM catches up at $T_1{=}32$ ($0.7667$ vs.\ $0.7665$ for \mosaicm{}$\to$Exact). In synthetic multi-slot stochastic cross-layout transfer ($K{=}3, L{=}4$), EM leads overall when half the table is visible and probes are long ($T_1{=}24$), whereas \mosaicm{}$\to$Exact consistently outperforms both EM and empirical counting on unseen $(s,a)$ rows never visited in Episode~1.

\subsection{Per-Organism Biodivine BBM Breakdown (\texorpdfstring{$K=10\text{--}61$}{K=10-61})}
\label{app:bbm_detail}

\Cref{tab:bbm_per_net} lists cold-start rollout ($t{\ge}4$) NLL and peak working memory (Full vs.\ $2$-hop Ego-Patch, $K_{\mathrm{patch}}=12$, $r=1$ round) across all $12$ real biological regulatory network models.

\begin{table}[t]
  \centering
  \caption{\textbf{Biodivine Boolean models across $12$ biological networks ($K{=}10\text{--}61$ genes).} Cold ($t{\ge}4$) and Dense ($70\%$) report NLL, and $K{=}61$ MB reports peak memory (megabytes). Among learned methods per column (\textsc{Consistent-Rule BMA} is an analytical observer), \textbf{bold} (dark green), \underline{underline} (medium green), and light green mark 1st, 2nd, and 3rd (top-2 when only $2$ methods are reported). Paired $95\%$ CI for Ego-Patch minus Full cold-start NLL is $[-0.0017,+0.0002]$.}
  \label{tab:bbm_main}
  \scriptsize
  \setlength{\tabcolsep}{4.5pt}
  \renewcommand{\arraystretch}{1.13}
  \begin{tabularx}{\textwidth}{@{}X l r r r@{}}
    \toprule
    \textbf{Method} & \textbf{Topology / Info} & \textbf{Cold ($t{\ge}4$)$\downarrow$} & \textbf{Dense ($70\%$)$\downarrow$} & \textbf{$K{=}61$ MB$\downarrow$} \\
    \midrule
    \textsc{Consistent-Rule BMA} & Top-$3$ + parents & $0.3325$ & $0.1550$ & -- \\
    \midrule
    \textbf{\mosaicm{}, Ego-Patch} & Top-$3$ + $2$-hop & \best{$0.3860$} & \third{$0.1131$} & \best{$586.9$} \\
    \mosaicm{}, Full & Top-$3$ + parents & \second{$0.3869$} & $0.1133$ & \second{$1069.1$} \\
    \mosaicm{}, Wrong / Blank & Shuffled / blank & $0.470 / 0.550$ & $0.134 / 0.152$ & -- \\
    \midrule
    \textsc{TabICLv2}, Parents & Parents & \third{$0.391$} & \best{$0.1027$} & -- \\
    \textsc{TabPFN}, Parents & Parents & $0.493$ & \second{$0.1028$} & -- \\
    \textsc{LightGBM}, Parents & Parents & $0.436$ & $0.1570$ & -- \\
    \textsc{KumoRFM-2}, Strict & Non-oracle links & $0.475$ & $0.164$ & -- \\
    \textsc{DreamerV3} RSSM & Joint $K$-dim & $0.8770$ & $0.1512$ & -- \\
    Empirical / Persistence & Marginal / last & $0.480 / 0.711$ & $0.208 / 0.442$ & -- \\
    \bottomrule
  \end{tabularx}
\end{table}

\begin{table}[!htbp]
  \centering
  \caption{\textbf{Per-network Biodivine BBM results (cold-start rollout $t{\ge}4$ NLL $\downarrow$ and peak memory in MB).} M = \mosaicm{} ($3$-seed mean, \texttt{s0/s1/s2}), Cons.-BMA = \textsc{Consistent-Rule BMA}, and TabICL-r / LGB-r = rollout \textsc{TabICLv2} / \textsc{LightGBM}; ego-patch uses $2$-hop patches with $K_{\mathrm{patch}}=12$ and $r=1$ round. Among learned methods per row (excluding analytical Cons.-BMA), \textbf{bold} (dark green), \underline{underline} (medium green), and light green mark 1st, 2nd, and 3rd.}
  \label{tab:bbm_per_net}
  \footnotesize
  \setlength{\tabcolsep}{3.5pt}
  \renewcommand{\arraystretch}{1.10}
  \begin{tabularx}{\textwidth}{@{}X r r r r r r r@{}}
    \toprule
    \textbf{Organism / Regulatory Network} & $K$ & \textbf{M Full} & \textbf{M Ego} & \textbf{Cons.-BMA} & \textbf{TabICL-r} & \textbf{LGB-r} & \textbf{Full/Ego MB} \\
    \midrule
    \texttt{FISSION-YEAST-2008} & $10$ & \best{$0.485$} & \best{$0.485$} & $0.572$ & \third{$0.518$} & $0.935$ & $527 / 527$ \\
    \texttt{E-COLI-TRYPTOPHAN} & $16$ & \best{$0.452$} & \second{$0.453$} & $0.549$ & \third{$0.454$} & $0.585$ & $579 / 548$ \\
    \texttt{DROSOPHILA-SEGMENTATION} & $17$ & \third{$0.400$} & \second{$0.399$} & $0.322$ & \best{$0.382$} & $0.421$ & $598 / 560$ \\
    \texttt{MAMMALIAN-CELL-CYCLE} & $20$ & \second{$0.345$} & \best{$0.342$} & $0.217$ & $0.572$ & \third{$0.387$} & $617 / 554$ \\
    \texttt{BUDDING-YEAST-CELL-CYCLE} & $20$ & \third{$0.282$} & \third{$0.282$} & $0.219$ & \second{$0.261$} & \best{$0.238$} & $624 / 560$ \\
    \texttt{T-CELL-DIFFERENTIATION} & $23$ & $0.242$ & \third{$0.240$} & $0.074$ & \best{$0.158$} & \second{$0.225$} & $626 / 545$ \\
    \texttt{EGF-TNF-ALPHA-SIGNALLING} & $28$ & \third{$0.428$} & $0.430$ & $0.252$ & \second{$0.405$} & \best{$0.358$} & $663 / 545$ \\
    \texttt{CELL-FATE-MULTISCALE} & $33$ & \third{$0.502$} & \second{$0.499$} & $0.440$ & \best{$0.491$} & $0.575$ & $722 / 555$ \\
    \texttt{APOPTOSIS-NETWORK} & $41$ & \second{$0.443$} & \best{$0.442$} & $0.423$ & \third{$0.456$} & $0.543$ & $836 / 572$ \\
    \texttt{GUARD-CELL-ABA} & $44$ & \third{$0.397$} & \second{$0.395$} & $0.324$ & \best{$0.347$} & $0.402$ & $901 / 586$ \\
    \texttt{MAPK-CANCER-CELL-FATE} & $53$ & \second{$0.473$} & \best{$0.471$} & $0.480$ & \third{$0.504$} & $0.519$ & $974 / 584$ \\
    \texttt{T-LGL-SURVIVAL-2008} & $61$ & \third{$0.194$} & $0.196$ & $0.118$ & \second{$0.141$} & \best{$0.047$} & $1069 / 587$ \\
    \midrule
    \textbf{Mean across $12$ curated models} & $31.3$ & \second{$0.387$} & \best{$0.386$} & $0.333$ & \third{$0.391$} & $0.436$ & $-45.1\%$ ($K{=}61$) \\
    \bottomrule
  \end{tabularx}
\end{table}

\subsection{Supplementary Large-Library (\texorpdfstring{$L=18$}{L=18}) MiniGrid/BabyAI Symbolic Rules}
\label{app:minigrid}

To test cross-layout rule selection at a larger candidate library size ($L=18$, $m=4, A=6, Y=4, K=3$), we evaluate \mosaicm{} on symbolic object-interaction rules extracted from MiniGrid/BabyAI~\citep{chevalier2023minigrid} across six probe budgets (expert and random policies at $P\in\{4,8,12\}$). As shown in \Cref{tab:minigrid}, \mosaicm{} ($0.223\text{--}0.311$ NLL, $89\text{--}93\%$ accuracy) outperforms \textsc{TabICLv2} ($0.739\text{--}1.289$) and \textsc{LightGBM} ($1.181\text{--}1.509$) by $2.7\text{--}5.6\times$ NLL across every budget, and beats \textsc{Exact MLE} under sparse \texttt{expert\_P4} ($0.270$ vs.\ $0.306$).

\begin{table}[!htbp]
  \centering
  \caption{\textbf{Cross-layout rule selection from $18$ supplied candidates (NLL $\downarrow$).} Among non-oracle comparators per row (excluding Ideal Bayes), \textbf{bold} (dark green), \underline{underline} (medium green), and light green mark 1st, 2nd, and 3rd.}
  \label{tab:minigrid}
  \footnotesize
  \setlength{\tabcolsep}{3.5pt}
  \renewcommand{\arraystretch}{1.12}
  \begin{tabularx}{\textwidth}{@{}X r r r r r r@{}}
    \toprule
    \textbf{Probe Setting} & \textbf{\mosaicm{} (3 seeds)} & \textbf{Blank / Wrong} & \textbf{Ideal Bayes} & \textbf{Exact MLE} & \textbf{TabICLv2} & \textbf{LightGBM} \\
    \midrule
    \texttt{expert\_P4} & \best{$0.270\pm 0.010$} & \third{$0.820 / 0.622$} & $0.122$ & \second{$0.306$} & $1.001$ & $1.276$ \\
    \texttt{expert\_P8} & \second{$0.311\pm 0.015$} & \third{$0.865 / 0.740$} & $0.092$ & \best{$0.280$} & $0.955$ & $1.401$ \\
    \texttt{expert\_P12} & \second{$0.223\pm 0.016$} & \third{$0.728 / 0.671$} & $0.089$ & \best{$0.163$} & $0.870$ & $1.216$ \\
    \texttt{random\_P4} & \second{$0.256\pm 0.013$} & \third{$0.811 / 0.591$} & $0.075$ & \best{$0.176$} & $1.289$ & $1.275$ \\
    \texttt{random\_P8} & \second{$0.270\pm 0.029$} & \third{$0.918 / 0.693$} & $0.026$ & \best{$0.020$} & $1.117$ & $1.509$ \\
    \texttt{random\_P12} & \second{$0.274\pm 0.011$} & \third{$0.784 / 0.680$} & $0.037$ & \best{$0.072$} & $0.739$ & $1.181$ \\
    \bottomrule
  \end{tabularx}
\end{table}

\subsection{Controlled Scaling Diagnostics, Coupled SMC, and Matched-Prior Attribution}
\label{app:seq_gates}

\Cref{tab:seq_gates} tests each overlapping sequential application axis (\Cref{app:protocols}) in isolation on controlled synthetic stress regimes using the same frozen $3$-seed \mosaicm{} checkpoints without retraining. Soft-anchored multi-pass write-back lowers both reverse-table and observation NLL across four passes, dual-anchor working sets trim $L{=}64$ peak memory by $41.8\%$, overlapping ego-patches trim synthetic $K{=}48$ peak memory by $24.8\%$ (and $45.1\%$ on $61$-gene Biodivine networks), and boundary overlap $O_{\mathrm{ov}}{=}4$ overlapping sliding carries lower $T{=}192$ streaming NLL by $0.226$ nats relative to resetting state across blocks. \Cref{tab:smc_coupled} details the $3$-seed $46{,}656$-state coupled-ring SMC sweep including the closed-form locally optimal PF reference. On real Biodivine BBM networks, \textsc{Consistent-Rule BMA} leads cold-start rollout ($0.3325$ vs.\ $0.3860$ for \mosaicm{} Ego-Patch), while parent-conditioned \textsc{TabICLv2} reaches the lowest dense-observation NLL ($0.1027$ vs.\ $0.1131$). Retaining the robust scale at temperature $1$ keeps BBM cold/dense NLL close to the default ($0.3939/0.1197$ vs.\ $0.3869/0.1133$), whereas the sharp setting gives $0.3947/0.1359$. Benchmarking \mosaicpfn{}-SMC against the closed-form locally optimal proposal ($q_k\propto P_T P_O$) sets a tighter ceiling ($1.0700$ at $N{=}32$; $1.0470$ at $N{=}128$, ESS $32.9\%$) whenever exact local tables are fully known, whereas dropping the emission likelihood factor degrades $N{=}128$ SMC to $1.2287$. The matched-$33.3$M same-prior architectural comparison appears in \Cref{tab:e1_same_prior} (\Cref{sec:res_ablations}).

\begin{table}[!htbp]
  \centering
  \caption{\textbf{Four-axis overlapping scaling gates ($3$-seed \mosaicm{}).} Single-pass or reset baselines versus overlapping sequential protocols on the same frozen weights; obs.\ and sub-$z$/sub-$y$ denote masked observation and blank-table row NLL.}
  \label{tab:seq_gates}
  \scriptsize
  \setlength{\tabcolsep}{3.5pt}
  \renewcommand{\arraystretch}{1.12}
  \begin{tabularx}{\textwidth}{@{}l l r r >{\raggedright\arraybackslash}X@{}}
    \toprule
    \textbf{Axis} & \textbf{Protocol} & \textbf{Baseline} & \textbf{Overlapping} & \textbf{Effect} \\
    \midrule
    Large Table & $(12,10,10)$, sparse & Unif.\ sub-$z$ $2.485$ & \textbf{Obs.\ $.804$ / Sub-$z$ $1.555$} & Pointer $91.3\%$, $-37.4\%$ sub-$z$ \\
    Soft Anchor & $4$-pass refine, $S{=}1{\to}4$ & Pass~1 $.361 / .884$ & \textbf{Pass~4 $.335 / .872$} & Improves across $4$ passes \\
    Dual Anchor & $L{=}64$ working set & $927$ MB / $.213$ NLL & \textbf{$539$ MB} / $.225$ NLL & $-41.8\%$ peak MB ($+0.012$ NLL) \\
    Ego Patch & $K{=}48$ graph, $r{=}1$ & $690$ MB / $.267$ NLL & \textbf{$519$ MB} / $.272$ NLL & $-24.8\%$ synth.\ ($+0.005$); $-45.1\%$ BBM \\
    Overlap Carry & $T{=}192$, $O_{\mathrm{ov}}{=}4$ & Reset $0.812$ NLL & \textbf{$0.586$ NLL} & $-0.226$ nats over reset \\
    \bottomrule
  \end{tabularx}
\end{table}

\begin{figure}[t]
  \centering
  \includegraphics[width=\textwidth]{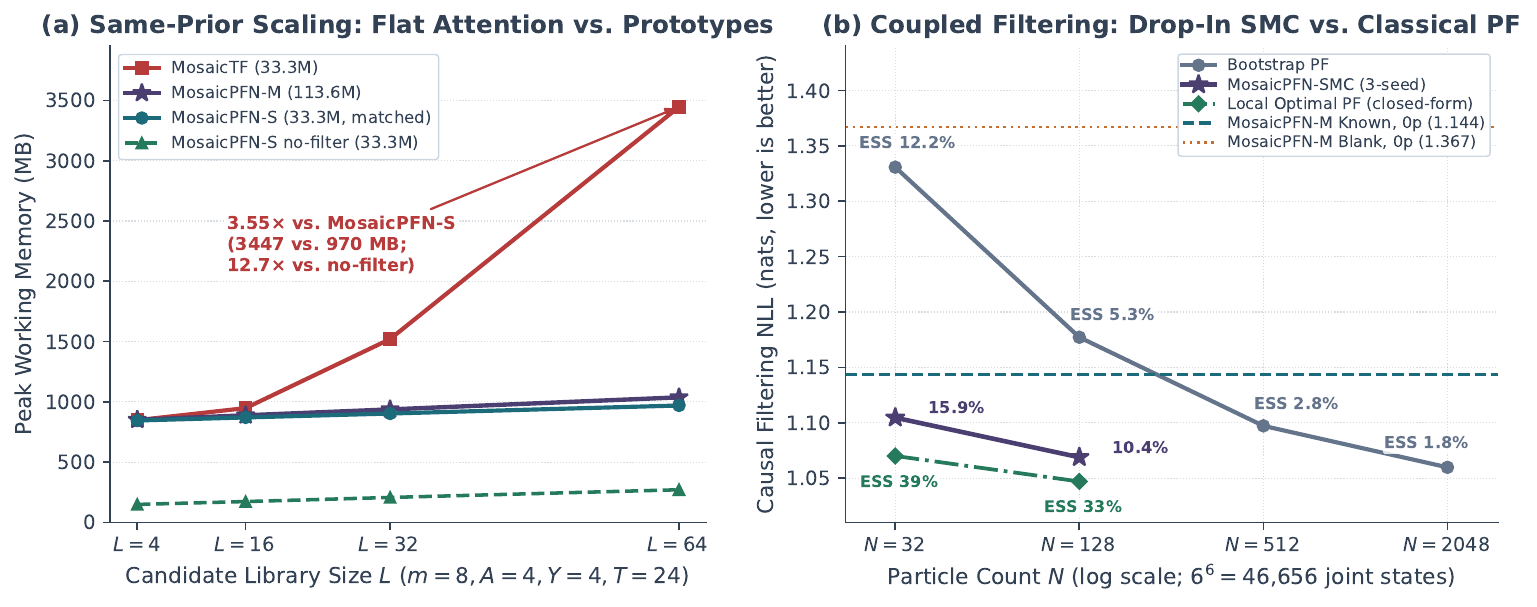}
  \caption{\textbf{Library memory scaling and $46{,}656$-state coupled filtering.} Peak memory across library size $L$ for matched-$33.3$M models and \mosaicm{} (left), and coupled-ring filtering NLL versus particle count $N$ (right).}
  \label{fig:ctrl_ablation}
\end{figure}

\begin{table}[!htbp]
  \centering
  \caption{\textbf{Coupled $46{,}656$-state filtering on $K{=}6, m{=}6$ rings ($3$-seed \mosaicm{} mean $\pm$ std).} Frozen \mosaicm{} single-pass filtering and unbiased defensive-proposal SMC are compared against both standard Bootstrap PF and the closed-form locally optimal particle filter ($q_k \propto P_T P_O$) when exact local tables are known; ESS/$N$ denotes normalized effective sample size. The pure neural $q_\theta$ ablation removes the exact emission factor from \mosaicm{}'s proposal to isolate learned neural tracking. Excluding the locally optimal upper reference, \textbf{bold} (dark green), \underline{underline} (medium green), and light green mark 1st, 2nd, and 3rd per column.}
  \label{tab:smc_coupled}
  \scriptsize
  \setlength{\tabcolsep}{3.5pt}
  \renewcommand{\arraystretch}{1.12}
  \begin{tabularx}{\textwidth}{@{}X r r r r@{}}
    \toprule
    \textbf{Method} & \textbf{Particles $N$} & \textbf{NLL$\downarrow$} & \textbf{ECE$\downarrow$} & \textbf{ESS/$N$ $\uparrow$} \\
    \midrule
    \mosaicm{} Blank, single pass ($3$-seed) & $0$ & $1.3671\pm 0.0012$ & $0.0574$ & -- \\
    \textbf{\mosaicm{} Known, single pass ($3$-seed)} & $\mathbf{0}$ & $1.1438\pm 0.0088$ & \second{$0.0297$} & -- \\
    \midrule
    Bootstrap PF ($3$ repeats) & $32$ & $1.3308\pm 0.0014$ & $0.1366$ & \second{$12.2\%$} \\
    Bootstrap PF ($3$ repeats) & $128$ & $1.1772\pm 0.0030$ & $0.0704$ & $5.3\%$ \\
    Bootstrap PF ($3$ repeats) & $512$ & \third{$1.0972\pm 0.0013$} & $0.0376$ & $2.8\%$ \\
    Bootstrap PF ($3$ repeats) & $2048$ & \best{$1.0597\pm 0.0024$} & \best{$0.0230$} & $1.8\%$ \\
    \midrule
    Local Optimal PF (closed-form $q_k\propto P_T P_O$, upper ref.) & $32$ & $1.0700\pm 0.0038$ & $0.0255$ & $39.0\%$ \\
    Local Optimal PF (closed-form $q_k\propto P_T P_O$, upper ref.) & $128$ & $1.0470\pm 0.0009$ & $0.0164$ & $32.9\%$ \\
    \midrule
    \mosaicm{}-SMC, pure neural $q_\theta$ ($3$-seed, ablation) & $128$ & $1.2287\pm 0.0040$ & $0.0987$ & $2.4\%$ \\
    \textbf{\mosaicm{}-SMC, amortized proposal ($3$-seed)} & $\mathbf{32}$ & $1.1046\pm 0.0051$ & $0.0537$ & \best{$15.9\%$} \\
    \textbf{\mosaicm{}-SMC, amortized proposal ($3$-seed)} & $\mathbf{128}$ & \second{$1.0688\pm 0.0047$} & \third{$0.0300$} & \third{$10.4\%$} \\
    \bottomrule
  \end{tabularx}
\end{table}

\begin{table}[t]
  \centering
  \caption{\textbf{Frozen-model single-pass pathway interventions across three public suites.} Each row disables selected single-pass pathways in frozen \mosaicm{} without altering weights (evaluated under the single-pass intervention harness, where the baseline dense BBM NLL is $0.1135$ vs.\ $0.1133$ under the full evaluation script); bold marks the best value in each metric column. Mean $g_{\mathrm{ool}}$ lists Cassandra POMDP Known / Blank / Biodivine dense, and $g_{\mathrm{ool}}$-interventions alter only the observation mix.}
  \label{tab:design_ablation}
  \scriptsize
  \setlength{\tabcolsep}{3pt}
  \renewcommand{\arraystretch}{1.12}
  \begin{tabularx}{\textwidth}{@{}X r r r r r r r@{}}
    \toprule
    \textbf{Intervention} & \textbf{Known$\downarrow$} & \textbf{Lib-$4\downarrow$ (Ptr.)} & \textbf{Blank$\downarrow$} & \textbf{BBM Dense$\downarrow$} & \textbf{BBM Cold$\downarrow$} & \textbf{Alchemy Cons./Rew.$\uparrow$} & \textbf{Mean $g_{\mathrm{ool}}$} \\
    \midrule
    \textbf{Full \mosaicm{}} & $0.3475$ & $0.3921\,(92.9\%)$ & $\mathbf{0.9816}$ & $0.1135$ & $0.3869$ & $\mathbf{0.918 / 70.00}$ & $0.00 / 0.98 / 0.25$ \\
    $-$ Filter evidence \& scale & $0.3476$ & $0.7687\,(35.9\%)$ & $\mathbf{0.9816}$ & $0.1724$ & $0.5362$ & $0.732 / 67.83$ & $0.00 / 0.98 / 0.28$ \\
    $-$ Filter-blend gates & $0.4853$ & $0.5368\,(92.9\%)$ & $\mathbf{0.9816}$ & $\mathbf{0.1121}$ & $0.4213$ & $\mathbf{0.918 / 70.00}$ & $0.00 / 0.98 / 0.25$ \\
    $-$ Filter hidden projection & $\mathbf{0.3474}$ & $0.3921\,(92.9\%)$ & $0.9825$ & $0.1222$ & $0.3883$ & $\mathbf{0.918 / 70.00}$ & $0.00 / 0.98 / 0.01$ \\
    $-$ Filter evidence \& blend & $0.4853$ & $0.9444\,(35.9\%)$ & $\mathbf{0.9816}$ & $0.1668$ & $0.5354$ & $0.732 / 67.83$ & $0.00 / 0.98 / 0.28$ \\
    $-$ All filter paths (strict) & $1.0569$ & $1.0906\,(35.9\%)$ & $0.9825$ & $0.1733$ & $0.5983$ & $0.732 / 67.83$ & $0.00 / 0.98 / 0.02$ \\
    Force trajectory branch ($g_{\mathrm{ool}}{=}1$) & $0.9818$ & $0.9818\,(92.9\%)$ & $0.9818$ & $0.1520$ & $0.5468$ & $\mathbf{0.918 / 70.00}$ & $1.00 / 1.00 / 1.00$ \\
    Force library branch ($g_{\mathrm{ool}}{=}0$) & $0.3475$ & $\mathbf{0.3918}\,(92.9\%)$ & $1.0366$ & $0.1135$ & $\mathbf{0.3742}$ & $\mathbf{0.918 / 70.00}$ & $0.00 / 0.00 / 0.00$ \\
    \bottomrule
  \end{tabularx}
\end{table}

\subsection{Applicability Audit: Where Behavioral Operator Tables Do Not Fit}
\label{app:applicability}

Suites such as \textsc{XLand-MiniGrid} and \textsc{AutumnBench} fall outside the per-slot alphabet bounds ($m\le 16$, $A,Y\le 12$) and single-object Markov-table interface: \textsc{XLand-MiniGrid} encodes rules as spatial conditional rewrites over large tile--color alphabets ($m,Y>150$), and \textsc{AutumnBench} specifies programs through 2D click coordinates and multi-object event triggers. Pilot tests on quantized NRI Springs/Charged, bounded-table XLand-MiniGrid, and frozen streaming on POPGym confirmed these boundaries: NRI edge AUROC stayed below simple correlation baselines, most sampled XLand trajectories never fired a rule while exact representation exceeded table capacity, and POPGym streaming did not beat empirical marginal baselines. Continuous pairwise-force systems require an interaction model beyond the single-parent table interface. When each entity's update is a continuous sum of pairwise forces across $K$ neighbors, quantizing trajectories onto a $1$-parent discrete operator table destroys the underlying dynamics, so we exclude continuous multi-body benchmarks (such as NRI Springs/Charged~\citep{kipf2018neural}) from our operator-table claims. To separate discretization error from neural amortization error on single-entity continuous ODEs, we also evaluated frozen \mosaicm{} on RK4-integrated Lorenz-63 ($m{=}16, Y{=}8$) and forced Duffing oscillators ($m{=}12, Y{=}6$) quantized into discrete operator tables, comparing directly against an oracle binned-HMM ceiling computed from the exact quantized transition and emission tables (\Cref{tab:ode_ceiling}). On both chaotic and nonlinear oscillators, frozen \mosaicm{} stays within $+0.091\text{--}0.137$ nats of the fitted binned-HMM oracle in Known mode and $+0.096\text{--}0.150$ nats in Lib-$4$ mode, while beating persistence by $0.60\text{--}2.02$ nats. These differences are observed against the fitted binned-HMM reference; discretization error was not measured.

\begin{table}[!htbp]
  \centering
  \caption{\textbf{Quantized continuous ODEs against oracle binned-HMM ceiling (causal NLL $\downarrow$).} Evaluated on $64$ held-out RK4 trajectories of $48$ steps quantized to finite $(m, Y)$ tables, scored from $t{=}8$.}
  \label{tab:ode_ceiling}
  \scriptsize
  \setlength{\tabcolsep}{2.8pt}
  \renewcommand{\arraystretch}{1.12}
  \begin{tabularx}{\textwidth}{@{}l r r r r r X@{}}
    \toprule
    \textbf{ODE System} & \textbf{Binned-HMM} & \textbf{\mosaicm{} Known} & \textbf{Gap} & \textbf{Lib-4 (Ptr)} & \textbf{Blank} & \multicolumn{1}{r@{}}{\textbf{Persist.}} \\
    \midrule
    Lorenz-63 ($m{=}16, Y{=}8$) & $1.0092$ & $1.1460$ & $+0.1368$ & $1.1589\;(79.7\%)$ & $2.0375$ & \multicolumn{1}{r@{}}{$3.1822$} \\
    Duffing ($m{=}12, Y{=}6$) & $0.8849$ & $0.9762$ & $+0.0913$ & $0.9807\;(60.9\%)$ & $1.3328$ & \multicolumn{1}{r@{}}{$1.5801$} \\
    \bottomrule
  \end{tabularx}
\end{table}

\subsection{Controlled Appendix: LLM Program-Synthesis and In-Domain SFT World-Model Baselines}
\label{app:p2_llm}

To contextualize behavioral operator tables against LLM-based world-model paradigms under transparent cost and latency accounting, we evaluate three controlled baselines on representative subsets of Cassandra POMDPs ($6$ environments: \texttt{tiger.95}, \texttt{1d.noisy}, \texttt{4x3.95}, \texttt{cheese.95}, \texttt{shuttle.95}, \texttt{network}) and Alchemy ($12$ chemistries at $p{=}6$):
(i)~\textbf{LLM-Program-Synthesis (1-shot+repair)} using \texttt{deepseek-ai/\allowbreak DeepSeek-V4-\allowbreak Flash-0731} via DeepInfra (1-shot Python \texttt{predict\_proba} synthesis with $1$ syntax-repair pass, conceptually related to \textsc{WorldCoder}~\citep{tang2024worldcoder} without iterative closed-loop search);
(ii)~\textbf{LLM-Expert-Mixture} synthesizing $3$ candidate probabilistic predictors and aggregating them via weighted arithmetic mixture (conceptually related to \textsc{PoE-World}~\citep{poeworld2025}); and
(iii)~\textbf{Word2World-style LoRA-SFT} fine-tuning \textsc{Qwen2.5-0.5B} ($r{=}8$, $6$ epochs per environment on the $32$ training trajectories, evaluated on the same $32$ held-out trajectories with legal-observation logit renormalization).
All $36/36$ synthesized LLM programs compiled and executed cleanly ($100\%$ execution rate; total $11{,}748$ prompt + $11{,}814$ completion tokens, estimated API cost $\$0.0094$). As shown in \Cref{tab:p2_llm_sft}, on the matched $6$-environment Cassandra POMDP subset, zero-shot LLM synthesis ($1.2297\text{--}1.2895$ NLL) trails frozen \mosaicm{} ($0.9494$ Blank / $0.3671$ Known NLL on the same $6$ environments), while per-environment LoRA-SFT reaches $0.5795$ NLL (ECE $0.0656$) after $6$ epochs of in-domain fine-tuning on the $32$ training trajectories. On the $12$-chemistry Alchemy subset ($p{=}6$), zero-shot LLM synthesis scores $2.595\text{--}2.907$ NLL, compared contextually against \mosaicm{}'s full $48$-chemistry averages of $0.117$ (calibrated) and $0.284$ (default).

\begin{table}[!htbp]
  \centering
  \caption{\textbf{Controlled LLM/SFT world-model baselines (\texttt{DeepSeek-V4-Flash-0731} and \texttt{Qwen2.5-0.5B} LoRA-SFT).} Excluding the analytical reference, \textbf{bold} (dark green), \underline{underline} (medium green), and light green mark 1st, 2nd, and 3rd per subset (top-2 when only $3$ methods are shown).}
  \label{tab:p2_llm_sft}
  \scriptsize
  \setlength{\tabcolsep}{3.5pt}
  \renewcommand{\arraystretch}{1.12}
  \begin{tabularx}{\textwidth}{@{}l X r r r@{}}
    \toprule
    \textbf{Subset} & \textbf{Method} & \textbf{NLL $\downarrow$} & \textbf{Acc / ECE} & \textbf{Budget / Cost} \\
    \midrule
    \multirow{5}{*}{Cassandra POMDPs ($6$ envs)}
      & Exact Known Filter (analytical ref.) & $0.3668$ & -- & Analytical on same $6$ envs \\
      & \mosaicm{} Known / Blank (matched $6$ envs) & \cellcolor{rank1bg}$\mathbf{0.3671} / 0.9494$ & -- & Frozen, single forward pass \\
      & LLM-Program-Synthesis (1-shot+repair) & $1.2895$ & $6/6$ exec. & $12$ API calls, $\$0.004$ \\
      & LLM-Expert-Mixture ($3$ experts) & \third{$1.2297$} & $6/6$ exec. & Same API budget \\
      & Word2World-style LoRA-SFT (\textsc{Qwen2.5-0.5B}, $32$ train trajs) & \second{$0.5795$} & ECE $0.0656$ & $6$ epochs SFT/env \\
    \midrule
    \multirow{3}{*}{Alchemy ($12$ chems, $p{=}6$)}
      & \mosaicm{} ($12$-rule lib., cal.\ / def.; $n{=}48$ contextual ref.) & \cellcolor{rank1bg}$\mathbf{0.1172} / 0.2842$ & \cellcolor{rank1bg}Acc $\mathbf{100.0\%} / 99.9\%$ & Single forward pass (full $48$-chem avg.) \\
      & LLM-Program-Synthesis (1-shot+repair) & \second{$2.5950$} & \second{Acc $71.8\%$} & $24$ API calls, $\$0.005$ \\
      & LLM-Expert-Mixture ($3$ experts) & $2.9074$ & Acc $54.8\%$ & $12/12$ exec. \\
    \bottomrule
  \end{tabularx}
\end{table}

\subsection{Historical Synthetic-Grid Adapter Baselines (\texorpdfstring{$m\le 6$}{m<=6})}
\label{app:v4_historical}

We additionally report results on the earlier $16$-cell synthetic grid. \Cref{tab:v4_archived} preserves the historical external adapter evaluations (including \textsc{RelICL}, \textsc{KumoRFM-2}, \textsc{Word2World} with \textsc{Qwen2.5-0.5B} LoRA, \textsc{PoE-World}, \textsc{WorldCoder}, and \textsc{DeepSeek-V4-Flash}) run on the earlier $16$-cell controlled synthetic grid ($m\le 6, Y\le 6$). It also keeps the archived same-interface backbones of about $20$M parameters trained for $200$k steps on the same synthetic prior: \mosaictf{}, a bidirectional transformer over flattened table and trace tokens; \mosaicnri{}, a Neural Relational Inference-style graph message-passing network; and \mosaicgru{}, a gated recurrent unit sequence encoder. On the same $16$-cell grid, \mosaicm{} improves from $0.3754$ to $\mathbf{0.2276}$ NLL (\Cref{tab:v4_archived}), and the archived \mosaictf{} reaches $0.3005$ NLL.

\begin{table}[!htbp]
  \centering
  \caption{\textbf{Archived external adapter baselines on the $m\le 6$ controlled 16-cell synthetic grid.} Program builders and LLM synthesis were evaluated on a $4$-cell ($32$-episode) subset. Per column, \textbf{bold} (dark green), \underline{underline} (medium green), and light green mark 1st, 2nd, and 3rd.}
  \label{tab:v4_archived}
  \footnotesize
  \setlength{\tabcolsep}{4pt}
  \renewcommand{\arraystretch}{1.12}
  \begin{tabularx}{\textwidth}{@{}X r r r@{}}
    \toprule
    \textbf{Method (Archived $m\le 6$ Controlled Grid)} & \textbf{NLL $\downarrow$} & \textbf{95\% CI} & \textbf{Acc $\uparrow$} \\
    \midrule
    \mosaicm{} (state-indexed, $113.6$M, $3$-seed) & \best{$0.2276$} & -- & \best{$0.9351$} \\
    Archived \mosaictf{} (flattened table/trace transformer, $20.5$M) & \second{$0.3005$} & [$0.2516, 0.3606$] & \second{$0.8929$} \\
    Archived \mosaicnri{} (NRI-style graph message passing, $20.4$M) & $0.5460$ & [$0.4346, 0.6637$] & $0.7855$ \\
    Archived \mosaicgru{} (GRU sequence encoder, $19.1$M) & $0.7366$ & [$0.6215, 0.8623$] & $0.6740$ \\
    Earlier \mosaicpfn{} ($4$ flat prototypes, $52.6$M) & \third{$0.3754$} & [$0.2806, 0.4712$] & \third{$0.8631$} \\
    \textsc{TabICLv2} (frozen adapter) & $1.0070$ & -- & -- \\
    \textsc{KumoRFM-2} (strict relational mode) & $1.2381$ & -- & -- \\
    Per-env \textsc{IO-HMM} (BIC) & $1.1908$ & [$1.0107, 1.3717$] & $0.5125$ \\
    \textsc{Word2World} SFT-LM (\textsc{Qwen2.5-0.5B} LoRA) & $1.3206$ & [$1.2683, 1.3748$] & $0.4262$ \\
    Per-env \textsc{GRU} ($T_{\mathrm{vis}}=24$) & $1.3391$ & [$1.1798, 1.4951$] & $0.5686$ \\
    \textsc{DreamerV3} RSSM (\texttt{dreamerv3-torch}) & $1.3823$ & [$1.2934, 1.4748$] & $0.5094$ \\
    \textsc{PoE-World} ($4$-cell subset, $n=32$) & $1.1742$ & [$1.0704, 1.2698$] & $0.4817$ \\
    \textsc{WorldCoder} ($4$-cell subset, $n=32$) & $1.3709$ & [$1.3192, 1.4071$] & $0.3995$ \\
    \textsc{DeepSeek-V4-Flash} (Python \texttt{step()}, $4$ repairs) & $1.7481$ & [$1.1317, 2.1898$] & $0.5045$ \\
    \bottomrule
  \end{tabularx}
\end{table}

\subsection{Complete Confidence Intervals, Paired Differences, and Seed Spreads}
\label{app:ci}

We report environment-level bootstrap intervals, paired differences, and pretraining-seed variability in \Cref{tab:app_ci_pomdp,tab:app_ci_alchemy_ablation}, which archive the $95\%$ intervals omitted from \Cref{sec:results}.

\begin{table}[!htbp]
  \centering
  \caption{\textbf{Uncertainty intervals for Cassandra POMDPs (\Cref{tab:pomdp_main,tab:pomdp_blank,tab:pomdp_control}).} Bootstrap $95\%$ CIs resample over the $14$ unique environments ($2{,}000$ draws); paired $\Delta$ is \mosaicm{} minus comparator (negative favors \mosaicm{} for NLL/ECE; positive favors \mosaicm{} for QMDP return).}
  \label{tab:app_ci_pomdp}
  \scriptsize
  \setlength{\tabcolsep}{4pt}
  \renewcommand{\arraystretch}{1.12}
  \begin{tabularx}{\textwidth}{@{}X r r@{}}
    \toprule
    \textbf{Method / Regime} & \textbf{Mean} & \textbf{95\% CI / Paired $\Delta$} \\
    \midrule
    Exact Bayes Filter (Known) & $0.3472$ & $[0.2346, 0.4800]$ \\
    \mosaicm{} Known (3-seed) & $0.3475$ & $[0.2349, 0.4801]$ ($\pm 0.0001$) \\
    \mosaicm{} Real-Lib$4$ (3-seed, cal.\ / def.) & $0.3895 / 0.3921$ & $\pm 0.0006$ (Ptr $95.4\%\pm 0.4\%$ / $92.9\%\pm 1.2\%$) \\
    \mosaicm{} Blank (3-seed) & $0.9816$ & $[0.6992, 1.2717]$ ($\pm 0.0006$) \\
    \mosaics{} Blank (2-seed) & $0.9909$ & $\pm 0.0007$ \\
    \midrule
    Same-Prior Particle $P{=}64$ & $1.0702$ & $\Delta = -0.0885\;[-0.1552, -0.0321]$ \\
    Same-Prior Particle $P{=}256$ & $1.0433$ & $\Delta = -0.0617\;[-0.1344, -0.0109]$ \\
    Same-Prior Particle $P{=}1024$ & $1.0148$ & $\Delta = -0.0331\;[-0.0800, +0.0047]$ \\
    Same-Prior Particle $P{=}4096$ & $0.9961$ & $\Delta = -0.0145\;[-0.0549, +0.0224]$ \\
    CRP--Dirichlet Particle $P{=}256$ & $1.0296$ & $\Delta = -0.0479\;[-0.0997, -0.0028]$ \\
    CRP--Dirichlet Particle $P{=}4096$ & $1.0076$ & $\Delta = -0.0259\;[-0.0736, +0.0186]$ \\
    Flat Dirichlet Particle $P{=}1024$ & $1.1615$ & $\Delta = -0.1799\;[-0.2811, -0.0761]$ \\
    Online Empirical ($\alpha{=}0.5$) & $1.0080$ & $\Delta\text{NLL} = -0.0264\;[-0.1043, +0.0507]$ \\
    Online Empirical ECE gap & $0.1908$ & $\Delta\text{ECE} = -0.1109\;[-0.1672, -0.0574]$ \\
    \midrule
    \textsc{TabPFN} (single / pooled) & $1.0395 / 0.4005$ & $[0.7591, 1.3353] / [0.2793, 0.5253]$ \\
    \textsc{TabICLv2} (single / pooled) & $1.1144 / 0.3949$ & $[0.8460, 1.3777] / [0.2772, 0.5167]$ \\
    \textsc{LightGBM} (single / pooled) & $1.3998 / 0.4407$ & $[1.0261, 1.7802] / [0.3126, 0.5721]$ \\
    \textsc{DreamerV3} (single / pooled) & $1.7400 / 0.5219$ & $[1.3311, 2.1046] / [0.3800, 0.6889]$ \\
    \textsc{GRU} (single / pooled) & $1.7953 / 0.4497$ & $[1.3483, 2.2205] / [0.3285, 0.5919]$ \\
    \midrule
    QMDP All-$14$ LCB ($\kappa{=}0.5 / 1.0$) & $-697.0 / -692.0$ (\mosaicm{}) & $\pm 2.6 / \pm 2.2$ (vs.\ Exact LCB $-691.4 / -693.5$, Exact Known $-692.3$) \\
    QMDP Excl.\ \texttt{bridge-repair} LCB ($\kappa{=}0.5 / 1.0$) & $18.81 / 18.89$ (\mosaicm{}) & $\pm 0.38 / \pm 0.03$ (vs.\ Exact LCB $18.48 / 18.57$, Exact BMA $16.16$) \\
    QMDP Belief--Pointer Decomp.\ (All-$14$) & $-776.33$ (\mosaicm{}-bel + Exact-ptr) & Nearly matches Exact Lib-$4$ BMA ($-776.34$) \\
    QMDP Known vs.\ Exact ($14$ envs, separate $32$-ep rollout seed) & $-657.92$ vs.\ $-657.93$ & $\Delta = +0.011$ (near-identical; paired rollout seed) \\
    \bottomrule
  \end{tabularx}
\end{table}

\begin{table}[!htbp]
  \centering
  \caption{\textbf{Multi-seed spreads and chemistry-level bootstrap CIs for Symbolic Alchemy (\Cref{tab:alchemy_main}) and pathway interventions (\Cref{tab:design_ablation}).}}
  \label{tab:app_ci_alchemy_ablation}
  \scriptsize
  \setlength{\tabcolsep}{3pt}
  \renewcommand{\arraystretch}{1.12}
  \begin{tabularx}{\textwidth}{@{}X r r r r@{}}
    \toprule
    \multicolumn{5}{@{}l}{\textbf{Panel A: Alchemy Complete $12$-Rule Two-Trial Reward ($3$-seed mean $\pm$ std; calibrated+pruned / default)}} \\
    \textbf{Budget} & \textbf{Post.\ (Cal.+Pr.)} & \textbf{Post.\ (Default)} & \textbf{Joint-$384$} & \textbf{On-MLE / PSRL (\texttt{s0} CI)} \\
    \midrule
    $p{=}2$ & $71.08\pm 0.28$ & $70.01\pm 0.70\;[64.7, 74.4]$ & $71.90\;[66.9, 76.5]$ & $[51.7, 63.0] / [37.9, 47.4]$ \\
    $p{=}4$ & $75.07\pm 0.28$ & $73.31\pm 0.40\;[68.3, 77.2]$ & $75.08\;[70.5, 79.4]$ & $[68.9, 77.1] / [53.0, 63.9]$ \\
    $p{=}6$ & $76.08\pm 0.00$ & $73.15\pm 0.14\;[68.8, 77.3]$ & $76.08\;[71.8, 80.3]$ & $[71.8, 80.3] / [71.8, 80.3]$ \\
    \midrule
    \multicolumn{5}{@{}l}{\textbf{Panel B: Frozen-Model Pathway Interventions ($3$-seed mean $\pm$ std across \texttt{s0/s1/s2})}} \\
    \textbf{Intervention} & \textbf{POMDP Kn / Lib4} & \textbf{Lib4 Ptr} & \textbf{BBM D / C} & \textbf{Alch.\ $p{=}2$ Cons.\ / Rew.} \\
    \midrule
    Full \mosaicm{} & $.3475{\pm}.0001 / .3921{\pm}.0006$ & $.929{\pm}.012$ & $.1135{\pm}.0020 / .3869{\pm}.0076$ & $.918{\pm}.002 / 70.00{\pm}0.71$ \\
    $-$ Filter ev.\ $\beta$, scale & $.3476{\pm}.0001 / .7687{\pm}.0049$ & $.359{\pm}.041$ & $.1724{\pm}.0118 / .5362{\pm}.0063$ & $.732{\pm}.002 / 67.83{\pm}1.06$ \\
    $-$ Filter blend $\alpha_{\mathrm{fy}},\alpha_{\mathrm{fz}}$ & $.4853{\pm}.0053 / .5368{\pm}.0067$ & $.929{\pm}.012$ & $.1121{\pm}.0027 / .4213{\pm}.0105$ & $.918{\pm}.002 / 70.00{\pm}0.71$ \\
    $-$ Filter hidden proj.\ & $.3474{\pm}.0000 / .3921{\pm}.0006$ & $.929{\pm}.012$ & $.1222{\pm}.0031 / .3883{\pm}.0092$ & $.918{\pm}.002 / 70.00{\pm}0.71$ \\
    $-$ Filter ev.\ \& blend & $.4853{\pm}.0053 / .9444{\pm}.0277$ & $.359{\pm}.041$ & $.1668{\pm}.0091 / .5354{\pm}.0088$ & $.732{\pm}.002 / 67.83{\pm}1.06$ \\
    $-$ All filter paths, strict & $1.0569{\pm}.0195 / 1.0906{\pm}.0114$ & $.359{\pm}.041$ & $.1733{\pm}.0110 / .5983{\pm}.0096$ & $.732{\pm}.002 / 67.83{\pm}1.06$ \\
    Obs.\ mix traj.\ ($g{=}1$) & $.9818{\pm}.0009 / .9818{\pm}.0009$ & $.929{\pm}.012$ & $.1520{\pm}.0033 / .5468{\pm}.0063$ & $.918{\pm}.002 / 70.00{\pm}0.71$ \\
    Obs.\ mix lib.\ ($g{=}0$) & $.3475{\pm}.0001 / .3918{\pm}.0006$ & $.929{\pm}.012$ & $.1135{\pm}.0021 / .3742{\pm}.0050$ & $.918{\pm}.002 / 70.00{\pm}0.71$ \\
    \bottomrule
  \end{tabularx}
\end{table}

\end{document}